\documentclass{article}
\usepackage[T1]{fontenc}
\usepackage{microtype,graphicx,booktabs,amsmath,amssymb}
\usepackage{hyperref}
\usepackage[preprint]{icml2027}
\icmltitlerunning{Harnessing General Foundation Models as World Models}
\newcommand{\lead}[1]{\textbf{#1}\enspace}
="[figures/DejaVuSansMono.ttf]" at 8pt
\newcommand{\inlinecode}[2]{{\setlength{\fboxsep}{1.3pt}\colorbox[HTML]{FFFFFF}{\vsmono\textcolor[HTML]{#1}{#2}}}}

\hypersetup{pdftitle={Harnessing General Foundation Models as World Models},colorlinks=true,linkcolor=blue,citecolor=blue,urlcolor=blue}
\begin{document}
\twocolumn[
\icmltitle{Harnessing General Foundation Models as World Models}
\begin{icmlauthorlist}
\icmlauthor{Zongtan Li}{}\qquad
\icmlauthor{Peng Shu}{}\qquad
\icmlauthor{Hanqi Jiang}{}\qquad
\icmlauthor{Tianming Liu}{}
\end{icmlauthorlist}
\icmlkeywords{Foundation models, world models, physical prediction, agent harnesses}
\vskip 0.3in
]
\makeatletter\global\icml@noticeprintedtrue\makeatother
\begin{abstract}
A foundation model can forecast the effects of an action, but repeated calls make it costly to compare many actions. We present a harness for physical prediction from structured observations. It uses past errors and task rules to choose a local program, a frozen foundation model or a blend. It can also expand its program library by testing new proposals on past interactions. Across five models on 36 simulated systems, the harness skipped 37 of 108 calls per model and used 23\% to 34\% fewer inference tokens than direct prediction. Mean scores rose for all five models. After revising the tools, we tested GPT-6.3 Astra on 36 new systems from the same families. The harness scored 76.39 against 73.08 for direct prediction and used 41\% fewer tokens. In separate experiments, new programs offered little gain over reselecting existing programs for robot force prediction. Across eight synthetic dynamics families, expanding a small linear library raised the mean score from 70.28 to 96.26. This gain was uncertain across families, and proposals without explicit errors scored 96.32. For collisions, expanding the set of simulated bodies at contact preserves discrete trajectories under stated assumptions.
\end{abstract}
\suppressfloats[t]

\section{Introduction}
General foundation models can track events in long audio and video recordings \citep{gemini15}. Predictive video models can anticipate the effects of actions \citep{vjepa}. A robot planning a move may need hundreds of forecasts from the same observations. Calling a model for every candidate repeats work. The predicted states alone also leave the physical assumptions implicit.

Consider a robot returning a table tennis shot. A program can reuse a fitted flight law to predict position across many shots. If spin estimates remain unreliable, the robot can ask the foundation model for spin and use the program for position. When only position matters, it can skip the call.

Repeated errors can also expose a gap in the program library. Suppose an actuator responds to a command after three steps. A program that stores only the last two commands loses the relevant input. Refitting its coefficients leaves that gap in place. A new program can retain the third command and use it to predict the response.

Learned world models predict frames or latent trajectories \citep{genie,vjepa}. Real-to-sim systems reconstruct and validate simulators \citep{agentreal}. Language models can predict action outcomes directly \citep{rap} or express physical rules in code \citep{worldcoder,worlds}. We study two decisions. Before each forecast, the harness decides whether to spend a model call. After observing more outcomes, it can test new programs for future forecasts.

\begin{figure*}[t]
\centering
\includegraphics[width=\textwidth]{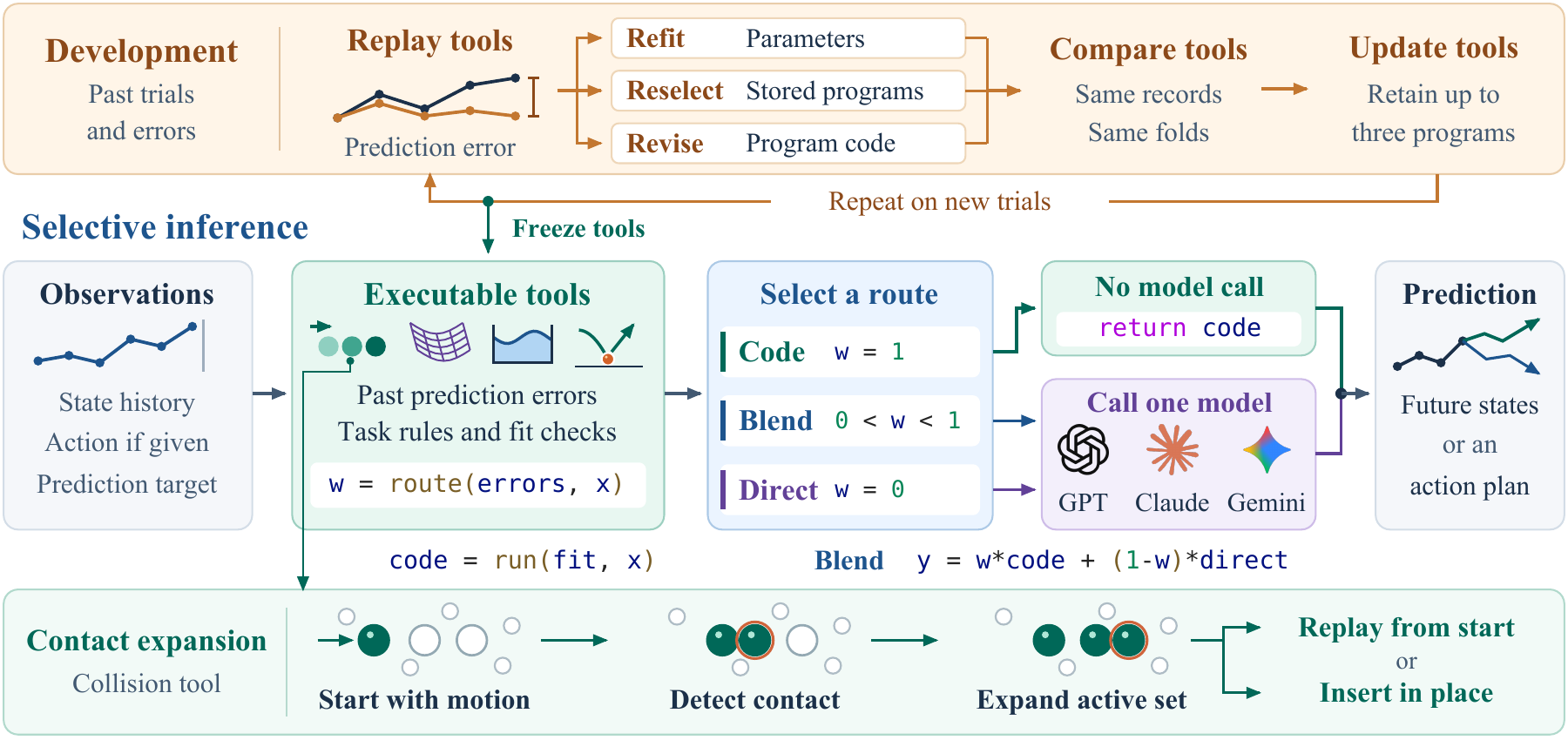}
\caption{Evidence-guided selective inference. The local router uses past errors and task rules to set the code weight $w$ before requesting a forecast. Code skips the prediction call once the input state is available. Blend and Direct use one frozen model. A batch skips the call only if every output uses code. During library updates, replay compares new and existing programs on the same records. The collision example shows the active set growing at contact. The orange ring marks the next body to enter the simulation.}
\label{fig:workflow}
\end{figure*}

Our main experiments start with structured observations such as sensor readings and tracked positions. We study the dynamics stage after these inputs are available. The harness chooses the prediction route locally (Figure~\ref{fig:workflow}). It checks a program against past interactions and uses task rules to choose a route. Direct uses the frozen model. Blend combines its answer with the program's prediction. Code runs locally. A blend can improve a prediction but still costs a model call. Only a batch served entirely by code avoids that call.

We separate the value of assigning calls from the benefit of making fewer calls. We first compare the harness with direct prediction. We then shuffle the routes across systems while preserving the number of calls per task. This control tests whether the harness spends its calls on useful requests. It also lets us compare the effect of assigning calls with the effect of adjusting blend weights.

On Hard, we freeze the tools and routing rules before testing new systems from familiar dynamics families. We evaluate developer-guided tool changes on separate instances (Section~\ref{sec:revisedtest}). To study automated improvement, we let the frozen model propose new programs and test them against past observations. We compare this update with refitting parameters and reselecting existing programs. We also vary the feedback available to the model while holding the proposal budget fixed (Section~\ref{sec:robotrevision}).

We make three contributions.
\begin{itemize}
\item \textbf{Evidence-guided selective inference.} We use calibration errors and physical task rules to allocate model calls. At a fixed call count, the original policy improves on shuffled routes across systems. The evidence is weaker within a single physical family.
\item \textbf{Adaptive program library expansion.} The harness proposes new programs, evaluates them on past interactions and retains the best candidates for later trials. We isolate the effects of adding programs and providing replay feedback. The largest observed gains came from expanding a small linear library.
\item \textbf{Contact-driven simulation.} We expand the active set as contacts spread. We give conditions for agreement with full simulation and compare replay with insertion at first contact.
\end{itemize}

\section{Related Work}
\subsection{World Models}
Genie generates frames in response to actions \citep{genie}. V-JEPA 2 learns a predictive representation from video \citep{vjepa}. Unfamiliar impacts remain difficult for video generators \citep{kangphysics}. RAP uses a language model to predict the effects of actions during planning \citep{rap}. We evaluate the resulting physical states directly, including errors in position, force and spin. We test transfer from two action-conditioned visual models, DINO-WM and LeWorldModel \citep{dinowm,lewm}, in a separate visual transfer study (Appendix~\ref{sec:transferprobe}).

\subsection{Executable Models}
WorldCoder updates a Python world model from interactions \citep{worldcoder}. LLMPhy combines program synthesis with a physics engine \citep{llmphy}. VRDP estimates physical properties from trajectories \citep{vrdp}. PhysMind builds a reusable simulator from video \citep{mind}. PhySimCode evaluates generated simulation programs \citep{phy}, and ChronoAgentic uses rendering and physics checks to repair them \citep{chronosim}.

Code as Worlds proposes, executes and verifies physical programs from observations \citep{worlds}. We share this use of evidence. We also keep direct predictions available after a program passes its checks. We measure the value of that choice and the effect of changing the simulated objects under a fixed law. Appendix~\ref{sec:3d} uses the released executor to compare replay policies. It does not rank complete discovery systems.

\subsection{Agent Harnesses}
SWE-agent measures the effects of actions and feedback on task completion \citep{swe}. Nemotron-CORTEXA studies localization, generation and selection separately \citep{nem}. Recent work compares alternative tools and execution rules under shared conditions \citep{fan,hbench}.

VERA gives a visual agent tools to inspect an image, store evidence and verify a decision \citep{vera}. Physical prediction adds a temporal constraint. The program must predict before the outcome is visible. We use feedback during development and freeze the code during evaluation. The harness can still fit parameters from the support examples provided with a request.

\lead{Feedback across rounds.} Code as Worlds tests executable hypotheses against observations \citep{worlds}. Our library keeps programs across requests. Our revision experiment tracks the programs that survive each round. With the same observations, we can either refit a stored program, choose another stored program or invite the model to propose a new one.

\subsection{Contact Simulation}
AP-SysID estimates physical parameters from interaction histories for action planning \citep{apsys}. Physics engines already group interacting bodies and put inactive groups to sleep \citep{islands,mujoco}. Timewarp simulation rolls back interacting bodies to handle collisions \citep{timewarp}. A sleeping body can retain its place in the full model. We keep its initial center outside the local solver until the first possible contact. We compare both strategies and report storage and time separately.

\section{The Harness}
\subsection{Problem Formulation and Prediction Interface}
\begin{figure*}[t]
\centering
\includegraphics[width=\textwidth]{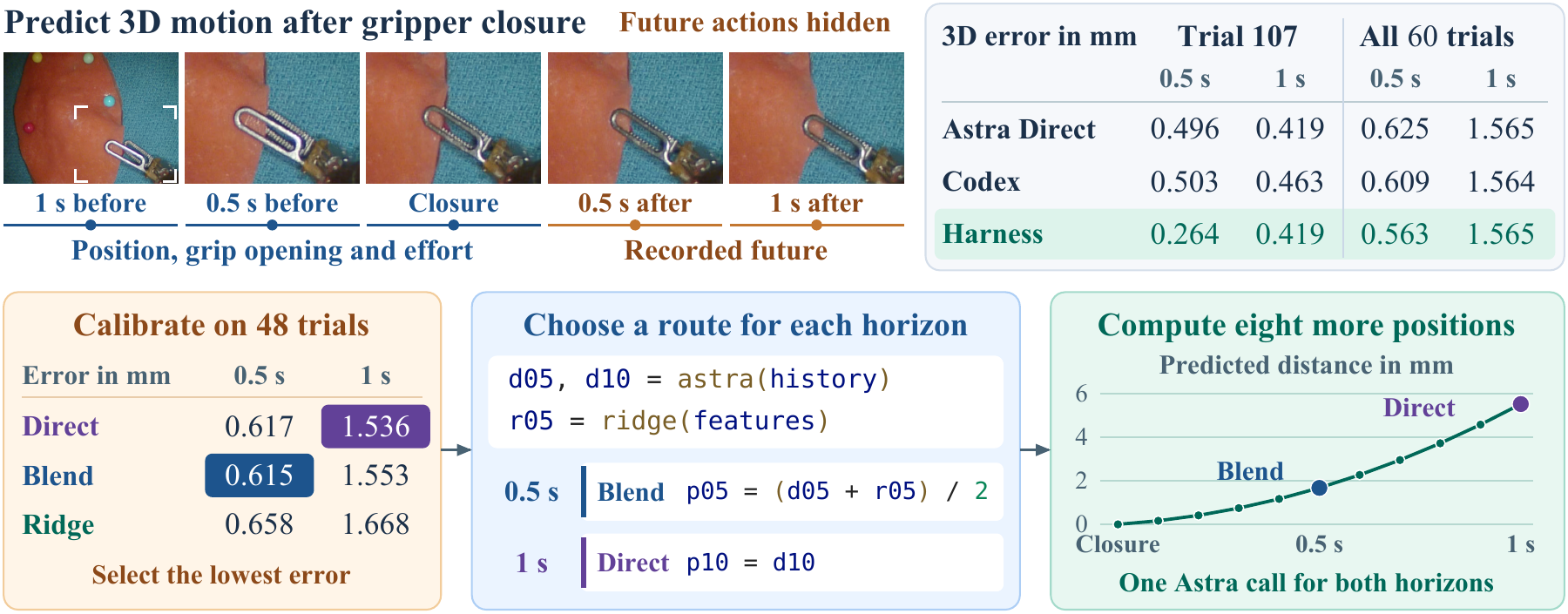}
\caption{The harness selects a forecast for each horizon. In trial 107, the tip moved 0.58 mm in the second before closure and 5.20 mm in the next. The model receives only the last 11 robot states. The frames show the recorded motion. Calibration favors an equal blend of Astra and ridge regression at 0.5 s and Astra alone at 1 s. A quadratic curve fills eight more positions. The average gain at 0.5 s across 60 trials was smaller and not statistically significant (Appendix~\ref{sec:retraction}).}
\label{fig:surgery}
\end{figure*}

We formalize a physical prediction request as a tuple $q = (h, a, \Delta, \mathcal{D}_{\text{cal}})$, where $h$ is an observation history (states or sensor traces in Core and Hard, frames and tracks in the billiard study), $a \in \mathcal{A} \cup \{\varnothing\}$ is an optional future action or command sequence ($a=\varnothing$ denotes passive extrapolation), $\Delta$ specifies the target horizon or event, and $\mathcal{D}_{\text{cal}} = \{(h_i, a_i, y_i)\}_{i=1}^{m}$ is a set of support interactions from the current task or system. A task adapter defines the physical units, valid input checks, and shared output space $\mathcal{Y}$. Both the frozen foundation model $f_\theta$ (with fixed weights $\theta$) and any executable program $p_\phi \in \mathcal{L}$ (with local physical parameters $\phi \in \Phi_p$) map requests into $\mathcal{Y}$:
\begin{equation}
\hat{y}_{\text{dir}} = f_\theta(h, a, \Delta; \mathcal{D}_{\text{cal}}), \qquad
\hat{y}_{\text{code}} = p_{\hat{\phi}}(h, a, \Delta),
\label{eq:branches}
\end{equation}
where $\hat{\phi} = \arg\min_{\phi \in \Phi_p} \mathcal{E}(p_\phi; \mathcal{D}_{\text{cal}})$ is fitted locally on support data without updating $\theta$. Figure~\ref{fig:surgery} illustrates passive extrapolation ($a=\varnothing$), where the harness selects a separate predictor for each horizon $\Delta$.

\lead{Harness state.} The harness maintains a persistent state $\mathcal{M} = (\mathcal{L}, \mathcal{C}, \mathcal{S}_{\text{act}})$ comprising (i) a tool library $\mathcal{L}$ of executable programs and cached parameter fits indexed by scene and history fingerprints, (ii) a calibration ledger $\mathcal{C}$ storing out-of-sample errors for routing, and (iii) an active object set $\mathcal{S}_{\text{act}}$ for the current scene. A scene reset clears $\mathcal{S}_{\text{act}}$, and a material change invalidates cached fits.

\lead{Development and evaluation.} We freeze the library and routing policy for each evaluation. The harness may fit parameters on the supplied demonstrations $\mathcal{D}_{\text{cal}}$. It cannot use the target outcome to predict a request. After the original Hard evaluation, we used its results to guide tool changes and evaluated the revised harness on a separate sample.

\subsection{Tool Library}
We organize executable predictors in $\mathcal{L}$ into three tiers according to the control delegated to the foundation model (Figure~\ref{fig:workflow}).

\lead{Registered solvers.} We implement five parametric solvers, each specifying a physical parameter $\phi$, default value, search grid $\Phi_p$, and rollout map: \inlinecode{001080}{impact} fits impulse share at first contact in a collision chain; \inlinecode{001080}{stretch} and \inlinecode{001080}{sheet} fit cloth compliance at two mesh resolutions; and \inlinecode{001080}{coarse} and \inlinecode{001080}{fine} fit shallow-water drag on 10- and 50-cell grids (Appendix~\ref{sec:tools}). Here $f_\theta$ emits a short host-checked call sequence: \inlinecode{795E26}{build} loads a solver and default $\phi$, \inlinecode{795E26}{identify} grid-searches $\hat{\phi}$ on observed responses, and \inlinecode{795E26}{verify} scores $\hat{\phi}$ on held-out historical actions. Starting from the cheapest solver, the model may stop or escalate resolution, and the host retains the better verified fit along with its scene/history fingerprint for local reuse. An optional \inlinecode{795E26}{probe} call ranks candidate actions by prediction disagreement across plausible $\phi$ values to recommend informative measurements.

\lead{Host-selected domain tools.} For structured domains, the task adapter invokes a dedicated solver or response library directly and delegates only the routing decision. In table tennis, a 13-parameter flight-and-bounce solver fits drag, wind, spin decay, restitution, and friction, adding a per-field residual correction only when cross-validation improves. In the Hard hidden-dynamics suite, the host evaluates a frozen library of local response fits, pooled development response shapes (e.g., wave and pressure models), and ensembles using only observed sensor histories.

\lead{Model-proposed programs.} The foundation model can also synthesize task-specific code or feature combinations directly: JavaScript velocity updates in billiard videos, feature sets with host-fitted linear readouts for robot pushing, and operator-based force predictors in our closed-loop revision study. Core and Hard evaluations use frozen programs (Appendix~\ref{sec:toolrevision}).

\subsection{Evidence-Guided Selective Inference}
A program can pass its checks and still miss an external force. The router uses calibration errors and task rules to set a code weight before it sees the current direct prediction. It runs only the branches needed for the selected forecast. For continuous targets the output is
\begin{equation}
\hat{y} = w\,\hat{y}_{\text{code}} + (1 - w)\,\hat{y}_{\text{dir}}, \qquad w \in [0, 1].
\label{eq:route}
\end{equation}
For continuous predictions, $w=1$ selects code, $w=0$ selects Direct and intermediate weights mix the two. Planning selects one complete sequence. Each task has its own rule for setting the weight. A batch skips the prediction call when every output uses code.

\lead{Task-level guarded routing (Core).} For each calibration trial, the ledger $\mathcal{C}$ stores query features and normalized errors (scaled by the trial's maximum error) for five discrete weights $w \in \{0, 0.25, 0.5, 0.75, 1\}$. Similarity-weighted leave-one-group-out cross-validation estimates expected error for each $w$, shrinking toward equal weights far from prior trials. The harness retains Direct ($w=0$) unless a candidate $w > 0$ reduces mean error by at least $5\%$ and wins on strictly more than half of the calibration groups.

\lead{Hard Forecast.} When dynamics are hidden, the host tests local response functions and pooled response shapes borrowed from development systems with similar sensor statistics (never accessing hidden family labels), scoring candidates by leave-one-command-out cross-validation on $\mathcal{D}_{\text{cal}}$. For example, multiplying the first command channel by a quadratic function of the other two captures sign-reversing responses. Candidates passing the error check are either blended with Direct or executed alone ($w=1$) when local error is negligible. For selected offset and wave fits, if disagreement on held-out calibration commands exceeds $1.05\times$ the mean absolute deviation, an optional check call asks $f_\theta$ to predict two held-out readings and assigns $w \in \{0.25, 0.75\}$ whenever the relative error ratio exceeds $1.5$ (Appendix~\ref{sec:coverage}).

\lead{Hard Test.} The router uses demonstration errors, action coverage and task rules. It never observes the current model's Direct error. The wave solver checks its fit on held-out demonstrations. It uses code alone if the mean normalized error is at most 0.22 and the maximum is at most 0.38. When the pressure solver passes its checks, the router uses code for Memory and Direct for Rollout and Planning. Other requests use the fallback predictor and its error estimates. The rules stay fixed across models.

\lead{Field-level inverse-variance routing (Table tennis).} Because a contact law may predict position accurately yet mispredict spin, the harness assigns a separate weight $w_j$ to each state field $j \in \{\text{pos}, \text{vel}, \text{spin}\}$. Let $c_j = E_j / B_j$ be the program's normalized calibration error ratio on $\mathcal{D}_{\text{cal}}$, and let $k_j$ be the model's typical relative error scale estimated from development groups (setting $c_j \leftarrow \max(c_j, k_j)$ outside calibration coverage). Under an independent-error approximation, the inverse-variance weight and predicted mixture error are
\begin{equation}
w_j = \frac{k_j^2}{k_j^2 + c_j^2}, \qquad
\hat{e}_{\text{mix},j} = \frac{c_j k_j}{\sqrt{c_j^2 + k_j^2}}.
\label{eq:invvar}
\end{equation}
If the average predicted score gain of $\hat{e}_{\text{mix},j}$ over $c_j$ across fields is below $1$ score point, the harness sets $w_j = 1$ for all fields and answers the entire batch locally without calling $f_\theta$ (Appendix~\ref{sec:selection}). All thresholds and decision rules are frozen prior to testing.

\begin{figure*}[t]
\centering
\includegraphics[width=\textwidth]{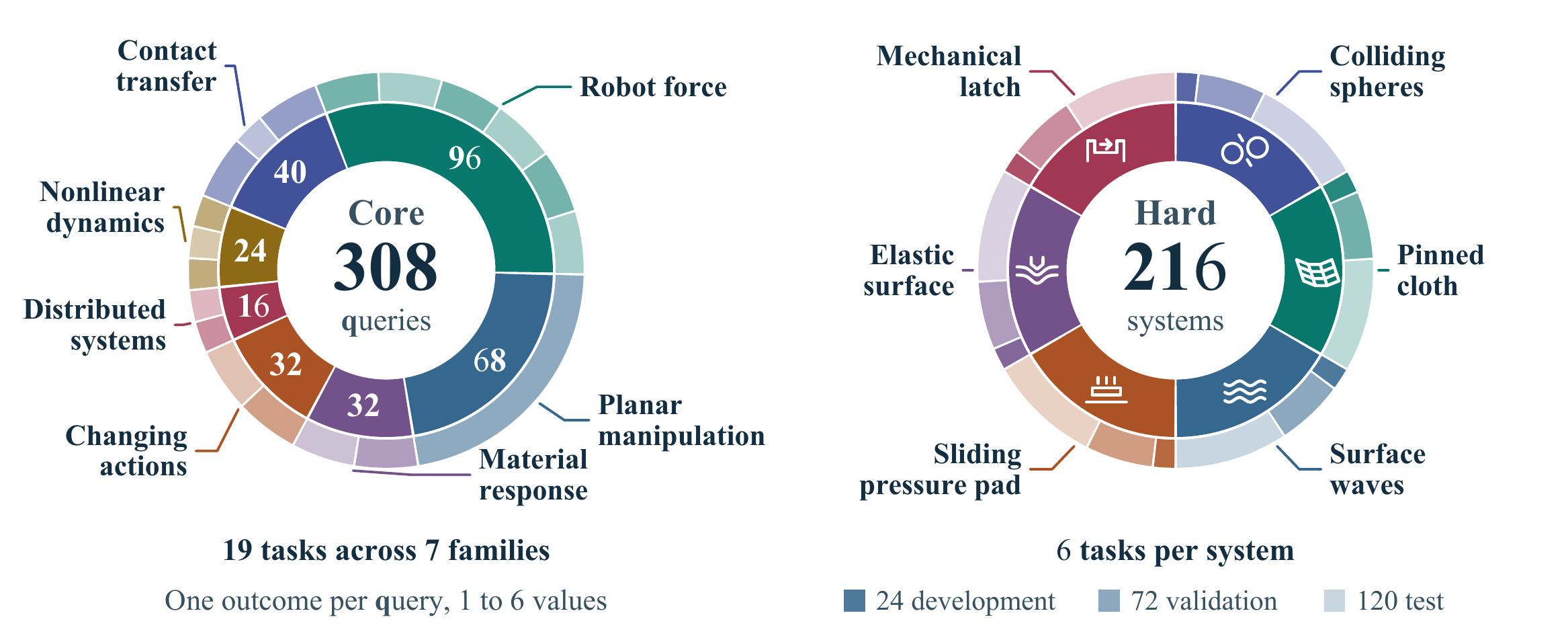}
\caption{Benchmark coverage. Core groups 308 queries by family and task. Hard groups 216 systems by family. Dark, medium and light segments in each outer sector show the development, validation and test splits. Each Hard system supports six tasks. We report Forecast on validation systems and three tasks on test systems.}
\label{fig:coverage}
\end{figure*}

\subsection{Adaptive Program Library Expansion}\label{sec:rsi}
The harness can improve a local predictor by refitting its coefficients, selecting another stored program or adding a new program. A new proposal can change the regression target, the input features or the regularization rule. The model weights $\theta$, the allowed operators $\mathcal{O}$ and the update procedure stay fixed. We use the following four steps for robot force prediction. The library $\mathcal{L}_r$ retains at most $K=3$ programs per task after each update. An update starts when new observations enter the development history $\mathcal{H}_r$.

\lead{1. Replay.} Partition the current development history $\mathcal{H}_r$ into four folds. Each $p \in \mathcal{L}_r$ is fitted on three folds and evaluated on the fourth so every record serves once as a held-out test point, yielding horizon-specific normalized errors $\ell_\Delta(p)$ and mean vector error $\bar{\ell}(p)$. Reporting errors by horizon preserves failures that emerge only at long horizons.

\lead{2. Propose.} Present the surviving specifications in $\mathcal{L}_r$ and their horizon-wise errors $\{\ell_\Delta(p)\}$ to $f_\theta$ (as one shared summary across related robot tasks). The model proposes short programs $\mathcal{P}_r$ using operators from $\mathcal{O}$. The host compiles each candidate and fits its parameters $\hat{\phi}$ separately for each task.

\lead{3. Select and retain.} Score all candidates $\mathcal{L}_r \cup \mathcal{P}_r$ on the same four folds by $\bar{\ell}(p)$, deduplicate identical prediction vectors, and retain up to $K=3$ valid programs to form $\mathcal{L}_{r+1}$. Earlier programs win ties, and the best valid program always survives even if none beats the mean predictor. If new proposals fail compilation or execution, $\mathcal{L}_r$ remains intact.

\lead{4. Repeat and freeze.} Each retained entry records its parent, admission round, and replay loss, supplying the feedback for round $r+1$. At evaluation time the library stays fixed. The harness runs the top-ranked program locally and tries the next valid entry on failure. In the robot force study, proposals use development records only.

\lead{Example and visual feedback.} On board wiping, an initial program predicted force changes $\Delta F$, whereas a later proposal predicted absolute load $F$ and subtracted current force---changing the regression target while preserving the output interface (Appendix~\ref{sec:rsicontrols}). In a separate single-edit billiard study, we also supply video frames alongside predictions and errors to isolate the effect of visual evidence during revision.

\begin{table*}[t]
\caption{Prediction scores on shared test samples at medium reasoning effort. Higher is better. Gain is the harness score minus Direct, computed before rounding. Hard gives equal weight to memory, rollout and planning. Bold marks the best method for each model.}
\label{tab:overall}
\centering
\footnotesize
\renewcommand{\arraystretch}{1.1}
\setlength{\tabcolsep}{2pt}
\begin{tabular*}{\textwidth}{@{\extracolsep{\fill}}l*{10}{r}@{}}
\toprule
& \multicolumn{5}{c}{Core (308 queries)} & \multicolumn{5}{c}{Hard Test (36 systems)}\\
\cmidrule(lr){2-6}\cmidrule(l){7-11}
Model & Direct & Code & Agent & Ours & Gain & Direct & Code & Agent & Ours & Gain\\
\midrule

GPT-6.3 Astra & 85.14 & 82.80 & 84.94 & \textbf{85.17} & +0.02 & 74.43 & 74.50 & \textbf{77.72} & 76.40 & +1.97 \\
Claude Opus 5.5 & 84.06 & 81.00 & 84.44 & \textbf{84.67} & +0.61 & 59.79 & \textbf{74.50} & 69.09 & 70.65 & +10.86 \\
Claude Opus 5.6 & 84.89 & 81.00 & \textbf{85.20} & 84.93 & +0.04 & 69.96 & 74.50 & 52.59\rlap{$^{*}$} & \textbf{74.72} & +4.76 \\
Claude Fable 5.2 & 84.49 & 82.09 & \textbf{84.95} & 84.87 & +0.38 & 69.55 & 74.50 & 62.52\rlap{$^{\dagger}$} & \textbf{74.79} & +5.24 \\
GPT-6.1 Sol & 84.41 & 81.40 & \textbf{84.60} & 84.57 & +0.16 & 70.80 & 74.50 & \textbf{75.23} & 74.36 & +3.56 \\

\bottomrule
\end{tabular*}
\par\vspace{2pt}
\parbox{\textwidth}{\footnotesize Agent denotes Codex for GPT and Claude Code for Claude. Format errors scored zero ($^{*}$35, $^{\dagger}$19). Appendix~\ref{sec:opustest} reports recovered scores.}
\par\vspace{7pt}
\caption{Inference tokens on the same samples as Table~\ref{tab:overall}. Savings compare the harness with Direct and the coding agent separately. Both use unrounded totals.}
\label{tab:efficiency}
\begin{tabular*}{\textwidth}{@{\extracolsep{\fill}}l*{10}{r}@{}}
\toprule
& \multicolumn{5}{c}{Core (308 queries)} & \multicolumn{5}{c}{Hard Test (36 systems)}\\
\cmidrule(lr){2-6}\cmidrule(l){7-11}
& \multicolumn{3}{c}{Tokens (M)} & \multicolumn{2}{c}{Saved vs.} & \multicolumn{3}{c}{Tokens (M)} & \multicolumn{2}{c}{Saved vs.}\\
Model & Direct & Agent & Ours & Direct & Agent & Direct & Agent & Ours & Direct & Agent\\
\midrule

GPT-6.3 Astra & 0.370 & 0.856 & 0.279 & 24.6\% & 67.4\% & 1.87 & 10.63 & 1.24 & 33.8\% & 88.3\% \\
Claude Opus 5.5 & 0.177 & 0.354 & 0.137 & 23.1\% & 61.4\% & 0.74 & 5.08 & 0.53 & 28.4\% & 89.5\% \\
Claude Opus 5.6 & 0.153 & 0.527 & 0.111 & 27.4\% & 78.9\% & 0.80 & 17.16 & 0.56 & 30.0\% & 96.7\% \\
Claude Fable 5.2 & 0.257 & 0.344 & 0.151 & 41.3\% & 56.2\% & 1.70 & 49.65 & 1.31 & 22.9\% & 97.4\% \\
GPT-6.1 Sol & 0.414 & 0.624 & 0.313 & 24.3\% & 49.8\% & 2.10 & 23.22 & 1.40 & 33.4\% & 94.0\% \\

\bottomrule
\end{tabular*}
\par\vspace{2pt}
\parbox{\textwidth}{\footnotesize Totals include cache reads and Core calibration calls. They exclude tool setup and upstream perception. Local execution uses no model tokens.}
\end{table*}

\subsection{Contact Replay}
Consider a scene of $N$ bodies $\mathcal{B} = \{1,\dots,N\}$ with stored initial centers $\{x_b^{(0)}\}_{b \in \mathcal{B}}$. Rather than simulating all $N$ bodies on every candidate action, the harness maintains dynamic state only for an active subset $\mathcal{S}_{\text{act}} \subseteq \mathcal{B}$ initialized to moving bodies, touching pairs, and bodies on or outside a boundary. Across requests from the same layout, $\mathcal{S}_{\text{act}}$ persists while velocities reset; a scene reset clears $\mathcal{S}_{\text{act}}$.

\lead{Detect, expand, and replay.} Before each discrete step $t$ of the local solver on active set $\mathcal{S}_k$, the harness checks whether any inactive body enters contact range (diameter $d$ plus margin $\epsilon = 10^{-10}\,\text{m}$) of an active body:
\begin{equation}
\mathcal{N}_k(t) = \{b \notin \mathcal{S}_k : \exists a \in \mathcal{S}_k,\ \|x_a^{(t)} - x_b^{(0)}\|_2 \le d + \epsilon\}.
\label{eq:contact}
\end{equation}
At the first detected crossing we add all reached bodies to the active set. An engine with a fixed object list restarts the action from its initial state. Each restart adds at least one object, so at most $N-|\mathcal{S}_0|$ restarts are possible. In one recorded layout we add a second ball at step 48 and a third at step 100.

\lead{Insertion before contact.} A solver with access to the state just before each impulse can instead insert the reached bodies at rest. It closes the set over touching neighbors and resolves contacts in the full solver's order. We test this variant separately on planar chains.

\lead{Agreement and scope.} Assume inactive bodies stay at rest until contact. The two solvers must use the same deterministic update, detect the same contacts and preserve the active state when an isolated resting body is omitted. Then the active trajectories agree up to the first crossing. Expanding before the impulse restores the same contact problem. If omitted positions stay fixed in the output, every body that moves beyond tolerance must become active. Appendix~\ref{sec:scopecheck} gives the proof and work bounds.

\lead{Reusing the contact law.} While a scene reset clears $\mathcal{S}_{\text{act}}$, the contact law $p_{\hat{\phi}}$ persists across layouts: e.g., restitution fitted on two-ball impacts transfers directly to longer collision chains. An optional inverse-identification tool estimates unknown parameters from prior contacts, retaining the prior under weak excitation and caching by object, program version, measurements, and fit settings (Appendix~\ref{sec:inverse}).

\section{Experiments}
We first compare the harness with the same foundation model answering directly. We measure prediction accuracy and token use on the same requests. Coding agents provide a second cost reference. We then compare forecasts with pretrained world models on tasks from their training domains. Separate studies isolate call allocation, program revision and contact replay.

\subsection{Selective Inference}\label{sec:accuracy}

\lead{Main test.} We generate hidden-dynamics systems from six families: \emph{colliding spheres, pinned cloth, surface waves, sliding pressure pad, elastic surface,} and \emph{mechanical latch}. The original 216 systems split into 24 for development, 72 for validation and 120 for testing (Figure~\ref{fig:coverage}). The original harness faced three tasks on each of the 120 held-out systems. Each request provides three demonstration trajectories and a sensor history. \emph{Memory} predicts four states after a gap in observation. \emph{Rollout} predicts 32 steps without feedback. \emph{Planning} commits to eight actions that should reach a goal. Each task scores $100/(1+e)$, where $e$ is the normalized error or final distance to the goal. We froze the programs, router and targets before collecting the first test predictions. Appendix~\ref{sec:hardproblems} gives one example per task.

\lead{Supporting benchmarks.} \emph{Hard Forecast} uses the 72 validation systems and asks for readings under 32 candidate commands. \emph{Core} has 308 queries in 19 tasks. Of these, 196 use public recordings of robot forces \citep{cria}, planar pushing \citep{push}, foam compression \citep{puf,biofoam,archibiofoam} and droplets. The other 112 use simulations. Its score compares the error with that of predicting zero. Appendix~\ref{sec:inventory} lists all tasks.

\lead{Methods.} \emph{Direct} predicts without tools. \emph{Code only} runs the stored programs. The coding agents can execute Python. \emph{Our harness} routes or blends the first two. The programs draw on development systems that Direct and the agents never see. We therefore compare complete systems with unequal prior information.

\lead{Shared test systems.} The Hard Test columns in Table~\ref{tab:overall} use the first six systems per family from the Fable evaluation. Gains over Direct ranged from 1.97 to 10.86 points on Hard and from 0.02 to 0.61 points on Core. In exploratory two-sided paired tests, the gains were significant for both Opus models and Fable after Holm correction across 15 comparisons. Each test pairs systems and averages the three tasks. The router used 17 direct answers, 54 mixtures and 37 code answers per model. It reused 71 Direct calls.

\lead{Larger samples.} Across the 120 test systems, the harness improved the mean Direct score by 2.06 points for Astra, 9.57 for Opus 5.5, 3.71 for Opus 5.6 and 4.28 for Fable 5.2 (Table~\ref{tab:full} and Appendix~\ref{sec:opustest}). Against code alone it gained 2.30 points with Astra, 0.71 with Opus 5.6 and 1.22 with Fable. It lost 3.91 points with Opus 5.5. We tuned the router with Astra, and it kept blending in Direct when Direct was much worse than code. On 102 Sol systems, the harness gained 3.14 points over Direct and trailed Codex by 1.19 points. These differences from zero are exploratory (Appendix~\ref{sec:opustest}).

\lead{Against coding agents.} We set three targets in advance: a gain of three points over Direct, a gap below 1.5 points to the agent and a 70\% cut in tokens. On 120 systems with Astra, the harness trailed Codex by 2.40 points and met only the token target. Opus 5.5 met all three, helped by its weak direct forecasts. Its 1.10-point lead over Claude Code was not clearly different from zero. Opus 5.6 and Fable gained more than three points over Direct, but neither gain cleared the target in the paired test. For Opus 5.6, the large lead over Claude Code came from output format. On 328 usable pairs Claude Code led by 3.19 points. For Fable we ran Claude Code on 36 systems to limit cost. The harness led by 12.27 points in the required format. This lead also came from formatting. With all answers recovered, Claude Code scored 0.66 points higher, a difference we could not distinguish from zero.

\lead{Validation.} On Hard Forecast (Table~\ref{tab:full}), the harness had lower error than Direct for all five models. It beat code alone for Astra and Opus 5.6 only. We found no clear gain over simply averaging both forecasts. Better forecasts did not always lead to better actions. The harness chose worse commands than the coding agent for every model except Astra (Table~\ref{tab:full}).

\lead{Calls and tokens.} We replay the recorded Direct replies and charge each route for the calls it needs. A blended output uses the same reply as Direct. On the shared Hard Test systems, code handled 37 of 108 requests per model. The remaining 71 calls used 23\% to 34\% fewer tokens in total than all 108 Direct calls (Table~\ref{tab:efficiency}). Response lengths vary, so the same call count can yield different token savings. On Core the harness saved 23\% to 41\% relative to Direct after setup. Including tool development made the first pass more expensive than Direct (Appendix~\ref{sec:budget}).

\lead{Coding agent costs.} The harness used 50\% to 79\% fewer tokens than coding agents on Core and 88\% to 97\% fewer on the shared Hard Test systems. Direct already avoids the agents' tool conversations. The savings relative to Direct isolate the additional reduction from skipping calls on these benchmarks.

\begin{table*}[t]
\caption{Forecast errors on ten DMControl tasks. Each of 160 starts has three action schedules. The mean weights schedules and tasks equally. Fixed actions last 3 or 15 steps. In the last schedule the action changes every 3 steps. Lower is better.}
\label{tab:probe}
\centering\small
\setlength{\tabcolsep}{2pt}
\renewcommand{\arraystretch}{1.12}
\begin{tabular*}{\linewidth}{@{\extracolsep{\fill}}l*{8}{r}@{}}
\toprule
 & \multicolumn{4}{c}{State error $\downarrow$} & \multicolumn{4}{c}{Return error per simulator step $\downarrow$}\\
\cmidrule(lr){2-5}\cmidrule(l){6-9}
Predictor & Mean & 3 fixed & 15 fixed & 15 varying & Mean & 3 fixed & 15 fixed & 15 varying\\
\midrule
TD-MPC2 MT30 & 0.405 & 0.149 & 0.520 & 0.547 & \textbf{0.0280} & \textbf{0.0224} & 0.0257 & \textbf{0.0360}\\
Newt & 0.599 & 0.232 & 0.793 & 0.771 & 0.1699 & 0.1312 & 0.2010 & 0.1774\\
\midrule
Astra Direct & \textbf{0.272} & 0.104 & \textbf{0.304} & 0.409 & 0.0296 & 0.0277 & \textbf{0.0229} & 0.0382\\
Code alone & 0.507 & 0.185 & 0.638 & 0.697 & 0.1200 & 0.1410 & 0.0854 & 0.1336\\
Harness & 0.409 & 0.150 & 0.498 & 0.578 & 0.0698 & 0.0819 & 0.0508 & 0.0766\\
\midrule
Harness + history & 0.280 & \textbf{0.103} & 0.334 & \textbf{0.402} & 0.0321 & 0.0279 & 0.0245 & 0.0440\\
\bottomrule
\end{tabular*}
\par\vspace{2pt}
\parbox{\linewidth}{\footnotesize All predictors receive the same test inputs and 32 examples per task and schedule. Only the last row uses past errors from 160 separate episodes to set blend weights. Neither harness uses a pretrained dynamics model. Bold marks the lowest error.}
\end{table*}

\lead{Transfer to Gemini.} We kept the Astra programs and routing rules fixed and replaced its direct forecasts with Gemini 4 Neon predictions. On all 308 Core queries, the score rose from 84.56 to 84.65. This change was not significant. The harness skipped five of 22 calls and used 26\% fewer tokens in replay. Appendix~\ref{sec:neon} also reports a six-system Hard pilot.

\lead{Call allocation.} On 120 systems, Astra used 235 calls for 74 direct answers and 161 blends. Code supplied the other 125 answers. We shuffled each system's three routes together across systems. This preserved calls per task, though token totals could change. The original assignments scored 75.05 against 73.50 for the shuffle. Across five models on the shared 36 systems, the corresponding gain was 1.61 points. Both gains were significant after correction in exploratory paired tests.

\lead{Blend weights.} On the same 120 systems, shuffling only within families gave 74.74. Keeping every call and setting each blend to equal weights gave 75.18. Neither difference from 75.05 was significant. The original policy has stronger support for allocation across families than for fine adjustments within them (Appendix~\ref{sec:assignment}).

\lead{Dependence on wave data.} Removing nine development demonstrations lowered the Astra score to 72.82 and the routing gain over shuffled assignments to 0.24 points. Outside waves, the harness averaged 0.55 points below Direct (Appendix~\ref{sec:routeaudit}).

\subsection{Generalization Within Dynamics Families}\label{sec:revisedtest}
\lead{Revision and reuse.} We inspected errors on the original 120 test systems to guide development. We added an elastic response model, a pressure estimator and a check for unstable plans. We froze the revision before collecting Astra replies on 36 new systems, six per family. None appeared in the original 120 or their shared subset in Tables~\ref{tab:overall} and~\ref{tab:efficiency}. The new instances share the same generators and parameter ranges. At test time the harness can fit parameters to the three supplied demonstrations. Its library and routing rules stay fixed.

\lead{Held-out performance.} The revised harness scored 76.39, compared with 73.08 for Direct, 74.20 for revised code alone and 75.19 for the original harness. The gains over Direct and the original harness both passed paired tests across systems after correction. The gain over Direct was 3.30 points, but we cannot establish a gain above three points. The revised harness used 65 of 108 calls and 41\% fewer tokens than Direct.

\lead{Tool and routing effects.} In an exploratory replay we kept the same 65 model calls and the same blend weights. Replacing the original local predictions with revised ones raised the score from 74.83 to 76.39. This gain remained significant after correction. With the original routing decisions the gain was smaller and uncertain. The Hard revisions involved developer input. We test the effect of automated feedback separately on robot forces (Section~\ref{sec:robotrevision}).

\lead{Allocation within a family.} Shuffling routes among systems in the same family reduced the mean score by 0.40 points. This test was unadjusted. Replacing the mixture weights with equal weights gave 76.51. The evidence for assigning calls is stronger than the evidence for fine adjustments to a mixture. Removing the extra wave demonstrations reduced the gain over Direct to 1.01 points. The remaining gain was uncertain. Appendix~\ref{sec:followup} details these tests.

\subsection{Pretrained World Models}
We test whether a general foundation model can forecast physical outcomes without calling a specialized world model. We compare Astra with frozen TD-MPC2 and Newt on ten DMControl tasks from their training sets \citep{tdlatent,newtwm,dmcwm}. Each predictor receives the initial observation, the action schedule and 32 labeled examples. We score two final observation channels and cumulative reward. The pretrained models use fitted state readouts and their native reward heads. We evaluate forecasts under supplied actions. We do not evaluate closed-loop control.

\lead{Forecast accuracy.} Astra Direct had the lowest mean state error and TD-MPC2 had the lowest mean return error (Table~\ref{tab:probe}). Holding the action fixed and extending the horizon from 3 to 15 steps raised Direct's state error from 0.104 to 0.304. Changing the action every three steps raised it to 0.409.

\lead{Value of the harness.} The local router compared code with a simple reference and often displaced a better direct answer. We then calibrated the blend weights using past errors from separate episodes. This reduced mean state error from 0.409 to 0.280 and return error per step from 0.0698 to 0.0321. Both reductions were significant in exploratory paired tests. The calibrated harness still used every Direct call and showed no clear gain over Direct. The state results support Astra's forecasting ability. They do not establish an advantage from routing on these tasks (Appendix~\ref{sec:nativewm}).

\subsection{Self-Improvement through Program Revision}\label{sec:robotrevision}
We test whether adding programs improves later forecasts over reselecting from the original library. We also test the value of showing the model replay results. Within each study, the two proposal conditions use the same number of calls and candidates. Reselection needs no new model calls.

\begin{table}[!ht]
\caption{Program updates in two independent studies. Higher scores are better. Compare methods within each column. Gain compares proposals with feedback to reselection.}
\label{tab:rsi}
\centering\footnotesize
\renewcommand{\arraystretch}{1.12}
\setlength{\tabcolsep}{1.5pt}
\begin{tabular*}{\linewidth}{@{\extracolsep{\fill}}lrr@{}}
\toprule
Library update & Robot force & New dynamics\\
\midrule
Reselect existing programs & 62.37 & 70.28\\
Propose without feedback & 62.24 & \textbf{96.32}\\
Propose with feedback & \textbf{62.39} & 96.26\\
\midrule
Gain over reselection & $+0.02$ & $+25.98$\\
\bottomrule
\end{tabular*}
\end{table}

\lead{Robot force.} On 17 previously studied tasks, programs predict force changes 2, 6 and 18 frames ahead from recent forces, tool travel and command displacement. Each task provides 40 records for fitting and selection. Across 12 paired runs of two proposal rounds, feedback improved the mean score by 0.15 points over proposals without feedback. The gain was significant across runs on these fixed tasks. Reselecting the original four programs scored nearly as well as revision with feedback (Table~\ref{tab:rsi}). A separate replay showed that refitting alone explained most of the initial gain (Appendices~\ref{sec:rsicontrols} and~\ref{sec:feedbacktest}).

\lead{New dynamics.} We reset the library to three linear programs for each of eight synthetic families. Astra receives four trials and proposes four feature sets. The harness selects a program by replay and freezes it for the next eight trials. For delayed actuation, the new program used a command from three steps earlier. The original programs could look back only two steps.

With feedback, seven families improved over reselection and backlash regressed. The mean gain of 25.98 points fell short of significance after correction. Proposals without explicit errors scored slightly higher. A post hoc regression using all available features scored 91.06 without a proposal call. These results suggest that access to richer features explains much of the gain. We found no additional benefit from explicit errors in this study (Appendix~\ref{sec:coldstart}).

\subsection{Contact Replay}
We replayed recorded billiard layouts under changes in launch speed and direction. A full MuJoCo simulation supplied the reference for each action. Both solvers shared the same initial state and contact law.

\lead{Accuracy.} Our solver added balls as contact spread. It matched the full simulation's positions and contact pairs while simulating 333 of 766 balls. Two baselines fixed a set of balls in advance with the same budget, and both produced trajectory errors. In 3D chains, repeating the contact check preserved all tested trajectories within tolerance (Appendices~\ref{sec:replaytables} and~\ref{sec:3d}).

\lead{Cost.} Simulating fewer bodies did not consistently reduce runtime, since each expansion required another replay. Starting from images, we also found no consistent saving in construction time or tokens (Appendix~\ref{sec:build}).

\lead{Scaling.} We tested 96 planar chains in scenes with 16 to 256 bodies. Restarting at each new contact and inserting bodies before the impulse both matched every state and impulse event. With a spatial index and 256 bodies, insertion took 47\% of full execution time for a four-body chain and 151\% for a 128-body chain. The cost of tracking contacts can outweigh the savings from a smaller simulation (Appendix~\ref{sec:scopecheck}).

\subsection{Limitations}
Our main benchmarks start from structured observations. The cost and accuracy of extracting physical state from unfamiliar videos remain open questions. Hard tests new instances of six known dynamics families. We study adaptation to new dynamics only in scalar systems. Contact replay assumes that inactive bodies remain still until contact.

\section{Conclusion}
A general foundation model can serve two roles in physical prediction. It can forecast the outcome of an action directly, and it can write a program that the harness fits to observations and reuses across actions. The harness keeps the model weights fixed. It adapts by changing when it calls the model, the programs it retains and the bodies it simulates.

Before each forecast, the harness uses past errors and task rules to choose between code, direct prediction and a blend. Only code can skip the call. On Hard, assigning calls to specific systems improved accuracy over shuffling the same number of calls across systems. The evidence was weaker within individual dynamics families. On 36 new systems, the revised harness raised Astra's score from 73.08 to 76.39 while using 41\% fewer inference tokens. Extra wave demonstrations explained much of this gain. On DMControl, Astra Direct achieved the lowest mean state error, and the calibrated router retained every call.

\begin{samepage}
New observations can reveal a gap in the program library. For robot force prediction, reselecting an existing program nearly matched two rounds of revision. In the delayed actuation task, the response depended on a command issued three steps earlier. The original programs could look back only two steps. Astra proposed a program that included the missing command. Across eight synthetic families, expanding the library produced a large but uncertain gain. Supplying explicit errors added little beyond the observed trials.
\end{samepage}

For collision prediction, the harness uses contact to decide when a body needs to enter the simulation. We show that the active and full simulations agree under explicit assumptions on contact detection, impulse order and resting bodies. In the billiard tests, the solver matched every position and contact pair while simulating 333 of 766 balls. Fixed subsets of the same size introduced errors. Inserting bodies at first contact saved time on short chains and slowed execution on long chains.

Future work could use replay to distinguish a poor parameter fit from a missing physical dependency. The harness could then decide when to refit a program and when to ask the model for a new one.

\section*{Impact Statement}
Tracking failures and inaccurate parameters can cause repeated errors. Physical control applications need independent checks on the initial state and predicted motion.

\bibliography{references}
\bibliographystyle{icml2027}

\clearpage
\appendix
\onecolumn
\small

\newcounter{demono}
\newcommand{\clipstrip}[3]{%
\par\noindent\begin{minipage}{\linewidth}
\centering\includegraphics[width=\linewidth]{media/#1.pdf}\par
\raggedright\small\stepcounter{demono}\textbf{Example \arabic{demono} $\cdot$ #2.} #3\par
\end{minipage}\par\smallskip}

\clearpage
\section{Benchmark Inventory}\label{sec:inventory}
\lead{Evaluation sets.} Tables~\ref{tab:overall} and~\ref{tab:efficiency} compare five models on 308 Core queries and a shared subset of Hard Test. The subset contains the first six systems per family from the original 120. Each system contributes three requests. Section~\ref{sec:revisedtest} evaluates the revised harness on 36 additional systems from the same families. The two groups of 36 share no systems.

\lead{Guide to the results.} Appendix~\ref{sec:coverage} gives the call counts for Tables~\ref{tab:overall} and~\ref{tab:efficiency}. Section~\ref{sec:nativewm} describes the forecasts in Table~\ref{tab:probe}. The two columns in Table~\ref{tab:rsi} come from separate experiments on robot forces (Appendix~\ref{sec:feedbacktest}) and new dynamics (Appendix~\ref{sec:coldstart}). The ancillary files contain the main scores and costs in \texttt{table1.csv} and \texttt{table2.csv}. The earlier Core runs appear separately in \texttt{core\_archive.csv}.

\subsection{Core}
Core contains 308 scored queries and 568 scalar outputs. The first 196 queries use measurements. The other 112 use simulations. Each row lists a task, its inputs and the complete range of query IDs. The last two columns give the number of queries and the number of values per answer. Prefix each ID with C.

\begin{center}
\footnotesize
\setlength{\tabcolsep}{2pt}\renewcommand{\arraystretch}{1.15}
\begin{tabular*}{\linewidth}{@{\extracolsep{\fill}}llllrr@{}}
\toprule
IDs & Task & Input & Target & Queries & Values\\
\midrule

\addlinespace[3pt]\multicolumn{6}{@{}l}{\textbf{Robot force}}\\
001--016 & Bottle press & Force and tool history & Force change, 6 frames & 16 & 1 \\
017--032 & USB-C insertion & Force and tool history & Force change, 6 frames & 16 & 1 \\
033--048 & Board wiping & Force and tool history & Force change, 6 frames & 16 & 1 \\
049--064 & Zipper motion & Force and tool history & Force change, 6 frames & 16 & 1 \\
065--080 & Drawer pull & Force and tool history & Force change, 6 frames & 16 & 1 \\
081--096 & Microwave operation & Force and tool history & Force change, 6 frames & 16 & 1 \\
\addlinespace[3pt]\multicolumn{6}{@{}l}{\textbf{Planar manipulation}}\\
097--164 & Real PushT & State and recorded push & Planar shift, 3 frames & 68 & 2 \\
\addlinespace[3pt]\multicolumn{6}{@{}l}{\textbf{Material response}}\\
165--180 & Foam compression & Force at depths 3--12 mm & Force rise to 24 mm & 16 & 1 \\
181--196 & Droplet spread & Two trials and new flow conditions & Change in peak spread ratio & 16 & 1 \\
\addlinespace[3pt]\multicolumn{6}{@{}l}{\textbf{Contact transfer}}\\
197--212 & Five spheres & Speed, mass, restitution and gaps & Sphere 3 shift at 0.65 s & 16 & 1 \\
213--220 & Fixed chain & Launch speed at fixed spacing & Five final positions & 8 & 5 \\
221--236 & Oblique impact & Speed and disk offset & Disk 2 shift at 0.60 s & 16 & 2 \\
\addlinespace[3pt]\multicolumn{6}{@{}l}{\textbf{Nonlinear dynamics}}\\
237--244 & Pendulum & Initial state, length, drag and gravity & Angle at 0.15 and 1.50 s & 8 & 2 \\
245--252 & Duffing spring & Initial state, stiffness and damping & Position at 0.10 and 1.00 s & 8 & 2 \\
253--260 & Hertz contact & Impact speed, mass and stiffness & Position at 3 and 30 ms & 8 & 2 \\
\addlinespace[3pt]\multicolumn{6}{@{}l}{\textbf{Distributed systems}}\\
261--268 & Cloth pull & Corner displacement & Two free corners in 3D & 8 & 6 \\
269--276 & Tank motion & Tank acceleration & Mean depth in five zones & 8 & 5 \\
\addlinespace[3pt]\multicolumn{6}{@{}l}{\textbf{Changing actions}}\\
277--292 & Slider & Speed, heading, drag and duration & Planar displacement & 16 & 2 \\
293--308 & Ball bounce & Launch velocity and height & 3D shift at 0.55 s & 16 & 3 \\

\bottomrule
\end{tabular*}
\end{center}

\lead{Observation history.} The six robot tasks use force magnitudes at four times and measurements of tool and command motion. The target is the signed change in force magnitude six frames later. The foam task provides forces up to 12 mm of compression. These 112 queries have no future command. The other 196 queries include an action or a change in conditions.

\lead{Calibration and scoring.} Each task has eight calibration queries, except PushT, the fixed chain, cloth and tank motion, with ten each. These 160 queries are separate from the 308 scored queries. Within a task we average vector errors by group before averaging groups. Several material queries share a group. Earlier experiments informed the design of Core.

\lead{Query index.} The ancillary files include \texttt{core\_queries.csv}. Each ID maps to a task key, a zero-based row in that task, the original group label and the output size. Group labels are local to each task. The video studies and the robot force revision study use separate protocols.
\clearpage
\subsection{Hard}\label{sec:hardlist}
Each simulated family has four development systems, twelve validation systems and twenty test systems. The five-model Forecast comparison uses the validation split. The Test columns of Tables~\ref{tab:overall} and~\ref{tab:full} use the test split. Each system supports all six tasks below. The systems share a family, but their parameters and initial conditions can differ.
\begin{center}
\begin{tabular*}{\linewidth}{@{\extracolsep{\fill}}llll@{}}
\toprule
Family & Development & Validation & Test\\
\midrule

Colliding spheres & D001--004 & V001--012 & T001--020 \\
Pinned cloth & D005--008 & V013--024 & T021--040 \\
Surface waves & D009--012 & V025--036 & T041--060 \\
Pressure pad & D013--016 & V037--048 & T061--080 \\
Elastic surface & D017--020 & V049--060 & T081--100 \\
Mechanical latch & D021--024 & V061--072 & T101--120 \\

\midrule
Total & 24 & 72 & 120\\
\bottomrule
\end{tabular*}
\end{center}
\lead{System index.} The file \texttt{hard\_systems.csv} maps each ID to its original index and system key. It includes the earlier key for all 96 reused systems. The agent sees no family name, index, simulator or hidden state.

\lead{Sensors.} Forecast uses a single signed reading at three times after each reset. The other tasks use four readings per step. They begin with three demonstrations of 16 actions each. The agent sees a table of nine possible commands. A zero command allows motion to continue.
\begin{center}
\footnotesize
\begin{tabular*}{\linewidth}{@{\extracolsep{\fill}}lll@{}}
\toprule
Family & Control & Four readings\\
\midrule

Colliding spheres & Impulse on the first sphere & First position in 3D and sum of displacement norms \\
Pinned cloth & Pull and release a corner & Corner motion in 3D and nearby vertical motion \\
Surface waves & Local wave excitation & Surface height at four sites \\
Pressure pad & Move a loaded pad & Pressure summed in each quadrant \\
Elastic surface & Deform a patch & Center motion in 3D and nearby vertical motion \\
Mechanical latch & Drive coupled springs & Positions at four sites \\

\bottomrule
\end{tabular*}
\end{center}

\lead{Tasks.} The 216 systems define 1,296 system and task pairs. Control conditions do not add tasks. The validation split contains 432 pairs. The test split contains 720 pairs. We report Memory, Rollout and Planning on it, which gives 360 pairs.
\begin{center}
\footnotesize
\renewcommand{\arraystretch}{1.2}
\begin{tabular*}{\linewidth}{@{\extracolsep{\fill}}lp{.40\linewidth}p{.40\linewidth}@{}}
\toprule
Task & Input & Required response\\
\midrule
Forecast & 12 reset trials, 32 candidate commands & Predict readings at frames 8, 15 and 25 for each command.\\
Rollout & 8 past steps and 32 future actions & Predict 32 four-channel vectors without feedback.\\
Planning & 8 past steps and a four-channel goal & Commit to 8 actions at once.\\
Interaction & Same start and goal as Planning & Choose one action at a time. Observe its effect before the next choice.\\
Memory & 14 actions, last 6 observations hidden, then 4 more actions & Predict the next 4 vectors. A control restores the missing observations.\\
Adaptation & 8 past steps, then 20 actions revealed one at a time & Predict each next vector before seeing its value. The dynamics can change without warning.\\
\bottomrule
\end{tabular*}
\end{center}

\lead{Scoring.} Each task scores $100/(1+e)$. Forecast applies this transform to each system before averaging. Table~\ref{tab:full} reports the normalized error before this transform. The other tasks scale absolute errors by each channel's standard deviation in the demonstrations. Planning and Interaction use terminal distance to the goal. Adaptation averages two scores after a change in parameters or actuator response. A stable branch serves as a control. We give each task and family equal weight. Time steps from one system remain paired.
\clearpage
\subsection{Hard Validation}\label{sec:hardvalidation}
We replayed all six tasks on the same 72 validation systems. Each task carries the same weight. Only Forecast uses recorded Astra calls. For the other five tasks, local programs receive observations and actions. The code baseline uses the original programs and disables Astra on Forecast. The fixed update rule fits a linear model to demonstrations and observed transitions. The adaptive rule also compares six predictors on the last five observed transitions. It gives more weight to predictors with smaller recent errors in each channel. This update uses only observations within the current episode.

\begin{center}
\footnotesize
\begin{tabular*}{\linewidth}{@{\extracolsep{\fill}}lrrrrrrr@{}}
\toprule
Method & Forecast & Rollout & Planning & Interaction & Memory & Adaptation & Overall\\
\midrule

Harness, fixed rule & 86.74 & 60.49 & 68.33 & 73.09 & 65.10 & 70.63 & 70.73 \\
Code, adaptive rule & 85.97 & 60.49 & 68.33 & 73.09 & 65.10 & 73.18 & 71.03 \\
Harness, adaptive rule & 86.74 & 60.49 & 68.33 & 73.09 & 65.10 & 73.18 & 71.15 \\

Harness, revised tools & 86.74 & 67.84 & 77.59 & 80.41 & 72.50 & 73.18 & 76.38 \\

\bottomrule
\end{tabular*}
\end{center}

\lead{Prediction and control.} In the original library, Rollout and Memory compare three predictors on each demonstration in turn. The candidates fit a linear model with or without the current history, or repeat the last reading. Planning ranks 512 action sequences by predicted terminal error. Interaction repeats the search after each observation.

\lead{Revised tools.} We kept Forecast and Adaptation fixed and changed the local predictors and search procedures. The revised library uses a wave response model, a pressure model and an ensemble of predictors for other cases. It raised the six-task mean from 71.15 to 76.38. The largest gains came from waves and pressure pads. The family-level test did not establish a gain (two-sided family sign flips, $p=0.188$). The last pressure update alone added 0.25 points ($p=0.322$ across systems). Section~\ref{sec:harddev} describes the tools.

\lead{Trade-off.} With the original library, the adaptive rule raised the overall score by 0.42 points. On the stable control it lowered the score from 74.16 to 73.43. With the same adaptive rule, adding Astra to Forecast changed the overall score by 0.13 points. We found no clear advantage over code alone.

\lead{Paired analysis.} We flipped the sign of each family difference and enumerated all 64 combinations. The two-sided tests gave $p=0.031$ for the adaptive rule against the fixed rule and $p=0.5625$ for adding Astra. These validation comparisons are exploratory. All harness rows share the same Forecast responses. We have no six-task comparison against Direct or a coding agent.

\lead{Call accounting.} Forecast used 28 direct outputs, 32 mixtures and 12 code outputs. The 60 direct calls and two checks used 1,017,758 total tokens and 224,158 uncached tokens. Recorded calls took 2,289 seconds in sum. Local replay took 51 seconds with the original adaptive library and 282 seconds with the revised tools. These sums estimate serial inference cost. The local programs made no model calls on the five other tasks.

\lead{Observation feedback.} To isolate the effect of seeing the environment, we repeated Interaction with the same eight decisions and 512 candidate sequences per decision. One controller updated its history with the next observation. The other used its own predicted reading. Both chose the same first action on all 72 systems. Observations raised the mean score from 70.01 to 73.09. Five families improved, but water waves declined. The paired difference was clearer across systems than across families. The fraction reaching the goal changed from 20/72 to 23/72.

\lead{Predictor weights.} We kept the same six predictors and replaced the weights from recent errors with equal weights. Weighting by recent errors raised Adaptation from 71.50 to 73.18. All six families improved. On the stable control, the weighted model scored 73.43 against 67.46 for equal weights. The simpler linear update still scored higher on that control. These comparisons measure the use of feedback within an episode. The library stayed fixed.

\clearpage
\subsection{Direct and Tool Predictions}\label{sec:harddev}
We compared four methods on 24 development systems, four per family. Each system contributes one Memory, Rollout and Planning query. We average the three scores within each system and weight all systems equally. We used these data to refine the tools and select routes. This comparison is exploratory.

\begin{center}
\footnotesize
\setlength{\tabcolsep}{2pt}
\begin{tabular*}{\linewidth}{@{\extracolsep{\fill}}lrrrrrrrr@{}}
\toprule
Method & Memory & Rollout & Planning & Mean & Calls & Tokens & Uncached & Seconds\\
\midrule

Direct & 72.26 & 68.83 & 75.49 & 72.19 & 72 & 1,247,055 & 509,519 & 3,366 \\
Code only & 75.67 & 68.53 & 77.78 & 73.99 & 0 & 0 & 0 & 56 \\
Codex & 78.52 & 73.48 & 81.12 & 77.71 & 72 & 6,851,867 & 828,217 & 4,764 \\
Harness & 77.50 & 73.95 & 81.21 & 77.56 & 47 & 810,351 & 317,551 & 2,050 \\

\bottomrule
\end{tabular*}
\end{center}

\lead{Inputs.} Direct and Codex use GPT-6.3 Astra at medium reasoning effort. Both see the same demonstrations, history and task instructions. Codex can run Python. Code only and the harness share a library. The wave tool also draws on nine demonstrations from three other development systems. Direct and Codex lack this extra information. The comparison measures the combined effect of tools, prior examples and routing.

\lead{Water waves.} We estimated the response of each sensor to each action. The program sums these responses over the action history. It fits gain and damping to the current system. We held out one demonstration at a time and used the residuals to revise the program with Claude Fable 5.2 at medium effort. The tool runs only if mean and worst normalized errors stay below 0.22 and 0.38, respectively. For Planning, it matches two four-action sequences to the target under the fitted model. The wave score rose from 59.97 to 84.97. A separate hand-written solver reached 86.15. These results leave the contribution of program revision alone unresolved.

\lead{Pressure pads.} Fable also proposed a model for repeated presses and release. It estimates each sensor's response from its previous reading and the current command. Using this tool on all three pressure tasks gave an overall score of 76.95 across the six families. We retained it for short Memory queries and used Direct for pressure Rollout and Planning. This choice raised the overall score from 77.30 before the pressure update to 77.56. The gain was uncertain.

\lead{Routing and cost.} For other systems, the harness uses demonstration errors and action coverage to choose code, Direct or a weighted average. Planning always selects a single plan. The harness returned 23 direct answers, 24 mixtures and 25 code answers. We replayed 47 recorded Direct calls. Seconds sum recorded client times and local computation to estimate serial runtime. Model tokens exclude offline tool development. Direct alone saved 5.60 million tokens relative to Codex. Routing saved a further 0.44 million.

\lead{Paired tests.} The harness scored 5.36 points above Direct, 3.56 above code and 0.15 below Codex. We tested three margins by enumerating one-sided sign flips over systems with Holm correction. Only total token savings above 70\% passed ($88.17\%$, adjusted $p=0.018$). We could not establish a lead above three points over Direct or a deficit below 1.5 points against Codex (both adjusted $p=0.327$). Flipping whole families gave no significant result. Systems share wave demonstrations, so evidence across families remains limited.

\clearpage
\subsection{Held-Out Systems}\label{sec:hardtest}
We froze the pressure and wave programs, the route selection rules, the prompts and the three margins before requesting test predictions. Each of the six families supplied 20 new systems. All 120 systems contributed all three tasks. The 120-system Astra mean in Table~\ref{tab:full} gives each task and system equal weight. We kept the library fixed during this evaluation. We later used these errors to revise it for a separate test on 36 new systems (Section~\ref{sec:revisedtest}). The test covers new parameters and initial states within the six families.

\lead{Inputs.} We used GPT-6.3 Astra at medium effort for both Direct and Codex. Both saw the same three demonstrations, action table and task history. Codex could execute Python and used tools in 172 of 360 sessions. The two methods with stored programs could also use wave responses from nine development demonstrations. The comparison therefore includes the effect of prior data.

\lead{Task design.} Memory asks for four observations after a six-step gap. Rollout asks for 32 observations without feedback. Planning asks for eight actions that reach a target. The evaluator measures error on four channels. Only the evaluator sees the hidden dynamics. We did not run Forecast, Interaction or Adaptation on this split.

\lead{Calls.} We collected 360 Direct and 360 Codex responses. One Direct session used a prohibited tool and scored zero. The harness had selected code on that query and never requested the Direct answer. We replayed the frozen policy with the same Direct responses. It returned 74 direct outputs, 161 mixtures and 125 code outputs. The 235 calls include all mixtures. Seconds estimate serial runtime by adding measured session times and local computation. Token counts exclude tool development. The local programs use CPU time.

\lead{Three planned tests.} We paired methods by system. Each score difference subtracts the comparator from the harness. We tested whether each effect exceeded its margin. For the token test we subtracted harness tokens from 30\% of Codex tokens within each system. The reported saving uses the ratio of total counts. We used one million random sign flips of the paired differences at each margin and applied Holm correction across the three one-sided tests. The last column gives unadjusted results from all 64 joint flips of the six families.

\begin{center}
\small
\begin{tabular*}{\linewidth}{@{\extracolsep{\fill}}lrrrrr@{}}
\toprule
Comparison & Margin & Estimate & System $p$ & Holm $p$ & Family $p$\\
\midrule

Score vs. Codex & $-1.50$ & $-2.40$ & 0.897 & 1.000 & 0.672 \\
Score vs. Direct & $+3.00$ & $+2.06$ & 0.869 & 1.000 & 0.656 \\
Token savings vs. Codex & 70.00\% & 88.04\% & $<0.001$ & $<0.001$ & 0.078 \\

\bottomrule
\end{tabular*}
\end{center}

\lead{Interpretation.} Only total token savings cleared the planned margin at the system level. Direct alone used 27.76 million fewer tokens than Codex. The harness saved another 2.16 million by skipping 125 calls. Excluding cached inputs, the harness saved 62.20\% relative to Codex. None of the three tests passed at the family level.

\lead{Exploratory comparisons.} We separately tested score differences against zero using two-sided system sign flips and a new Holm correction for three comparisons. The harness gained 2.06 points over Direct ($p=0.013$) and 2.30 over code ($p<0.001$). It trailed Codex by 2.40 points ($p=0.002$). The gain over Direct fell from 5.36 points in development to 2.06 on test. Without water waves, the other five families averaged 0.55 points below Direct. These observations limit claims about transfer to new families.

\clearpage
\subsection{Model Comparisons and Coverage}\label{sec:opustest}
We repeated the three-task comparison with Claude Opus 5.5, Opus 5.6, Fable 5.2 and GPT-6.1 Sol at medium effort. All user prompts matched the Astra study byte for byte. We kept the same programs, router, scoring rules and margins. The test systems were already known from the Astra evaluation. We made no changes to the harness for any model.

\lead{Coverage.} Both Opus models have all 720 replies. Fable has all 360 Direct replies, which also determine the harness output. Claude Code with Fable covers 36 of the 120 systems, as described at the end of this section. Sol has 334 Direct and 328 Codex replies. We report it separately from the planned tests.

\lead{Tools and calls.} Direct had no tools. Claude Code could run inline Python through Bash. It requested tools in 262 of 360 sessions with Opus 5.5 and 355 with Opus 5.6. The client logged permission denials in 249 and 256 sessions. On the full panel, the fixed router produced 74 direct answers, 161 mixtures and 125 code answers, with 235 Direct calls. The router sees only support data, so its choices do not adapt to the quality of a model's direct forecasts.

\lead{Three planned tests.} We used the one-sided system tests from Appendix~\ref{sec:hardtest} and applied Holm correction within each model. Each answer must pass the same parser. Invalid answers score zero. For Fable the two tests against Claude Code use 36 systems and the test against Direct uses all 120. We did not correct across models.

\begin{center}
\small
\begin{tabular*}{\linewidth}{@{\extracolsep{\fill}}lrrrrrr@{}}
\toprule
& \multicolumn{2}{c}{Score vs. agent (margin $-1.5$)} & \multicolumn{2}{c}{Score vs. Direct (margin $+3$)} & \multicolumn{2}{c}{Tokens vs. agent (margin 70\%)}\\
Model & Estimate & Holm $p$ & Estimate & Holm $p$ & Saving & Holm $p$\\
\midrule

Astra & $-2.40$ & 1.000 & $+2.06$ & 1.000 & 88.04\% & $<0.001$ \\
Opus 5.5 & $+1.10$ & 0.009 & $+9.57$ & $<0.001$ & 90.67\% & $<0.001$ \\
Opus 5.6 & $+22.46$ & $<0.001$ & $+3.71$ & 0.235 & 96.48\% & $<0.001$ \\
Fable 5.2\rlap{$^{\dagger}$} & $+12.27$ & $<0.001$ & $+4.28$ & 0.104 & 97.36\% & $<0.001$ \\

\bottomrule
\end{tabular*}
\par\vspace{2pt}
\parbox{\linewidth}{\footnotesize $^{\dagger}$Agent and token columns use 36 systems.}
\end{center}

Opus 5.5 cleared all three margins at the system level. When we flipped whole families, only its token saving had $p<0.05$ (unadjusted $p=0.031$). The family tests gave 0.328 against Claude Code and 0.094 against Direct.

\lead{Differences from zero.} The next table is exploratory. It gives harness score minus comparator with two-sided system tests, corrected across three comparisons within each model. Sample sizes match Table~\ref{tab:full}. The last column gives the share of Direct tokens saved by skipping calls.

\begin{center}
\small
\begin{tabular*}{\linewidth}{@{\extracolsep{\fill}}lrrrrrrr@{}}
\toprule
& \multicolumn{2}{c}{vs. Direct} & \multicolumn{2}{c}{vs. Code only} & \multicolumn{2}{c}{vs. Coding agent} & Tokens saved\\
Model & Difference & Holm $p$ & Difference & Holm $p$ & Difference & Holm $p$ & vs. Direct\\
\midrule

Astra & $+2.06$ & 0.013 & $+2.30$ & $<0.001$ & $-2.40$ & 0.002 & 34.69\% \\
Opus 5.5 & $+9.57$ & $<0.001$ & $-3.91$ & $<0.001$ & $+1.10$ & 0.312 & 29.29\% \\
Opus 5.6 & $+3.71$ & $<0.001$ & $+0.71$ & 0.045 & $+22.46$ & $<0.001$ & 30.56\% \\
Fable 5.2 & $+5.24$ & 0.007 & $+0.29$ & 0.694 & $+12.27$ & $<0.001$ & 22.90\% \\
Sol & $+3.14$ & 0.003 & $+0.41$ & 0.300 & $-1.19$ & 0.300 & 34.07\% \\

\bottomrule
\end{tabular*}
\end{center}

\lead{When routing hurts.} Opus 5.5 gave the weakest direct forecasts, with a mean of 59.27. Its Direct replies had a median of about 620 output tokens, against 1,369 for Opus 5.6. Scores were stable across three collection periods. On the 74 queries sent to Direct, the harness scored 70.0 and code would have scored 83.1. On the 161 mixtures the scores were 60.2 and 62.9. A router that estimates each model's direct error could avoid part of this loss. We did not test one, since any change would use these test results.

\lead{Output format.} Some Claude Code replies placed an explanation beside the prediction. In a separate analysis we accepted a reply if it contained a single complete JSON array of the required shape and type. We changed no numbers and ignored intermediate tool outputs. Opus 5.6 failed the original parser on 67 Memory, 32 Rollout and 23 Planning queries.

\begin{center}
\small
\begin{tabular*}{\linewidth}{@{\extracolsep{\fill}}lrrrrrrr@{}}
\toprule
& \multicolumn{3}{c}{Agent replies} & \multicolumn{2}{c}{Agent score, 360 queries} & \multicolumn{2}{c}{Usable pairs}\\
Model & Invalid & Recovered & Usable & Required format & Recovered & Agent & Harness\\
\midrule

Astra & 0 & 0 & 360 & 77.45 & 77.45 & 77.45 & 75.05 \\
Opus 5.5 & 2 & 2 & 360 & 67.74 & 67.99 & 67.99 & 68.84 \\
Opus 5.6 & 122 & 90 & 328 & 51.00 & 70.13 & 76.97 & 73.78 \\

\bottomrule
\end{tabular*}
\end{center}

For Opus 5.6 the harness led by 3.33 points after recovery on all queries (Holm $p=0.015$) and trailed by 3.19 on the 328 usable pairs ($p<0.001$). Restricting the sample to usable pairs changes the mix of tasks. For Opus 5.5 recovery left the difference at 0.85 points, which was not significant.

\lead{Cost.} Most of the token savings against Claude Code come from Direct, which avoids tool conversations. With Opus 5.6, Direct used 51.12 million fewer tokens and skipping 125 calls saved another 0.83 million. With Opus 5.5 the two amounts were 16.05 and 0.71 million. We kept the first completed response per prompt. For Opus 5.6 we retried 27 timed-out attempts across 26 Claude Code queries. The client did not report their full usage, so costs exclude them. Runtime depends on concurrent workloads and tool permissions.

\lead{Sol on 102 systems.} Collection stopped with 662 of 720 replies. We kept each roster position with both methods and all three tasks present in all six families. This left 17 positions per family. We chose this rule after collection, so these tests are exploratory. The harness gained 3.14 points over Direct (Holm $p=0.003$). Its differences from code and Codex were inconclusive. Direct used 5.99 million tokens and Codex used 63.45 million. The harness reused 200 Direct replies and skipped 106 calls, saving another 2.04 million tokens relative to Direct. We exclude interrupted attempts with no usage record.

\lead{Format recovery on the shared test set.} On the 36 systems in Table~\ref{tab:overall}, Claude Code with Opus 5.6 failed the format check on 35 of 108 replies. We recovered 25 predictions. On the 98 usable pairs, Claude Code scored 78.29 and the harness scored 75.86. For Fable we recovered all 19 rejected predictions. Claude Code scored 75.44 and the harness scored 74.79 on all 108 pairs.

\lead{Fable on 36 systems.} Account limits stopped Claude Code with Fable after 69 of the 360 planned replies. Before scoring any of them, we reduced the panel to the first six test systems in each family. This gives 36 systems and 108 replies. The 69 existing replies all fall in this set, and we collected the other 39 with the same prompts and settings. We never average these results with those on 120 systems. The table compares all methods on the same 36 systems.

\begin{center}
\small
\begin{tabular*}{\linewidth}{@{\extracolsep{\fill}}lrrrrrrrr@{}}
\toprule
& \multicolumn{4}{c}{Score} & & & \multicolumn{2}{c}{Tokens (millions)}\\
Method & Memory & Rollout & Planning & Mean & Invalid & Calls & Total & Uncached\\
\midrule

Direct & 70.49 & 66.22 & 71.93 & 69.55 & 0 & 108 & 1.70 & 1.63 \\
Code only & 75.02 & 69.24 & 79.24 & 74.50 & 0 & 0 & 0.00 & 0.00 \\
Claude Code & 48.73 & 67.62 & 71.22 & 62.52 & 19 & 108 & 49.65 & 10.01 \\
Claude Code, recovered & 77.53 & 71.97 & 76.83 & 75.44 & 0 & 108 & 49.65 & 10.01 \\
Our harness & 75.42 & 69.77 & 79.18 & 74.79 & 0 & 71 & 1.31 & 1.26 \\

\bottomrule
\end{tabular*}
\end{center}

In the required format the harness led Claude Code by 12.27 points (two-sided Holm $p<0.001$). Claude Code placed text beside the array in 19 replies, 14 of them on Memory, and each scored zero. All 19 contained a complete answer. After recovery, Claude Code led by 0.66 points (exploratory $p=0.62$, uncorrected). With 36 systems, this does not show that the two methods are equal. The harness used 97\% fewer tokens in total and 87\% fewer uncached tokens. On these systems it gained 5.24 points over Direct (Holm $p=0.007$) and 0.29 over code alone ($p=0.69$). On all 120 systems Fable scored 69.70 with Direct, 72.75 with code and 73.97 with the harness. The gains before rounding were 4.28 over Direct and 1.22 over code. On 36 systems the harness used 17 direct answers, 54 mixtures and 37 code answers.

\clearpage
\subsection{Hard Test Examples}\label{sec:hardproblems}
These examples use the first test system in each of three families from Table~\ref{tab:overall}. We chose them to illustrate three routing decisions. The model sees a table of nine actions, three demonstrations of 16 actions each and the current history. It receives no family name or equations. The action IDs below index the supplied table. The file \texttt{hard\_examples.json} contains the full inputs, predictions and reference values.

\smallskip
\noindent\begin{tabular*}{\linewidth}{@{\extracolsep{\fill}}lrrrrrrrrr@{}}
\toprule
Action ID & 0 & 1 & 2 & 3 & 4 & 5 & 6 & 7 & 8 \\
\midrule
Control 1 & 0 & 1 & $-1$ & 0.65 & 0.65 & 0.65 & 0.65 & $-0.65$ & $-0.65$ \\
Control 2 & 0 & 0 & 0 & 1 & $-1$ & 0 & 0 & 0.7 & $-0.7$ \\
Control 3 & 0 & 0 & 0 & 0 & 0 & 1 & $-1$ & $-0.7$ & 0.7 \\
\bottomrule
\end{tabular*}
\par\smallskip
\noindent Each column gives one control vector. Action 0 applies no new input. Motion can continue under the existing dynamics.

\medskip\hrule\medskip
\noindent\begin{minipage}[c]{.515\linewidth}
\raggedright
\textbf{T021. Pinned cloth under occlusion}\par\smallskip
\textbf{Input.} The corner moves in three dimensions. A fourth sensor tracks vertical motion nearby. The last visible reading at step 8 is $(0.007,-0.214,-0.142,-0.301)$. The next six actions are $2,2,6,5,4,5$. Their readings are hidden.\par\smallskip
\textbf{Task.} Predict all four readings after each of the next actions $6,8,2,3$. Return a $4\times4$ array for steps 15 to 18.\par\smallskip
\textbf{Blend.} The harness gives code a weight of 0.378 and Direct the remaining weight. At step 18, it predicts $-0.549$ for the fourth sensor. Direct predicts $-0.601$. The reference is $-0.513$. Code alone wins on the full array.
\end{minipage}\hfill
\begin{minipage}[c]{.46\linewidth}
\includegraphics[width=\linewidth]{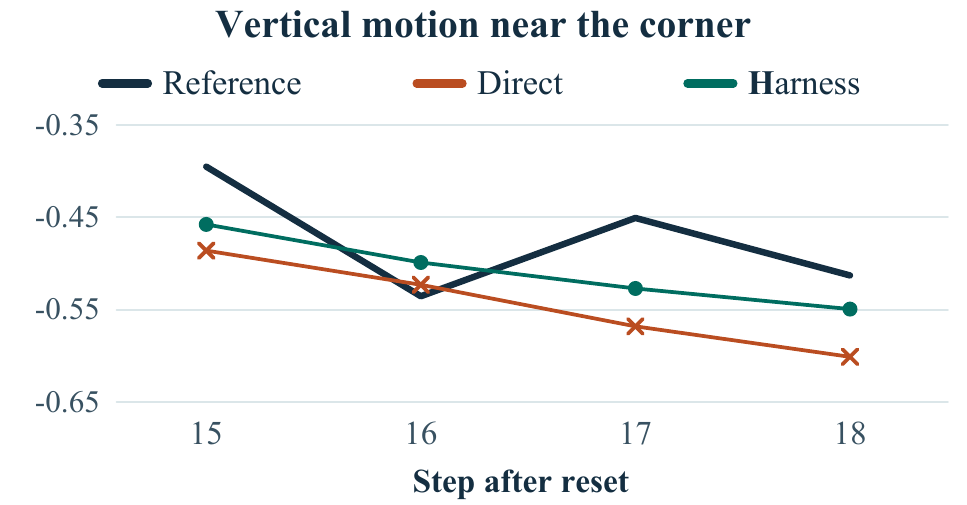}
\end{minipage}

\medskip\hrule\medskip
\noindent\begin{minipage}[c]{.515\linewidth}
\raggedright
\textbf{T041. Surface waves over 32 steps}\par\smallskip
\textbf{Input.} Eight actions have disturbed the surface. Four sensors record the height at separate sites. The next 32 action IDs are given below in time order.\par
\inlinecode{001080}{0 8 2 6 5 1 4 2 2 3 3 8 0 4 0 7}\par
\inlinecode{001080}{3 1 7 7 7 0 8 5 4 0 4 7 1 6 7 6}\par\smallskip
\textbf{Task.} Predict a $32\times4$ array of heights without receiving any new readings.\par\smallskip
\textbf{Code.} The wave solver also uses nine development demonstrations. Its fit passes the calibration check. The harness skips the model call. At step 31, the first sensor drops to $-0.055$. Code predicts $-0.054$ and Direct predicts $-0.005$.
\end{minipage}\hfill
\begin{minipage}[c]{.46\linewidth}
\includegraphics[width=\linewidth]{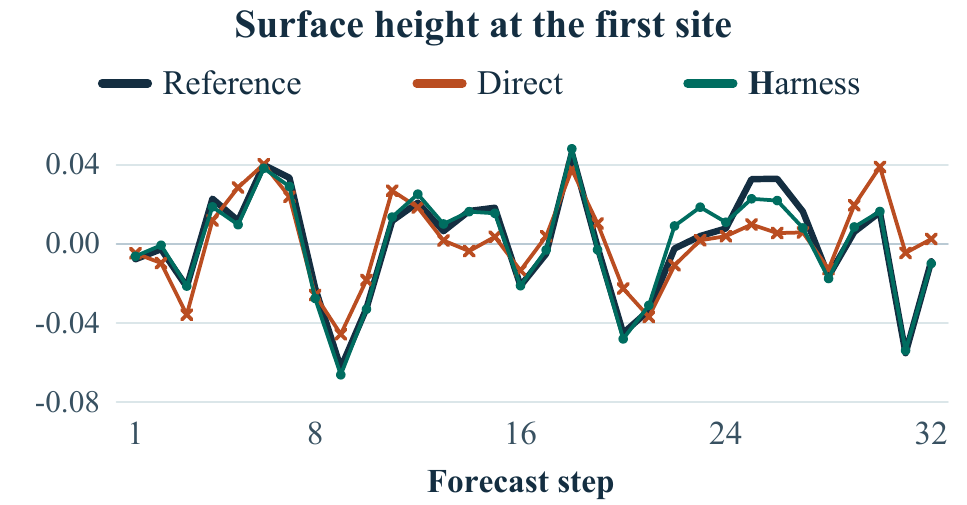}
\end{minipage}

\medskip\hrule\medskip
\noindent\begin{minipage}[c]{.515\linewidth}
\raggedright
\textbf{T061. Pressure pad control}\par\smallskip
\textbf{Input.} After actions $1,7,0,5,5,1,7,8$, all four pressure readings are zero. The target pressures in the four quadrants are $(0,0.582,0,0.571)$.\par\smallskip
\textbf{Task.} Choose eight actions from IDs 0 to 8. Commit to the full sequence before observing the result. The evaluator runs the plan and scores the final readings.\par\smallskip
\textbf{Direct.} The harness selects Astra's plan. Seven zero commands precede action 3. The final readings are $(0,0.589,0,0.589)$. Codex overshoots both positive targets.\par
\inlinecode{001080}{plan = [0, 0, 0, 0, 0, 0, 0, 3]}
\end{minipage}\hfill
\begin{minipage}[c]{.46\linewidth}
\includegraphics[width=\linewidth]{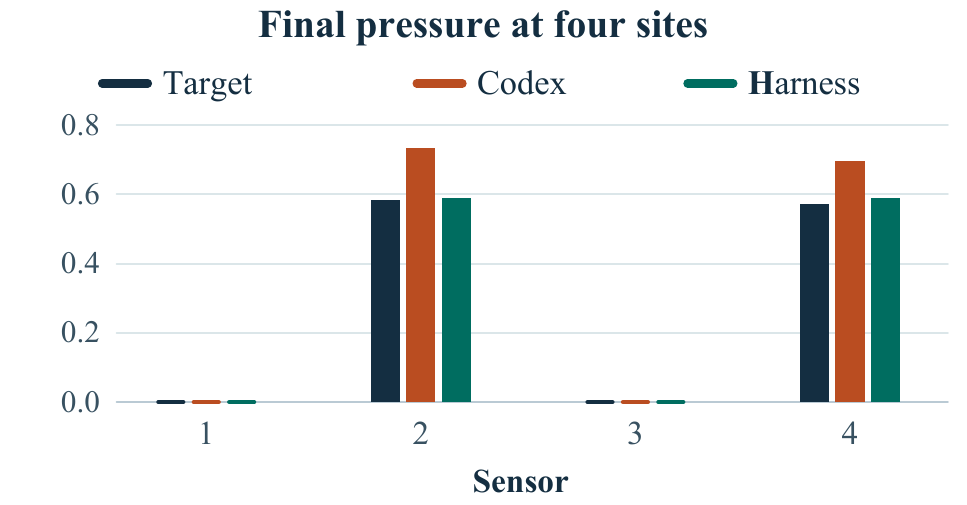}
\end{minipage}

\medskip
\begin{tabular*}{\linewidth}{@{\extracolsep{\fill}}llrrrr@{}}
\toprule
System & Task & Astra Direct & Code & Codex & Harness \\
\midrule
T021 & Memory & 73.49 & \textbf{81.71} & 74.48 & 79.90 \\
T041 & Rollout & 57.69 & \textbf{81.48} & 75.38 & \textbf{81.48} \\
T061 & Planning & \textbf{98.68} & 91.08 & 86.46 & \textbf{98.68} \\
\bottomrule
\end{tabular*}
\par\smallskip
\noindent Scores use $100/(1+e)$. We divide each absolute error by the channel's standard deviation across the demonstrations. We average over all four channels and all requested steps for Memory and Rollout. Planning uses only the final step. The plots show selected readings. Scores use unrounded values.

\clearpage
\subsection{Routing and Extra Demonstrations}\label{sec:routeaudit}
We replayed Astra on the 120 Hard Test systems after inspecting the main results. We kept all three tasks per system. Each task and system carries equal weight. The frozen predictions reproduce the original scores. These comparisons are exploratory.

\lead{Demonstrations.} Every request supplies three demonstrations. The wave solver can also draw on nine demonstrations from three development systems. We removed all nine from both the error check and the final fit. We kept the solver, thresholds and fallback rules. This control matches the number of demonstrations available at inference. The program still contains prior knowledge from development. Code scores changed on 13 wave systems. All other systems retained their scores.

\lead{Fixed rules.} Equal mixing averages the two predicted arrays for Memory and Rollout. Planning requires a complete action sequence, so we take the plan from either Direct or code. The task rule picks one code weight per task on the 24 development systems. We search $0,0.25,0.5,0.75,1$ for continuous outputs and the two endpoints for Planning. The weights for Memory, Rollout and Planning are $(0.75,0.5,1)$ with extra demonstrations and $(0.5,0.25,0)$ without them.

\begin{center}
\small
\begin{tabular*}{\linewidth}{@{\extracolsep{\fill}}lrrrrrr@{}}
\toprule
& \multicolumn{3}{c}{With wave demonstrations} & \multicolumn{3}{c}{Without wave demonstrations}\\
\cmidrule(lr){2-4}\cmidrule(l){5-7}
Rule & Score & Calls & Tokens (M) & Score & Calls & Tokens (M)\\
\midrule
Code only & 72.75 & 0 & 0 & 70.50 & 0 & 0\\
Equal mix, Direct plan & 74.17 & 360 & 6.22 & 73.34 & 360 & 6.22\\
Equal mix, code plan & 74.01 & 240 & 4.19 & 72.47 & 240 & 4.19\\
Fixed by task & 73.88 & 240 & 4.19 & 73.42 & 360 & 6.22\\
Frozen router & 75.05 & 235 & 4.06 & 72.82 & 261 & 4.55\\
\bottomrule
\end{tabular*}
\end{center}
Direct scored 72.99 and Codex scored 77.45. Neither used the extra demonstrations. Calls and tokens are offline estimates from recorded replies. The frozen router returned 74 direct answers, 161 mixtures and 125 local answers. Removing the extra data changed these counts to 74, 186 and 100. In the latter run, one of the 261 model calls fell back to code. One invalid Direct reply scored zero on its own. Combined methods used code if the requested reply was invalid and still counted the call.

\lead{Paired differences.} We ran one million two-sided sign flips on system means and applied Holm correction across the eight rows below. The final column flips whole families together and reports unadjusted values. The last row excludes waves. All other rows cover 120 systems.

\begin{center}
\small
\begin{tabular*}{\linewidth}{@{\extracolsep{\fill}}llrrr@{}}
\toprule
Router & Comparator & Difference & Holm $p$ & Family $p$\\
\midrule
With extra data & Router without extra data & $+2.24$ & 0.002 & 1.000\\
 & Equal mix, Direct plan & $+0.88$ & 0.555 & 0.656\\
 & Equal mix, code plan & $+1.04$ & 0.013 & 0.125\\
 & Fixed by task & $+1.17$ & 0.005 & 0.063\\
\midrule
Without extra data & Direct & $-0.17$ & 0.697 & 0.875\\
 & Fixed by task & $-0.61$ & 0.555 & 0.344\\
 & Equal mix, Direct plan & $-0.52$ & 0.555 & 0.500\\
\midrule
Outside waves & Direct & $-0.55$ & 0.555 & 0.688\\
\bottomrule
\end{tabular*}
\end{center}

\lead{Transfer across families.} With the extra demonstrations, the wave score rose from 66.68 to 80.11. For the other five families, the frozen router scored 74.04 and Direct scored 74.60. The router gained on cloth and latches and lost on collisions, pressure pads and elastic surfaces. None of the eight family tests reached $p<0.05$.

\lead{Branch selection.} We kept the frozen branch assignments and replaced all mixture weights with 0.5. The score was 75.18. Shuffling assignments within each task preserved the 235 calls and averaged 73.70 over 50,000 shuffles. Shuffling within each task and family gave 74.92. Most of the difference came from assigning different routes across families. Equal mixing with a Direct plan also gave the highest test mean among all 50 fixed task rules. Selecting the best available output per query after seeing the target gave 78.14. This diagnostic uses the frozen answer and the grid weights. It requires the test targets.

\clearpage
\subsection{Routing at a Fixed Call Count}\label{sec:assignment}
We tested whether the router assigns its calls to useful requests. Each system has three code weights, one each for Memory, Rollout and Planning. We moved these three weights together from one system to another. Each recipient kept its own demonstrations, fitted program, model predictions and targets. We recomputed the score from the resulting prediction. The original assignments reproduce the frozen scores.

\lead{Controls.} The first control shuffled the weights across all systems. The second shuffled them within each physical family. Both preserve the number of calls per task. They can change the prompts sent to the model and the total tokens. The third exchanged weights only between systems that call the model on exactly the same tasks. The fourth kept all branch choices and set each mixture to equal weights. The last two controls preserve every model call and its token count. Differences use unrounded scores.

\begin{center}
\small
\begin{tabular*}{\linewidth}{@{\extracolsep{\fill}}llrrrr@{}}
\toprule
Sample & Control & Router & Control score & Difference & Holm $p$\\
\midrule

Astra & Across systems & 75.05 & 73.50 & $+1.56$ & $<0.001$ \\
 & Within family & 75.05 & 74.74 & $+0.31$ & 0.660 \\
 & Same calls & 75.05 & 75.15 & $-0.10$ & 1.000 \\
 & Equal blend & 75.05 & 75.18 & $-0.13$ & 1.000 \\
\midrule
Five models & Across systems & 74.18 & 72.58 & $+1.61$ & 0.016 \\
 & Within family & 74.18 & 73.98 & $+0.21$ & 1.000 \\
 & Same calls & 74.18 & 74.14 & $+0.04$ & 1.000 \\
 & Equal blend & 74.18 & 74.69 & $-0.51$ & 0.084 \\
\midrule
Astra without extra data & Across systems & 72.82 & 72.57 & $+0.24$ & 1.000 \\
 & Within family & 72.82 & 72.77 & $+0.05$ & 1.000 \\
 & Same calls & 72.82 & 72.94 & $-0.13$ & 1.000 \\
 & Equal blend & 72.82 & 72.99 & $-0.17$ & 1.000 \\

\bottomrule
\end{tabular*}
\end{center}

\lead{Samples.} Astra used 235 calls across 120 systems. Its 74 direct answers and 161 mixtures used 4.06 million tokens in total. The remaining 125 answers came from code. The five models each used 71 calls on the same 36 systems as Table~\ref{tab:overall}. We averaged their scores within each system and used the same permutation for every model. These systems overlap the larger sample. The last four rows repeat the experiment on 120 systems after removing the extra wave demonstrations from fitting and calibration. This version used 261 calls.

\lead{Tests.} The first three controls report the exact mean over allowed assignments. We used 100,000 random permutations to estimate two-sided tail probabilities around that mean. For equal blending, we used 100,000 paired sign flips of system differences. Holm correction covers all 12 exploratory tests. The permutation tests measure the association between assignments and scores under exchangeability within each group.

\lead{Interpretation.} The frozen assignments outperformed random assignments across systems in both samples with extra demonstrations. Restricting the shuffle to the same family reduced the gap. We found no clear gain from adjusting mixture weights once the calls were fixed. The comparison without extra demonstrations also showed no clear gain.

\begin{center}
\small
\begin{tabular*}{\linewidth}{@{\extracolsep{\fill}}lrrrr@{}}
\toprule
Astra on 20 systems per family & Direct & Code & Router & Better branch in hindsight\\
\midrule

Colliding spheres & 58.43 & 52.07 & 57.34 & 60.94 \\
Pinned cloth & 67.35 & 67.32 & 69.01 & 70.71 \\
Surface waves & 64.96 & 80.49 & 80.11 & 82.06 \\
Pressure pad & 93.92 & 90.03 & 93.04 & 94.72 \\
Elastic surface & 95.75 & 88.66 & 91.76 & 95.88 \\
Mechanical latch & 57.53 & 57.96 & 59.07 & 61.96 \\

\bottomrule
\end{tabular*}
\end{center}

\lead{Tool quality and routing errors.} The last column selects the better of Direct and code after observing each outcome. It excludes mixtures. On elastic surfaces this choice adds only 0.12 points over Direct. The router lost 3.99 points by using code or a mixture on 41 of 60 queries. On collisions the harness gained on Memory and Rollout but lost 4.76 points on Planning. It selected the code plan on 13 systems. Those plans averaged 7.33 points below Direct on the same requests. These examples identify failure modes for future development. We made no changes to the frozen policy.

\clearpage
\onecolumn
\section{Coverage and Costs}\label{sec:coverage}
\begin{table}[h]
\caption{Results on the largest balanced samples available per model at medium reasoning effort. Core covers 308 queries and Forecast covers 72 systems. Test uses 120 systems for Astra and both Opus models, 102 for Sol and 36 for Fable. Its mean weights three tasks equally. Bold marks the best result per model and metric. Tokens include cache reads and exclude setup and interrupted attempts.}
\label{tab:full}
\centering
\footnotesize
\newcommand{\modelgroup}[1]{\raisebox{-15.75pt}[0pt][0pt]{#1}}
\renewcommand{\arraystretch}{1.05}
\setlength{\tabcolsep}{1.6pt}
\begin{tabular*}{\textwidth}{@{\extracolsep{\fill}}llrrrrrrrrrr@{}}
\toprule
& & Core & \multicolumn{2}{c}{Hard Forecast} & \multicolumn{4}{c}{Hard Test} & \multicolumn{3}{c}{Tokens (thousands)}\\
\cmidrule(lr){3-3}\cmidrule(lr){4-5}\cmidrule(lr){6-9}\cmidrule(l){10-12}
Model & Method & Score $\uparrow$ & nMAE $\downarrow$ & Regret $\downarrow$ & Memory $\uparrow$ & Rollout $\uparrow$ & Planning $\uparrow$ & Mean $\uparrow$ & Core & Forecast & Test\\
\midrule

\modelgroup{GPT-6.3 Astra} & Direct & 85.14 & 0.271 & 0.092 & 73.33 & 68.88 & 76.76 & 72.99 & 370 & 1,182 & 6,224 \\
 & Code only & 82.80 & 0.220 & 0.125 & 73.46 & 68.52 & 76.28 & 72.75 & 0 & 0 & 0 \\
 & Codex & 84.94 & 0.285 & 0.106 & \textbf{77.07} & \textbf{73.20} & \textbf{82.08} & \textbf{77.45} & 856 & 1,864 & 33,988 \\
 & Our harness & \textbf{85.17} & \textbf{0.212} & \textbf{0.088} & 76.00 & 71.61 & 77.55 & 75.05 & 279 & 1,018 & 4,065 \\
\midrule
\modelgroup{Claude Opus 5.5} & Direct & 84.06 & 0.318 & 0.148 & 60.43 & 58.05 & 59.33 & 59.27 & 177 & 688 & 2,441 \\
 & Code only & 81.00 & \textbf{0.220} & 0.125 & \textbf{73.46} & \textbf{68.52} & \textbf{76.28} & \textbf{72.75} & 0 & 0 & 0 \\
 & Claude Code & 84.44 & 0.314 & \textbf{0.119} & 67.49 & 65.81 & 69.93 & 67.74 & 354 & 2,372 & 18,491 \\
 & Our harness & \textbf{84.67} & 0.237 & 0.133 & 70.12 & 64.20 & 72.21 & 68.84 & 137 & 613 & 1,726 \\
\midrule
\modelgroup{Claude Opus 5.6} & Direct & 84.89 & 0.282 & 0.111 & 70.29 & 65.44 & 73.55 & 69.76 & 153 & 623 & 2,732 \\
 & Code only & 81.00 & 0.220 & 0.125 & 73.46 & 68.52 & \textbf{76.28} & 72.75 & 0 & 0 & 0 \\
 & Claude Code & \textbf{85.20} & 0.281 & \textbf{0.099} & 35.51 & 53.02 & 64.47 & 51.00 & 527 & 3,356 & 53,856 \\
 & Our harness & 84.93 & \textbf{0.213} & 0.101 & \textbf{74.41} & \textbf{69.79} & 76.19 & \textbf{73.47} & 111 & 541 & 1,897 \\
\midrule
\modelgroup{Claude Fable 5.2} & Direct & 84.49 & 0.281 & 0.136 & 70.49 & 66.22 & 71.93 & 69.55 & 257 & 996 & 1,697 \\
 & Code only & 82.09 & \textbf{0.220} & 0.125 & 75.02 & 69.24 & \textbf{79.24} & 74.50 & 0 & 0 & 0 \\
 & Claude Code & \textbf{84.95} & 0.329 & \textbf{0.124} & 48.73 & 67.62 & 71.22 & 62.52 & 344 & 3,550 & 49,647 \\
 & Our harness & 84.87 & 0.229 & 0.143 & \textbf{75.42} & \textbf{69.77} & 79.18 & \textbf{74.79} & 151 & 918 & 1,309 \\
\midrule
\modelgroup{GPT-6.1 Sol} & Direct & 84.41 & 0.315 & 0.118 & 70.03 & 65.28 & 75.75 & 70.35 & 414 & 1,405 & 5,989 \\
 & Code only & 81.40 & \textbf{0.220} & 0.125 & 73.79 & 68.75 & 76.72 & 73.09 & 0 & 0 & 0 \\
 & Codex & \textbf{84.60} & 0.302 & \textbf{0.103} & \textbf{75.08} & \textbf{69.97} & \textbf{79.01} & \textbf{74.69} & 624 & 4,748 & 63,452 \\
 & Our harness & 84.57 & 0.235 & 0.109 & 73.72 & 69.45 & 77.33 & 73.50 & 313 & 1,247 & 3,949 \\

\bottomrule
\end{tabular*}
\par\vspace{2pt}
\parbox{\textwidth}{\footnotesize Claude Code failed the required format on 122 of 360 Opus 5.6 test queries, which score zero. On the 328 pairs with usable predictions it scored 76.97 and the harness scored 73.78 (Appendix~\ref{sec:opustest}). Code only repeats the same programs on Hard for every model.}
\end{table}

\lead{Forecast cost.} On Hard Forecast, the Astra harness used 45\% fewer total tokens than Codex and 33\% fewer uncached tokens. It skipped twelve calls and added two checks.

\lead{Matched comparisons.} Hard Forecast uses the 72 validation systems. We verify prompt hashes and array shapes. Five Hard Forecast replies and three Core replies included prose around a complete array. For this secondary analysis we extract a unique finite array without editing values. The original strict analysis retained 69 Opus 5.5 systems and 70 Fable systems. Its harness errors were 0.231 and 0.227.

\begin{center}
\small
\begin{tabular*}{\linewidth}{@{\extracolsep{\fill}}llrrrrrrr@{}}
\toprule
\multicolumn{3}{l}{Evaluation set} & \multicolumn{3}{c}{Harness outputs} & \multicolumn{2}{c}{Model calls} & Agent sessions\\
Model & Suite & Count & Direct & Mixed & Code & Direct & Check & with tools\\
\midrule

Astra & Core & 308 & 220 & 32 & 56 & 17 & 0 & 7/22 \\
Astra & Forecast & 72 & 28 & 32 & 12 & 60 & 2 & 10/72 \\
Astra & Test & 360 & 74 & 161 & 125 & 235 & 0 & 172/360 \\
Opus 5.5 & Core & 308 & 252 & 8 & 48 & 18 & 0 & 11/22 \\
Opus 5.5 & Forecast & 72 & 28 & 32 & 12 & 60 & 4 & 72/72 \\
Opus 5.5 & Test & 360 & 74 & 161 & 125 & 235 & 0 & 262/360 \\
Opus 5.6 & Core & 308 & 252 & 8 & 48 & 18 & 0 & 5/22 \\
Opus 5.6 & Forecast & 72 & 28 & 32 & 12 & 60 & 3 & 72/72 \\
Opus 5.6 & Test & 360 & 74 & 161 & 125 & 235 & 0 & 355/360 \\
Fable 5.2 & Core & 308 & 212 & 24 & 72 & 16 & 0 & 9/22 \\
Fable 5.2 & Forecast & 72 & 28 & 32 & 12 & 60 & 4 & 72/72 \\
Fable 5.2 & Test & 108 & 17 & 54 & 37 & 71 & 0 & 105/108 \\
Sol & Core & 308 & 244 & 8 & 56 & 17 & 0 & 8/22 \\
Sol & Forecast & 72 & 28 & 32 & 12 & 60 & 4 & 71/72 \\
Sol & Test & 306 & 61 & 139 & 106 & 200 & 0 & 301/306 \\

\bottomrule
\end{tabular*}
\end{center}
\begin{center}
\small
\newcommand{\modelgroup}[1]{#1}
\begin{tabular*}{\linewidth}{@{\extracolsep{\fill}}llrrrrrrrrr@{}}
\toprule
& & \multicolumn{3}{c}{Core} & \multicolumn{3}{c}{Hard Forecast} & \multicolumn{3}{c}{Hard Test}\\
\cmidrule(lr){3-5}\cmidrule(lr){6-8}\cmidrule(l){9-11}
Model & Method & Calls & Uncached & Sec. & Calls & Uncached & Sec. & Calls & Uncached & Sec.\\
\midrule

\modelgroup{Astra} & Direct & 22 & 81,992 & 898 & 72 & 278,299 & 2,603 & 360 & 2,023,231 & 14,966 \\
 & Code only & 0 & 0 & 1 & 0 & 0 & 14 & 0 & 0 & 289 \\
 & Codex & 22 & 100,092 & 571 & 72 & 332,498 & 3,314 & 360 & 3,550,362 & 23,445 \\
 & Our harness & 17 & 58,376 & 415 & 62 & 224,158 & 2,303 & 235 & 1,342,044 & 10,063 \\
\midrule
\modelgroup{Opus 5.5} & Direct & 22 & 163,189 & 646 & 72 & 641,100 & 2,884 & 360 & 2,205,443 & 5,095 \\
 & Code only & 0 & 0 & 1 & 0 & 0 & 12 & 0 & 0 & 213 \\
 & Claude Code & 22 & 153,466 & 418 & 72 & 753,055 & 1,668 & 360 & 6,474,910 & 18,081 \\
 & Our harness & 18 & 124,871 & 439 & 64 & 571,924 & 2,615 & 235 & 1,571,629 & 4,357 \\
\midrule
\modelgroup{Opus 5.6} & Direct & 22 & 138,757 & 383 & 72 & 576,679 & 2,107 & 360 & 2,498,158 & 7,720 \\
 & Code only & 0 & 0 & 1 & 0 & 0 & 12 & 0 & 0 & 239 \\
 & Claude Code & 22 & 220,929 & 1,297 & 72 & 1,174,080 & 2,981 & 360 & 13,633,246 & 227,006 \\
 & Our harness & 18 & 99,473 & 196 & 63 & 499,861 & 1,845 & 235 & 1,744,536 & 5,927 \\
\midrule
\modelgroup{Fable 5.2} & Direct & 22 & 242,317 & 1,092 & 72 & 949,314 & 4,993 & 108 & 1,627,329 & 9,927 \\
 & Code only & 0 & 0 & 1 & 0 & 0 & 12 & 0 & 0 & 76 \\
 & Claude Code & 22 & 163,719 & 2,057 & 72 & 1,107,529 & 3,025 & 108 & 10,006,133 & 57,812 \\
 & Our harness & 16 & 140,256 & 462 & 64 & 876,830 & 4,820 & 71 & 1,262,618 & 8,390 \\
\midrule
\modelgroup{Sol} & Direct & 22 & 151,172 & 1,141 & 72 & 437,563 & 4,749 & 306 & 1,783,351 & 20,623 \\
 & Code only & 0 & 0 & 1 & 0 & 0 & 12 & 0 & 0 & 198 \\
 & Codex & 22 & 126,821 & 759 & 72 & 545,992 & 3,689 & 306 & 5,836,505 & 48,916 \\
 & Our harness & 17 & 113,779 & 715 & 64 & 385,557 & 4,274 & 200 & 1,183,847 & 14,009 \\

\bottomrule
\end{tabular*}
\end{center}
\lead{Accounting.} Local code uses no model tokens. Core includes 112 queries without a future command and 196 with actions or conditions. It has 568 output values. Hard Forecast has 6,912 readings across 72 systems. Mixed forecasts use both branches. We charge full batches, including calibration rows. Tool counts include denied requests. After two 600-second timeouts, the Fable Core bounce batch finished in 1,591 seconds under an extended 1,800-second limit. We include all 16 predictions. Costs exclude failed attempts without usage logs. We reject tool activity in Direct responses. Tokenizers differ across clients. Uncached counts include writes and exclude reads. Seconds estimate serial time from logged calls and local replay. Parallel calls overlap in practice.

\lead{Frozen programs.} Core reuses each model's original programs and calibration predictions. Opus 5.6 has no original run, so it uses the programs, calibration and local timing of Opus 5.5 with fresh Direct and Claude Code replies. We refresh Direct and the coding agent on identical query data. The harness reuses the refreshed Direct answer for mixed and direct outputs. We timed each frozen Core program five times and verified its predictions against the archive. We sum median task times, including local execution for mixed and code routes. We clear solver output caches between runs. Code consumes no inference tokens after setup. For Astra, adding archived setup increases the estimate to 874,994 total and 280,818 uncached tokens on Core. Appendix~\ref{sec:budget} gives the original costs.

\lead{Validation systems.} Hard Forecast uses 12 systems per family. The families cover colliding spheres, pinned cloth, water waves, a sliding pressure pad, an elastic surface and a latch. Each system supplies six commands under two histories. We score frames 8, 15 and 25. Each trial starts from reset. The target is the average final reading over 12 support trials. A hidden nonlinear transformation changes the command response at test time. The program can use support records from 24 development systems. Direct and the coding agents see only the current system. The program checks candidate responses by leaving out support commands. For selected offset and wave fits, disagreement above 1.05 times the mean absolute deviation triggers a second call. The model sees four trials and predicts two hidden readings at each time. A relative error ratio above 1.5 gives the better forecast three quarters of the weight.

\lead{Scope of inference.} For Astra on Hard Forecast, the paired error difference was $-0.059$ against Direct and $-0.073$ against Codex. The 95\% bootstrap intervals were $[-0.084,-0.035]$ and $[-0.103,-0.045]$. We resampled systems within families. Two-sided sign flips over systems gave Holm-adjusted $p<0.001$ for both differences and total token use against Codex. Flipping entire families gave unadjusted error $p$ values of 0.188 and 0.219. Evidence for gains across new families remains limited. Removing the second call reduced Astra's error to 0.205 and raised regret from 0.0880 to 0.0885.

\section{Transfer to Gemini}\label{sec:neon}
We ran Gemini 4 Neon at medium effort without tool calls. Core reused the programs and calibration predictions from Astra. We kept the same routes and supplied Gemini forecasts wherever a route requested Direct. Hard Test used the frozen test policy on the first system from each of six families. Each system contributed one Memory, one Rollout and one Planning task. We did not run a Gemini coding agent or Hard Forecast.

\begin{center}
\small
\begin{tabular*}{\linewidth}{@{\extracolsep{\fill}}llrrrrrrr@{}}
\toprule
& & & \multicolumn{3}{c}{Outputs} & \multicolumn{3}{c}{Inference cost}\\
\cmidrule(lr){4-6}\cmidrule(l){7-9}
Suite & Method & Score $\uparrow$ & Direct & Blend & Code & Calls & Tokens & Serial s\\
\midrule
Core & Direct & 84.56 & 308 & 0 & 0 & 22 & 1,078,444 & 4,149\\
& Code only & 82.80 & 0 & 0 & 308 & 0 & 0 & 1.1\\
& Harness & 84.65 & 220 & 32 & 56 & 17 & 800,528 & 3,045\\
\midrule
Hard Test pilot & Direct & 74.23 & 18 & 0 & 0 & 18 & 1,343,012 & 6,018\\
& Code only & 74.02 & 0 & 0 & 18 & 0 & 0 & 11.7\\
& Harness & 77.87 & 6 & 6 & 6 & 12 & 941,397 & 4,318\\
\bottomrule
\end{tabular*}
\end{center}

\lead{Paired comparisons.} Core weights tasks equally within each family and gives each of the seven families equal weight. The pilot weights the three tasks equally within each system. We tested the harness against Direct with exact two-sided sign flips over families on Core and over systems on Hard. Neither gain was significant ($p=0.25$ in each exploratory test).

\lead{Cost.} We replayed completed Direct calls and counted only the calls each route needed. Gemini reported no cache reads, so total and uncached tokens match. Totals include the client context and reasoning tokens. They exclude setup and interrupted attempts. Serial seconds sum client time and local computation. The replay estimates a 25.8\% token reduction on Core and 29.9\% on the pilot. The pilot covers only six of the 36 systems in Table~\ref{tab:overall}.

\clearpage
\section{Transfer and Simulation Controls}
\subsection{Native DMControl Forecasts}\label{sec:nativewm}
\lead{Paired forecasts.} Table~\ref{tab:probe} uses 48 resets per task. The first 32 provide examples and the last 16 are test starts. A task-specific TD-MPC2 policy generates 8 to 100 warm-up actions with Gaussian noise of standard deviation 0.15. The policy affects the starting distribution. No predictor sees the warm-up history. We draw controls uniformly in $[-1,1]$ per actuator. From each start we hold the first action for 3 or 15 agent steps. In a third rollout we apply five successive controls for three steps each. The three schedules share the first control. Each agent step spans two simulator steps.

\lead{Inputs and targets.} Every predictor receives the task identity, the full initial observation in simulator order, the supplied actions and the same 32 labeled examples for that schedule. We round the observations and controls to six decimals. The first two final observation entries describe positions, angles or orientation components. We divide absolute errors by the corresponding standard deviations of the three-step example endpoints. This fixes the scale across horizons. We divide absolute return error by 6 or 30 simulator steps. We average over starts, schedules and tasks with equal weights at each level.

\lead{External baselines.} We use the official \href{https://huggingface.co/nicklashansen/tdmpc2}{TD-MPC2} 5M MT30 checkpoint and the \href{https://huggingface.co/nicklashansen/newt}{Newt} 5M state model trained across 200 tasks. Each model encodes the observation once and advances its latent state under the supplied controls. We sum its native reward predictions. A ridge readout maps the final latent state to the two endpoints or their change from the initial observation. The harness cannot access these models, their predictions or the simulator.

\lead{Local tools.} Code fits linear and Gaussian kernel ridge models on the observation and action sequence. Four-fold validation on the examples selects the state target and the penalty for each readout. It also selects the local kernel. The penalties are 0.001, 0.03, 0.3 and 3. The reference holds the state fixed and predicts the example mean for return. For each output group, the router uses code up to half the reference error, an equal blend up to the reference error and Direct above it.

\lead{Historical calibration.} The last row of Table~\ref{tab:probe} uses additional information. We measured paired code and Direct errors on 16 earlier three-step episodes per task. For each task and output group we tried code weights from 0 to 1 in steps of 0.25. We maximized the mean error reduction over Direct minus half its estimated standard error. The weights stayed fixed across all three schedules on new starts. This comparison measures the joint effect of historical data and the change in routing rule.

\lead{Task means.} Each entry averages three schedules. The last column of each group adds historical calibration.
\begin{center}\footnotesize
\setlength{\tabcolsep}{1.4pt}
\begin{tabular*}{\linewidth}{@{\extracolsep{\fill}}l*{12}{r}@{}}
\toprule
&\multicolumn{6}{c}{State error $\downarrow$}&\multicolumn{6}{c}{Return error per simulator step $\downarrow$}\\
\cmidrule(lr){2-7}\cmidrule(l){8-13}
Task & MT30 & Newt & Direct & Code & Ours & +Hist. & MT30 & Newt & Direct & Code & Ours & +Hist.\\
\midrule

Acrobot swingup & 0.170 & 0.463 & 0.080 & 0.478 & 0.248 & 0.080 & 0.0016 & 0.0281 & 0.0016 & 0.0902 & 0.0570 & 0.0016\\
Cartpole swingup & 0.317 & 0.444 & 0.021 & 0.284 & 0.284 & 0.021 & 0.0098 & 0.0695 & 0.0025 & 0.0132 & 0.0093 & 0.0025\\
Pendulum swingup & 0.112 & 0.443 & 0.009 & 0.395 & 0.205 & 0.009 & 0.0072 & 0.0308 & 0.0049 & 0.1307 & 0.0664 & 0.0049\\
Cup catch & 0.074 & 0.134 & 0.058 & 0.057 & 0.057 & 0.052 & 0.0384 & 0.0831 & 0.0736 & 0.1493 & 0.0949 & 0.0736\\
Finger spin & 0.658 & 0.863 & 0.452 & 0.732 & 0.690 & 0.465 & 0.0414 & 0.2530 & 0.0361 & 0.1518 & 0.0869 & 0.0361\\
Reacher easy & 0.128 & 0.142 & 0.018 & 0.082 & 0.082 & 0.018 & 0.0727 & 0.3790 & 0.0535 & 0.2258 & 0.1248 & 0.0535\\
Hopper hop & 0.206 & 0.369 & 0.246 & 0.349 & 0.290 & 0.237 & 0.0044 & 0.0609 & 0.0181 & 0.0658 & 0.0377 & 0.0181\\
Cheetah run & 1.779 & 2.044 & 1.316 & 1.870 & 1.519 & 1.392 & 0.0304 & 0.1133 & 0.0334 & 0.0727 & 0.0552 & 0.0589\\
Walker walk & 0.454 & 0.830 & 0.465 & 0.581 & 0.473 & 0.465 & 0.0345 & 0.4113 & 0.0478 & 0.1203 & 0.0739 & 0.0478\\
Fish swim & 0.155 & 0.253 & 0.057 & 0.237 & 0.237 & 0.057 & 0.0398 & 0.2697 & 0.0245 & 0.1803 & 0.0915 & 0.0245\\

\bottomrule
\end{tabular*}
\end{center}

\lead{Evidence and cost.} We used exact two-sided sign flips over ten task means. Holm correction covered four comparisons. History improved state and return errors over the reference-based router (adjusted $p=0.008$ and $0.012$). Neither difference from Direct was significant (adjusted $p=1$ for both). Comparisons with the pretrained models are descriptive. Astra used medium effort. The calibrated router reused all 30 Direct batches for 45 direct outputs and 15 blends. Direct used 647,948 tokens including cache reads and 351,244 excluding them. Summed call time was 2,238 seconds. The reference-based router used 28 calls and 609,066 tokens in replay. Costs exclude historical calibration.

\clearpage
\subsection{State Forecasts on Hard}\label{sec:predcontrols}
\lead{Prediction accuracy.} Each of six families contributes six systems. We score four readings after a six-step gap and a separate 32-step forecast. Higher is better. Bold marks the best score in each column.
\begin{center}\small
\setlength{\tabcolsep}{2pt}
\renewcommand{\arraystretch}{1.08}
\begin{tabular*}{\linewidth}{@{\extracolsep{\fill}}l*{7}{r}@{}}
\toprule
Predictor & Impact & Cloth & Waves & Pressure & Elastic & Latch & Mean $\uparrow$\\
\midrule
PETS-style ensemble & 44.14 & 57.57 & 59.32 & 64.22 & 74.51 & \textbf{59.38} & 59.86\\
TD-MPC2-style dynamics & 52.87 & 47.42 & 59.20 & 83.55 & 74.20 & 53.64 & 61.81\\
Chronos-2 & 47.89 & 39.71 & 50.87 & 67.11 & 63.73 & 55.48 & 54.13\\
Regression ensemble & 51.02 & 62.77 & 64.85 & 75.72 & 86.22 & 58.22 & 66.47\\
\midrule
Astra Direct & 55.82 & 62.87 & 62.62 & \textbf{94.75} & 94.48 & 53.36 & 70.65\\
Code alone & 47.19 & 61.51 & \textbf{78.41} & 92.72 & \textbf{98.28} & 58.70 & 72.80\\
Harness without extra wave data & \textbf{57.73} & \textbf{64.81} & 64.55 & 94.31 & \textbf{98.28} & 54.37 & 72.34\\
Revised harness & \textbf{57.73} & \textbf{64.81} & 78.14 & 94.31 & \textbf{98.28} & 54.37 & \textbf{74.61}\\
\bottomrule
\end{tabular*}
\end{center}

\lead{Inputs.} This separate comparison reuses the revised harness evaluation. We verified the archived Astra requests and reproduced all 72 Direct scores. Each request provides 48 demonstration transitions and eight visible transitions. The models receive four observed channels and three command coordinates. They roll through any missing readings before scoring. No method receives the hidden parameters. Training data and prior knowledge differ.

\lead{Adaptations.} The PETS variant \citep{petstrans} fits five Gaussian networks on bootstrap samples. Each uses the last two readings and the command. We propagate 20 particles per network and take the coordinate median. The TD-MPC2 variant uses a 64-dimensional latent state and a linear readout. It trains on three-step sequences with state and latent consistency losses. Neither model uses a policy or a pretrained control checkpoint. We average forecasts from three seeds before scoring. Chronos-2 \citep{chrono2} predicts the median with commands and reset flags as covariates. The regression ensemble weights four transition models by their errors on held-out demonstrations.

\lead{Paired tests.} We averaged the two task scores within each system. Two-sided sign flips over 36 systems used 200,000 draws. All five comparisons of the revised harness with Direct and the four forecasting baselines gave Holm $p<0.001$. Flipping six family means instead gave unadjusted $p=0.063$ against Direct. These exploratory results cover new instances of familiar dynamics. The harness reused 51 Direct calls for one direct answer and 50 blends. Local code supplied 21 answers.

\subsection{Motion Correction on Real PushT}\label{sec:pushmotion}
\lead{Original windows.} Each column uses the same six state coordinates and labeled examples across methods. Large commands form a subset of the original test episodes and use only smaller commands for calibration. The last row is a retrospective replay. Bold marks the lowest unrounded error.

\begin{center}
\small
\begin{tabular*}{.95\linewidth}{@{\extracolsep{\fill}}l*{6}{r}@{}}
\toprule
Error (pixels) $\downarrow$ & \multicolumn{3}{c}{All episodes ($n=68$)} & \multicolumn{3}{c}{Large commands ($n=11$)}\\
\cmidrule(lr){2-4}\cmidrule(l){5-7}
Predictor & 3 labels & 10 labels & 50 labels & 3 labels & 10 labels & 50 labels\\
\midrule
State + ridge & 3.87 & 3.39 & 2.32 & 8.26 & 6.63 & 5.18\\
State + kernel ridge & 3.98 & 3.79 & 2.77 & 9.48 & 9.20 & 9.26\\
Program + state + ridge & 4.49 & 3.42 & 2.30 & 9.73 & 7.81 & 6.15\\
\midrule
Astra Direct & 1.61 & 1.55 & \textbf{1.36} & 3.27 & 3.42 & 2.94\\
Original harness & 1.61 & 1.55 & 1.77 & 3.27 & 3.42 & 2.94\\
Motion correction & \textbf{1.47} & \textbf{1.49} & 1.36 & \textbf{3.26} & \textbf{3.38} & \textbf{2.93}\\
\bottomrule
\end{tabular*}
\end{center}

\lead{Failure analysis.} In the original 50-label condition, the router estimated a reduction from 1.267 to 1.149 pixels on 16 calibration cases. One case accounted for 95.5\% of the total paired improvement. Removing its contribution left a relative gain of 0.52\%, below the 5\% threshold. The original rule applied the blend to all 68 queries.

\lead{Repeated windows.} Mean block center error after 0.3 seconds uses the same 68 episodes. The first three columns weight the label budgets equally.
\begin{center}\small
\renewcommand{\arraystretch}{1.08}
\begin{tabular*}{\linewidth}{@{\extracolsep{\fill}}l*{6}{r}@{}}
\toprule
Error (pixels) $\downarrow$ & \multicolumn{3}{c}{Mean across label budgets} & \multicolumn{3}{c}{Second follow-up by budget}\\
\cmidrule(lr){2-4}\cmidrule(l){5-7}
Predictor & Original & Follow-up 1 & Follow-up 2 & 3 labels & 10 labels & 50 labels\\
\midrule
Astra Direct & 1.504 & 1.497 & 1.818 & 2.024 & 1.790 & 1.640\\
Original harness & 1.642 & 1.555 & 1.885 & 2.024 & 1.790 & 1.839\\
\midrule
Motion model alone & 1.645 & 1.522 & 1.788 & 1.839 & 1.794 & 1.733\\
Equal blend with Direct & 1.484 & 1.409 & \textbf{1.697} & \textbf{1.742} & \textbf{1.703} & 1.646\\
Adaptive blend & 1.474 & 1.422 & 1.753 & 1.897 & 1.717 & 1.644\\
Harness with motion correction & \textbf{1.439} & \textbf{1.377} & 1.728 & 1.865 & 1.710 & \textbf{1.609}\\
\bottomrule
\end{tabular*}
\end{center}

\lead{Local models.} The PushT motion model uses the previous displacement and projects the command along the motion direction and the line of centers. Small displacements attenuate the command terms. A robust fit shares four coefficients across the two axes. The equal blend averages this prediction and Direct. The adaptive blend increases the local weight near rest and limits its effect under large disagreement.

\lead{Motion correction.} A separate tool estimates displacement from the closing and tangential components of the command, prior motion and alignment. It attenuates Direct when both previous speed and approach are small. For moving blocks it adjusts Direct toward a shorter local prediction only when directions agree and the tool approaches the block. We cap this adjustment at 0.7 pixels. We retain Direct if mean calibration improvement is nonpositive after clipping each paired difference to one pixel in either direction. Both tools use the camera scale of these recordings.

\lead{Sampling and selection.} Both candidates were fixed before the first follow-up. Each follow-up drew one new window per episode without temporal overlap with the original or earlier follow-up queries. We used the same labeled examples and averaged errors over 3, 10 and 50 labels within each episode. We used two-sided paired sign flips over 68 episodes with 200,000 draws. The first planned comparison of adaptive blending against Direct gave $p=0.095$. Exploratory tests compared six alternatives to Direct, including an earlier contact blend. Motion correction improved on Direct in 51 episodes (Holm $p<0.001$). We selected this unchanged correction for a single comparison against Direct on the second follow-up. It improved in 48 episodes ($p=0.0045$). Both follow-ups reuse familiar recordings. We do not claim transfer to new scenes.

\lead{Cost.} Each follow-up used 12 new Astra Direct calls at medium effort. The first used 192,986 tokens and the second 192,397. Motion correction also used three archived calibration calls totaling 46,143 tokens per standalone evaluation. The second comparison thus used 238,540 tokens, including 94,284 uncached tokens, against 76,173 uncached for Direct. The summed model times were 131 and 111 seconds. The equal and adaptive blends needed no additional calls.

\clearpage
\subsection{Visual and State Inputs}\label{sec:transferprobe}
\lead{Episode split.} We used the near-contact filter in the PushT study (Appendix~\ref{sec:push}). We sampled one window per eligible episode before comparing forecasts. Of the first 68 episodes, 67 had eligible windows. We used the first 3, 10 or 50 eligible examples in episode order. All 68 later episodes contributed one test window each. These episodes were used in earlier experiments. This is an exploratory analysis. The separate 7,750-window study averages many windows per episode and uses far more training data.

\lead{Action shift.} We took the 80th percentile of projected command length on training windows. We retained only commands at or below this threshold for calibration and took the first eligible examples again. Eleven test windows exceeded the threshold. They are a subset of the 68 windows. Recorded commands can contain feedback from the operator. The test does not reveal outcomes for unexecuted actions.

\lead{Matched state inputs.} For the original comparison we verified all 21 Astra request hashes and replayed the numerical methods with the exact five-decimal inputs and labels in those requests. The tracker uses the red block centroid and a camera projection fitted from training frames. The three pairs of coordinates use scales of 30, 10 and 10 pixels. We score against unrounded displacement. The router uses a calibration subset of the same labels. This matches the observed values and downstream examples. Pretraining, prior program development and computation differ. Astra sees batched queries.

\lead{State predictors.} We standardize features on the labeled examples. Linear ridge uses a penalty equal to feature dimension. The program adds 16 fixed functions of the same inputs. The additional Gaussian kernel ridge control uses $\gamma=1/6$ and unit regularization. We added this control and the precision check after inspecting the original results.

\lead{Input differences.} The visual probes use the same windows, labels and target horizon. They receive frames at $t-6,t-3,t$ and a sequence of projected commands. The state predictors receive a displacement computed from $t-1$ and $t$ but no images or earlier commands. DINO-WM also receives tool motion. The same net future command enters both protocols, with different encoding. The visual probes measure transfer from simulation to the real camera and a linear displacement readout. They do not test native planning performance.

\lead{Visual models.} We used the released PushT weights of DINO-WM and LeWorldModel \citep{dinowm,lewm}. Each model saw frames six and three steps before the current frame and the current frame itself. We padded short histories with the first frame. We represented each three-frame command by five equal increments and standardized commands on unlabeled training inputs. DINO-WM also received measured tool position and estimated velocity. Its 14 by 14 patch grid was pooled into four quadrants. We concatenated the current and predicted embeddings for each model. Downstream training used only the indicated labels. Pretraining and program development were unrestricted.

\lead{Original transfer readouts.} These controls retain full precision for local fits and five decimals for Astra. Each linear ridge fit standardizes each feature on the labeled sample and sets the penalty to the number of features. The state contains relative position, commanded displacement and the previous block displacement. The program adds 16 fixed features. Direct uses the same six state coordinates and the labeled examples. Astra ran at medium effort. Before the final fit the router reserved the last 2, 3 or 16 examples for calibration. It checked the two branches on those examples, then used all labels for the final predictions. Each of the six settings used one extra calibration call. With 50 labels on all episodes, the harness used 85,744 tokens against 69,177 for Direct.

\begin{center}
\small
\begin{tabular*}{.90\linewidth}{@{\extracolsep{\fill}}lrrrrrr@{}}
\toprule
& \multicolumn{3}{c}{All episodes} & \multicolumn{3}{c}{Large commands}\\
\cmidrule(lr){2-4}\cmidrule(l){5-7}
Inputs & 3 & 10 & 50 & 3 & 10 & 50\\
\midrule
DINO-WM + ridge & 6.66 & 4.43 & 3.86 & 11.27 & 9.28 & 8.18\\
LeWorldModel + ridge & 6.02 & 3.98 & 3.61 & 11.93 & 9.13 & 8.01\\
\midrule
DINO-WM, current only &6.17&4.56&4.19&11.19&9.61&8.55\\
LeWorldModel, current only &6.95&4.27&4.55&12.02&9.18&8.30\\
State &3.87&3.39&2.32&8.26&6.63&5.18\\
Program and state &4.49&3.42&2.30&9.73&7.81&6.15\\
DINO-WM and state &6.65&4.43&3.83&11.26&9.26&8.11\\
LeWorldModel and state &5.97&3.92&3.47&11.86&8.97&7.78\\
\midrule
DINO-WM and state, equal weight &4.96&3.57&2.31&9.50&7.26&5.49\\
LeWorldModel and state, equal weight &4.72&3.30&2.34&9.79&7.02&5.70\\
\bottomrule
\end{tabular*}
\end{center}
\lead{Feature balance.} Concatenation gives the larger visual feature block more influence. In a follow-up we gave the two linear kernels equal weight. At 50 labels on all episodes, error fell to about 2.3 pixels for both models, close to the state readout. Replacing the last command with its training mean gave 2.30 and 2.29 pixels for DINO-WM and LeWorldModel. The probe offers little evidence of an additional gain from the action-conditioned visual prediction at this budget. Camera alignment, action conversion and the readout all affect transfer.

\lead{Uncertainty.} For the original matched state analysis we paired errors by episode and used two-sided sign flips, exact for 11 episodes and sampled 200,000 times for 68. Holm correction covers four comparisons with the harness in each of six settings. At 50 labels on the full sample, blending increased error relative to Direct (adjusted $p<0.001$). The other five settings returned identical predictions. These exploratory tests condition on the sampled prompts and examples. We report the visual probes descriptively.

\subsection{Contact Scope and Runtime}\label{sec:scopecheck}
\lead{Agreement under a discrete law.} Assume omitted bodies have zero velocity and remain at rest until contact. The solver must detect a contact before the corresponding impulse. Both executions use the same update order, contact tolerance, time step and deterministic impulse law. Adding a disconnected stationary body must leave active updates unchanged. The full scene can include permanent boundaries. They must be present in both solvers.

\lead{Proof.} At initialization the states agree. Suppose they agree through step $t$. Until an active body reaches an omitted one, the same contact pairs produce the same state at the next step. At the first such contact the restricted solver has two options. It can restart from the original state with a larger set. Alternatively it can insert the newly reached bodies at rest before resolving the step, if the engine exposes that state. In the latter case it must also include all initially touching neighbors connected to the new bodies. Resolving the resulting pairs in the original order restores the induction hypothesis. Repeated restarts terminate because each adds a body. On the last pass no crossing is missed, so induction gives the full trajectory. The argument excludes hidden solver state that changes upon insertion, long-range forces and contacts missed between samples.

\lead{Work.} Let $N$ be the number of bodies, $T$ the step count, $a_t$ the active count and $K$ its maximum. A dense full step checks $O(N^2)$ pairs. The restricted solver checks $O(a_t^2)$ active pairs and $O(a_t(N-a_t))$ possible crossings. Insertion therefore costs $O(N\sum_t a_t)$ pair checks over a trajectory. With $R$ restarts, an upper bound is $O((R+1)TNK)$. These bounds cover pair checking only. A spatial index changes the comparison. Both solvers still store the original centers of all $N$ bodies. Under the static output convention, every body displaced beyond tolerance must enter the active set. This gives a lower bound on count, not on runtime.

\lead{Scale test.} We created 96 planar layouts. For each of four scene sizes we chose three chain lengths and eight randomized gap patterns. A single launch transfers momentum along a straight chain of equal unit-diameter spheres. All other bodies remain separated. Gaps range from 0.16 to 0.24 diameters and the unit-speed launch advances 0.05 diameters per step. We use $6K+10$ steps, with $K$ the chain length. The initial active set contains the launched body. We compare each policy on the same layout and horizon. These runs isolate the cost of contact handling under a fixed law.

\begin{center}
\small
\begin{tabular*}{.88\linewidth}{@{\extracolsep{\fill}}rrrrr@{}}
\toprule
 & & \multicolumn{2}{c}{Dense search} & Spatial index\\
\cmidrule(lr){3-4}\cmidrule(l){5-5}
Bodies & Chain & Restart & Insert & Insert\\
\midrule
16&4&2.69&1.49&1.73\\
16&8&5.18&1.68&1.94\\
16&16&9.60&1.55&1.73\\
64&4&1.61&0.97&1.28\\
64&16&5.52&0.95&1.47\\
64&32&12.35&1.16&1.90\\
128&4&0.77&0.44&0.85\\
128&16&3.03&0.53&1.02\\
128&64&15.56&0.64&1.69\\
256&4&0.26&0.14&0.47\\
256&16&1.01&0.17&0.58\\
256&128&17.62&0.37&1.51\\
\bottomrule
\end{tabular*}
\end{center}

\lead{Timing protocol.} Each entry divides mean elapsed time by the corresponding full-scene time under the same search method. Values below one favor local execution. We rotated execution order, took the median of four timings per layout and averaged over eight layouts. Timing includes contact detection, state recording, index construction and restarts. It excludes offline comparison to the reference. The spatial baseline rebuilds a $k$-d tree for moving candidates each step. The insertion policy also queries a static index of initial centers and skips already active bodies. Insertion and the spatial control were added after the first dense replay test. These are descriptive CPU times for this implementation.

\lead{Scope of the result.} Stopping expansion after the first addition missed later contacts on all 96 layouts. Both repeated restart and insertion matched full positions, velocities and ordered impulse events on every layout. A long chain can force one restart per new body. Even without restarts, a small scene or a large active fraction can make full execution faster. No measured speedup here includes fitting, perception or model calls.

\subsection{A Separate Test of the Revised Harness}\label{sec:followup}
\lead{Separation from the main test.} After reviewing results on 120 systems, we revised the tools and froze them before testing six new draws per family. All 36 draws are disjoint from the original 120, including the subset in Table~\ref{tab:overall}. Both policies used the same Astra replies at medium effort. Offline costs count only requested calls. We have no coding-agent results on these draws.

\lead{Revised tools.} We use the public action table and the observed trajectories. On demonstrations starting from rest, the solver fits a causal response with 16 lags. Each channel can depend on a different action axis. We combine three fits with weights based on error on the omitted demonstrations. We accept the prediction only if the average normalized error is at most 0.05, the worst demonstration error at most 0.09 and the visible history error at most 0.08. For planning we split the eight actions into two blocks and search their summed responses for a match to the goal.

For sparse nonnegative pressure readings, we pool measurements across four quadrants by reflecting and rotating commands. We require a matching current command and weight earlier observations by the similarity of the last three commands. The model can supply either the full forecast or half of it. For nonzero initial readings, a separate test estimates the next velocity from the previous velocity and action. If the normalized validation error exceeds 0.05, a plan previously assigned to code goes to Direct. The original policy handles the remaining requests. None of these tests reads a family identifier.

\lead{Attribution.} On the original 120 systems, the revision scored 76.61. Its 1.55-point gain over the original policy comprised 1.21 points from the elastic response fit, 0.26 from deferring uncertain plans and 0.08 from pressure pooling. These changes affected disjoint sets of requests. With the revised tools, assigning routes within each family at random gave 76.28 on average. The difference was 0.33 points ($p=0.010$). This result is exploratory because the original outcomes informed the revision.

\lead{Tests.} We use two-sided paired sign flips over system means (exact up to 16 nonzero differences, otherwise 200,000 draws) and apply Holm correction to the two comparisons against Direct and the original harness. Flipping all systems in a family together gives a separate sensitivity check. To study allocation, we permute each system's three code weights together among systems in its own family 100,000 times. Each recipient keeps its own demonstrations, programs and forecasts. The null mean is the exact average over compatible donors. We compare absolute distances from this mean for a two-sided test. The shuffle preserves calls per task, but the lengths of the selected responses can change.

\begin{center}
\small
\begin{tabular*}{.93\linewidth}{@{\extracolsep{\fill}}lrrrrrrr@{}}
\toprule
Method & Memory & Rollout & Planning & Mean & Calls & Tokens (M) & Uncached (M)\\
\midrule
Direct &72.75&68.55&77.94&73.08&108&1.879&0.792\\
Revised code &75.00&70.60&77.01&74.20&0&0&0\\
Original harness &75.34&71.44&78.80&75.19&70&1.221&0.505\\
Revised harness &76.86&72.35&79.95&76.39&65&1.108&0.440\\
\bottomrule
\end{tabular*}
\end{center}

\lead{New systems.} The original evaluator reproduced both scores on each of the 108 requests. All replies were valid. The revision returned 15 direct predictions, 50 mixtures and 43 program outputs. It gained 2.18 points over its own code branch. The estimated serial time fell from 5,197 seconds for Direct to 2,639 seconds including 58 seconds of local processing. Most of the improvement over the original policy came from the elastic solver (0.92 points). Pressure pooling added 0.14 points and plan deferral added 0.13 points.

\lead{Strength of evidence.} The system-level paired differences were 3.30 points over Direct and 1.19 over the original harness. Both system tests gave Holm $p=0.004$. Flipping whole families gave $p=0.063$ and $p=0.25$, respectively. Against a three-point improvement over Direct, the two-sided system test gave $p=0.80$. These data support improvement on new draws from known families. They do not establish transfer to unseen physical families.

\lead{Local predictions at fixed routing decisions.} Each row fixes the calls, replies and blend weights on 108 requests. We swapped local predictions without recomputing routes. For planning, this swaps the entire action sequence when code supplies the plan.

\begin{center}
\small
\begin{tabular*}{.91\linewidth}{@{\extracolsep{\fill}}lrrrrr@{}}
\toprule
& & \multicolumn{2}{c}{Mean score $\uparrow$} & & \\
\cmidrule(lr){3-4}
Routing decisions & Calls & Original tools & Revised tools & Gain & Holm $p$\\
\midrule
Original & 70 & 75.19 & 75.82 & $+0.62$ & 0.141\\
Revised & 65 & 74.83 & 76.39 & $+1.56$ & 0.023\\
\bottomrule
\end{tabular*}
\end{center}

\lead{Exploratory tests.} We applied the same paired sign flips to system means and corrected four comparisons with Holm. The two routing swaps gave $-0.36$ with original tools ($p=0.346$) and $+0.57$ with revised tools ($p=0.088$). Neither was significant. Differences use unrounded scores. These controls reuse the follow-up sample.

\lead{Allocation controls.} A shuffle within families scored 75.99 on average ($p=0.043$). Shuffling across families gave 74.29. Equal weighting on existing mixtures changed the score by $+0.12$ ($p=0.584$). As a separate sensitivity check, we removed the nine development demonstrations from the wave fit and its validation step. The revised harness then scored 74.09 with 73 calls ($p=0.080$ against Direct). Excluding all six wave systems instead gave 76.02 against 74.77 for Direct. These sensitivity checks are exploratory.

\lead{Sources of the gain.} We examined the within-family shuffle by task and family after the aggregate test. The largest differences were on waves ($+1.50$ points) and latches ($+0.96$). The router lost 0.20 points on pressure readings. All 18 elastic queries used code, so shuffling within that family had no effect. Keeping all branch choices but using half weights on mixtures retained a 0.31-point gain over the corresponding shuffle. This decomposition describes the sample. It gives no independent evidence for any individual family.

\clearpage
\section{Tool Updates and Action Forecasts}\label{sec:rsicontrols}
\subsection{Tool revision with matched histories}
\begin{table}[!ht]\centering
\caption{Robot force prediction. The first batch covers 17 tasks and the reuse batch covers six. Each task has equal weight. Bold marks the best score per batch.}
\label{tab:robotrefit}
\small
\renewcommand{\arraystretch}{1.08}
\setlength{\tabcolsep}{3pt}
\begin{tabular*}{.78\linewidth}{@{\extracolsep{\fill}}lrrr@{}}
\toprule
& & \multicolumn{2}{c}{Mean score $\uparrow$}\\
\cmidrule(l){3-4}
Library update & Records/task & First & Reuse\\
\midrule
Initial fit & 24 & 58.85 & 56.02\\
\midrule
Refit winner & 40 & 60.60 & 58.68\\
Reselect program & 40 & 60.60 & \textbf{60.16}\\
\addlinespace[2pt]
One revision & 40 & 60.86 & 59.25\\
Two revisions & 40 & \textbf{61.03} & 59.15\\
\bottomrule
\end{tabular*}
\end{table}

\lead{Source of the gain.} On the first batch, two revisions raised the score by 2.18 points over the initial fit. Refitting the initial winner on 40 records accounted for 1.75 points. With the same 40 records, two revisions gained 0.43 points over reselection on the first batch and lost 1.00 point on reuse. Differences use unrounded scores. Table~\ref{tab:rsi} reports a separate experiment with a fixed proposal budget.
We replayed the proposals from three saved GPT-6.3 Astra calls at medium reasoning effort. The model proposed four programs in each call. The first call used the task description and allowed operators. Later calls also received normalized errors from the active programs. Each proposal applied to all robot tasks. The host chose and fitted programs separately on each task. The three calls used 44,424 total tokens and 16,008 uncached tokens. A new query used no model tokens after the library was frozen.

\lead{Paired evaluation.} The first batch has 208 queries across 17 tasks. The reuse batch has 44 different queries from six of these tasks. Both use the same development histories. The six reuse tasks each contribute different queries from those in the first batch. We keep the batches separate because their task mix differs. We compute $100B/(B+E)$ at each horizon, where $E$ is mean absolute error and $B$ is the error of predicting no force change. We average horizons within each task and weight tasks equally. The evaluation queries are disjoint from the development records within each task. We had examined these data in earlier studies.

\lead{Controls.} The initial fit uses 24 records. Refit keeps the initial winner and fits it to all 40 records. The original pool condition resubmits the first four specifications at every round. One revision uses the second set again in the final round. Two revisions use all three sets in order. All three pool conditions apply identical replay, pruning and fallback rules at 24, 32 and 40 records. These comparisons test the contribution of the saved proposals. They do not compare feedback against an equal number of independent proposals.

\lead{Uncertainty.} We resampled paired tasks 20,000 times within each batch. In the first batch, the gain over the initial fit was 2.18 points with a descriptive 95\% interval of $[0.93,3.60]$. With equal histories, the gains over refitting, reusing the original proposals and allowing one revision were 0.43 $[-0.29,1.19]$, 0.43 $[-0.30,1.13]$ and 0.16 $[-0.06,0.44]$. On reuse, the corresponding differences were 0.47 $[-1.44,2.75]$, $-1.00$ $[-3.93,0.59]$ and $-0.10$ $[-0.42,0.13]$. These exploratory intervals condition on a shared proposal sequence. They omit variation across model runs.

\lead{Board wiping.} The first program uses force, recent changes, the command gap and travel. At 32 records the library selects an alternative from the original pool. At 40 records it selects a new program that predicts absolute load. The three lines below show the stored target, features and regularization strength in order.
\begin{quote}
\inlinecode{795E26}{delta}\inlinecode{001080}{:F,d,r,gap,travel:4}\\
\inlinecode{795E26}{delta}\inlinecode{001080}{:F,d,gap,lag,ratio:12}\\
\inlinecode{795E26}{load}\inlinecode{001080}{:F,r,gap,travel,lag,kx:4}
\end{quote}
Here \inlinecode{001080}{lag} measures command displacement minus tool travel. The term \inlinecode{001080}{kx} multiplies current force by travel. On the first batch the refitted winner scored 63.89, one revision scored 66.09 and two scored 66.09. On reuse the corresponding scores were 64.45, 65.78 and 66.05. We chose this example after examining the tasks.

\lead{A failure on reuse.} On plug insertion, a revised program predicted the absolute load from recent force spikes and tool travel. It survived both updates. On the reuse batch it scored eight points below selection from the original pool. This one loss outweighed smaller gains on the other five tasks. The replay check guards against execution failures, but a valid program can still transfer poorly.

\subsection{Forecast errors by family}
Hard Forecast asks for a forecast under each candidate command before the system chooses one. Table~\ref{tab:families} separates the six families.

\begin{table*}[!ht]
\centering\small
\caption{Astra on Hard Forecast, with 12 validation systems per family. Lower normalized error is better. The last three columns count the systems assigned to each output rule. A blend uses both forecasts.}
\label{tab:families}
\begin{tabular*}{\textwidth}{@{\extracolsep{\fill}}lrrrrrrr@{}}
\toprule
&\multicolumn{4}{c}{Forecast error $\downarrow$}&\multicolumn{3}{c}{Harness outputs}\\
\cmidrule(lr){2-5}\cmidrule(l){6-8}
Family & Direct & Code only & Codex & Our harness & Direct & Blend & Code\\
\midrule

Cloth & 0.066 & 0.092 & 0.079 & \textbf{0.065} & 0 & 12 & 0\\
Collisions & 1.064 & \textbf{0.700} & 1.140 & 0.832 & 2 & 10 & 0\\
Latch & 0.013 & 0.020 & \textbf{0.011} & 0.013 & 11 & 1 & 0\\
Pressure pad & 0.047 & 0.078 & \textbf{0.041} & 0.059 & 10 & 2 & 0\\
Elastic surface & 0.038 & \textbf{$<0.001$} & 0.020 & \textbf{$<0.001$} & 0 & 0 & 12\\
Water waves & 0.398 & 0.430 & 0.419 & \textbf{0.305} & 5 & 7 & 0\\

\bottomrule
\end{tabular*}
\end{table*}

\subsection{Water waves}\label{sec:waterwaves}
\begin{figure*}[!ht]
\centering
\includegraphics[width=\textwidth]{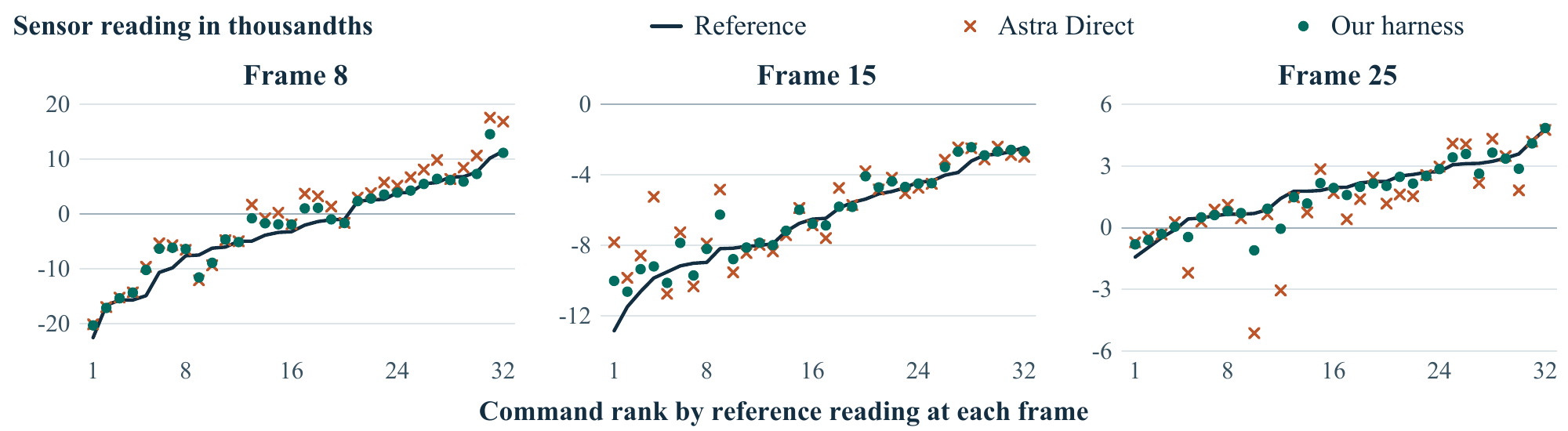}
\caption{Water waves in Hard Forecast, from the validation split. Each panel shows all 32 candidate commands for one hidden system. We sort commands by the true reading separately at each time for display only. The model never sees this order. The vertical scale changes across panels. Among the seven systems that used both forecasts, we show the median case by harness error.}
\label{fig:water}
\end{figure*}

\lead{Choice of example.} We chose water after inspecting the results. Among the six families, it had the largest reduction in mean error relative to the best of the three baselines. The task supplies a short history of wave responses. Each new command has three channels. The system must predict a signed reading at three times and pick the command that brings the final reading closest to a target.

In seven systems, the harness combined the fitted response with Astra. In the other five, it used Astra alone. Across all twelve, error fell from 0.398 for Direct to 0.305 for the harness. Code alone reached 0.430. A program can help a combined forecast even when it is less accurate on its own.

\lead{Choosing an action.} Across the 96 readings in this example, normalized error fell from 0.423 to 0.218. Yet Direct picked a command closer to the target. A small error near the target can change the winning action even when large errors elsewhere disappear. Code alone selected the best command in this case.

\lead{Limits.} On collisions, code alone had the lowest mean error. On the pressure pad, Direct beat the harness. For water, the harness used every Direct call and spent the same number of model tokens. Savings depend on skipping calls in other settings.

\lead{Coverage and cost.} The harness made twelve calls without a second check. Both Direct and the harness used 197,991 total and 44,647 uncached tokens. Logged Direct calls took 430 seconds in total. Local computation added 2.8 seconds in replay. Codex used 199,945 total and 51,209 uncached tokens over 504 seconds. Code alone ran locally in 2.8 seconds. All timings exclude setup.

\lead{Wave fit.} The host selects six trials with the requested history. It compares the scale, mean and spread of each response channel to stored development responses. For the example in Figure~\ref{fig:water}, the host combines a pooled quadratic response and a robust fit with local residual correction. The code forecast gives the robust fit 58\% weight. A separate blend gives the resulting code forecast 58\% weight and Direct 42\%. For the largest negative Direct prediction at frame 25, the reference was 0.00070. The blend moved the prediction from $-0.00513$ to $-0.00110$. The example has normalized errors of 0.423 for Direct, 0.209 for code, 0.245 for Codex and 0.218 for the harness.

\lead{Family uncertainty.} We resampled systems in pairs across methods 20,000 times. The mean error differences from Direct, code and Codex were $-0.093$, $-0.124$ and $-0.114$. The descriptive 95\% intervals were $[-0.149,-0.042]$, $[-0.274,0.005]$ and $[-0.227,-0.035]$. They do not adjust for choosing this family after inspection.
\clearpage
\section{Feedback at a Fixed Proposal Budget}\label{sec:feedbacktest}
The robot force column of Table~\ref{tab:rsi} reports the two-round means from this study. Its gain compares 62.390 with 62.372 for reselection.
\subsection{Design}
The robot study in Table~\ref{tab:robotrefit} adds candidates along with feedback. A model might improve simply by trying more programs. We ran a separate experiment to isolate the value of showing the model the results of previous trials. We fixed the protocol before collecting new proposals.

\lead{Inputs.} Each run starts with the same four programs and 24 examples per task. At 32 and 40 examples, GPT-6.3 Astra proposes four more programs at medium reasoning effort. Both groups see their own earlier proposals. Only one group sees the programs that survived, the number of tasks retaining each program and their normalized errors at each horizon. The comparison measures this feedback as a whole. It cannot separate the effect of the error values from the identities of surviving programs.

\lead{Selection.} Both groups fit candidates and select programs using the same four folds, operator set and capacity. No query or evaluation label enters the prompt. Replaying the latest available proposal set on 40 examples gives the one-round control. Replaying the original four at each update gives the control without new calls.

\lead{Evaluation.} We pooled 524 distinct evaluation episodes from three archived batches across 17 tasks. Within each task we checked that episode identifiers never repeat across development and evaluation. We computed the force score in Appendix~\ref{sec:rsicontrols} on the pooled episodes and weighted tasks equally. The task mix and episode counts differ from Table~\ref{tab:robotrefit}. We only compare methods within each experiment.

\subsection{Paired results}
We randomly assigned feedback to one of two generation streams in each of twelve pairs. The primary outcome was the mean score difference after two rounds. We enumerated all 4,096 swaps of the paired assignments. Feedback won nine pairs and improved the score by 0.148 points (two-sided $p=0.0078$, paired 95\% $t$ interval $[0.044,0.251]$). This interval covers variation across generation runs on fixed tasks.

\begin{center}
\small
\begin{tabular*}{.88\linewidth}{@{\extracolsep{\fill}}lrrrr@{}}
\toprule
Proposal policy & Frame 2 & Frame 6 & Frame 18 & Mean\\
\midrule
One round without feedback & 59.222 & 66.145 & 61.567 & 62.311\\
One round with feedback & 58.994 & 66.226 & 61.856 & 62.359\\
Two rounds without feedback & 58.990 & 66.148 & 61.589 & 62.242\\
Two rounds with feedback & 58.985 & 66.224 & 61.961 & 62.390\\
\bottomrule
\end{tabular*}
\end{center}

\lead{Second round of feedback.} A second round with feedback gained 0.031 points $[-0.074,0.136]$. The feedback advantage grew by 0.101 points from the first to the second round ($p=0.223$). Reselecting the original programs scored 62.372. Two feedback rounds improved on that control by 0.018 points $[-0.047,0.082]$.

\lead{Sensitivity.} The largest gain appeared at 18 frames. Ten of seventeen tasks improved overall. Resampling tasks and generation pairs independently 20,000 times gave a descriptive interval of $[-0.217,0.509]$ for the mean gain. These secondary analyses are exploratory. The experiment uses previously studied robot tasks and does not test transfer to unseen systems.

\lead{Candidate quality.} We scored every proposed program after the experiment. Feedback raised the mean score of new proposals from 61.011 to 62.070. Selecting the best program per task using evaluation labels would give 63.456 without feedback and 63.461 with it. Those values describe the candidate pools only. The deployed selector never sees these labels.

\lead{Revision cost.} Each group used 24 model calls and produced 96 valid proposals. Without feedback, the calls used 353,972 total tokens and 114,740 uncached tokens. With feedback, they used 358,626 and 131,298. Summed client times were 180 and 160 seconds, respectively. Calls ran concurrently. These totals exclude shared initialization, local replay and offline analysis.
\clearpage
\section{Adaptation from Early Interactions}\label{sec:coldstart}
The new dynamics column of Table~\ref{tab:rsi} uses later trials on the same system. We also test transfer to new parameter draws below.
\lead{Scope.} We tested the library update mechanism in isolation. Each family began with an empty interaction history and the same three linear programs. We supplied no family identifier, dedicated solver or previous family memory. The operator vocabulary is a prior. Novelty refers to the initial library and its experience. We cannot establish novelty to Astra during pretraining. This experiment uses structured scalar observations and separate synthetic generators. It does not measure the full Hard router or visual perception.

\lead{Sequence.} Each trial starts at zero and contains 16 commands sampled uniformly between $-1$ and $1$. The first two trials select and fit the initial program. On trials three and four we supply eight observed transitions and predict the remaining eight steps from their commands. After both outcomes arrive, we permit one library update. The next eight trials test the frozen program on the same system. For transfer we retain its feature set and fit its coefficients on four trials from each of 12 new parameter draws per family. Each draw contributes eight further test trials. All methods receive the same evaluation prefixes and commands.

\lead{Programs.} The host fits changes in the reading by ridge regression with penalty 0.01. The initial three programs use the current reading and command with zero, one or two extra lags. The proposal language has 82 features including lags, products, powers, signs and differences. Astra at medium effort proposes four lists of up to 12 terms. We compare the original and proposed programs by holding out one observed trajectory at a time and measuring mean absolute error over its last eight steps. Ties favor earlier entries. We refit the winner before evaluation. Predictions feed back into the next step and are clipped to $[-4,4]$.

\lead{Controls.} Both proposal conditions receive the same four traces, initial library and initial winner. Only the feedback condition receives the early predictions and signed residuals. The observation condition can infer errors from the traces. Each condition used eight calls and produced 32 valid proposals. The all-feature ridge control was added after scoring to check the effect of a richer vocabulary.

\begin{center}
\small
\begin{tabular*}{.90\linewidth}{@{\extracolsep{\fill}}lrrrr@{}}
\toprule
& \multicolumn{2}{c}{Mean score $\uparrow$} & \multicolumn{2}{c}{Proposal tokens}\\
\cmidrule(lr){2-3}\cmidrule(l){4-5}
Method & Later trials & New instances & Total & Uncached\\
\midrule
Initial fit on two trials & 68.39 & 69.25 & 0 & 0\\
Refit the initial winner & 70.10 & 70.00 & 0 & 0\\
Reselect from the original library & 70.28 & 70.08 & 0 & 0\\
Ridge with all features & 91.06 & 89.86 & 0 & 0\\
Propose from observations & 96.32 & 96.44 & 126,897 & 52,145\\
Propose with explicit errors & 96.26 & 96.46 & 127,215 & 48,367\\
\bottomrule
\end{tabular*}
\end{center}

\lead{Scoring.} Each trial scores $100/(1+e)$, where $e$ is the mean absolute error divided by the standard deviation of readings in the first two trials of that instance. We average trials, instances and families in order. Exact two-sided paired sign flips use eight family means. Holm correction covers feedback against reselection and against observations alone on both panels. Gains over reselection were 25.98 and 26.38 points (adjusted $p=0.063$ each). Gains over observations alone were $-0.06$ and $+0.02$ (adjusted $p=1$ each). These exploratory tests condition on one generation per family and arm.

\lead{Failure and reuse.} The families cover delayed actuation, asymmetric damping, switching gain, a quadratic response, backlash, saturation, command reversal and coupled memory. For delayed actuation the revised program selected the current reading and a command from three steps earlier. The original library only reached two steps back. For backlash the later score fell from 80.24 to 77.72. The control with all features recovered much of the mean improvement without a model call.
\clearpage
\section{Original Core Evaluation}\label{sec:multiworld}
This appendix describes the earlier runs used for calibration. Tables~\ref{tab:overall} and~\ref{tab:efficiency} use fresh Direct replies. Astra and Sol used medium effort in the earlier runs. Opus 5.5 and Fable used the Claude Code default. The logs omit the effective level. Removing the bouncing ball task reduced Astra's earlier gain to 0.002 points.

Across 19 tasks we use numerical histories. Some tasks also supply a future action. The recording studies in Appendices~\ref{sec:stream} and~\ref{sec:push} use separate protocols.

\subsection{Inputs and scoring}
\lead{Tasks.} We predict force during pressing, insertion, wiping, zipper motion, drawer pulling and microwave operation. PushT uses one window per episode. Foam and droplet tests each use 16 queries from a new source. Simulations cover five-ball collisions, a pendulum, a hardening spring, Hertz contact, a pulled sheet and a shallow tank.

\lead{Protocol.} Models receive identical queries in batches. The harness also uses calibration labels and physical priors. Compute and label budgets differ. Earlier results for Astra and Opus informed development. We fixed the rule before testing Fable and Sol.

\lead{Score.} We average Euclidean errors within and across episodes, material groups or trials. Let $E$ be this error and $B$ the error of predicting zero. The score is $100 B/(B+E)$. A tie scores 50, including two zero errors. For a displacement, zero means no movement. For an absolute state, the score depends on the coordinate origin. Small differences near 100 can mask large relative changes in error. We give every task equal weight within its family. Each subset averages only the families it contains.

\subsection{Forecast choices}
The first three numerical columns count outputs over 308 queries per model. To measure sensitivity, we remove one task at a time and recompute the gain over Direct. Dropping robot pushing leaves six families. The range describes task composition, not sampling uncertainty. The last columns exclude cached inputs.
\begin{center}
\begin{tabular*}{\linewidth}{@{\extracolsep{\fill}}lrrrrrrrr@{}}
\toprule
Backbone & \multicolumn{3}{c}{Queries} & \multicolumn{2}{c}{Gain after omission} & \multicolumn{3}{c}{Uncached tokens}\\
Model & Direct & Mixed & Code & Min & Max & Direct & First pass & Reuse\\
\midrule
Astra & 220 & 32 & 56 & 0.002 & 1.559 & 142601 & 327084 & 104642\\
Opus & 252 & 8 & 48 & 0.456 & 0.676 & 111910 & 229465 & 81967\\
Fable & 212 & 24 & 72 & 0.195 & 0.356 & 198224 & 285207 & 84063\\
Sol & 244 & 8 & 56 & 0.085 & 0.283 & 129370 & 321930 & 95743\\
\bottomrule
\end{tabular*}
\end{center}

\subsection{Cost of reuse}\label{sec:budget}
The first pass includes program generation and calibration. Reuse keeps the program and policy. Direct and mixed requests still pay for model calls. We reconstruct both scenarios from 236 logs and count a shared batch once per pass.
\begin{center}
\small
\begin{tabular*}{.90\linewidth}{@{\extracolsep{\fill}}lrrrrrr@{}}
\toprule
Backbone & \multicolumn{2}{c}{Direct} & \multicolumn{2}{c}{First pass} & \multicolumn{2}{c}{Reuse}\\
Model & Tokens & Seconds & Tokens & Seconds & Tokens & Seconds\\
\midrule
Astra & 366857 & 795.4 & 873644 & 1483.1 & 277570 & 370.8\\
Opus & 166932 & 565.8 & 365248 & 1093.0 & 126985 & 360.1\\
Fable & 283162 & 1264.5 & 486604 & 1580.5 & 145847 & 404.9\\
Sol & 414170 & 1187.9 & 982026 & 2460.9 & 313471 & 761.7\\
\bottomrule
\end{tabular*}
\end{center}
Tokens include cache reads. Client seconds sum overlapping calls and exclude local compute. Only 20 of 76 pairs ran on code alone. Local replay matched all 232 such forecasts. First use always cost more tokens. Reuse saved 24--48\% overall. On measured tasks Astra and Opus saved zero, Fable 15\% and Sol 9\%.

\lead{Break-even point.} The bars count 308-query passes until cumulative token use first falls below Direct. This estimate assumes the same mix of tasks, call costs and valid programs on every pass. The first pass includes setup.
\begin{center}
\newcommand{\passes}[2]{#1\enspace{\color[HTML]{006D60}\rule{#2em}{.65em}}\enspace#2}
\passes{Astra}{7}\qquad\passes{Opus}{6}\qquad\passes{Fable}{3}\qquad\passes{Sol}{7}
\end{center}
\subsection{New actions}
MuJoCo supplies the reference for a glancing impact, a damped slider and a bouncing ball. Each task uses 16 examples, eight calibration actions and 16 test actions. Initial speed rises from 0.65--1.25 to 1.45--2.35 m/s. For the ball we also increase downward speed. Halving the integration step from 0.25 ms changed the three mean reference displacements by 3.27, 0.034 and 9.06 mm in Euclidean distance. Differences below these scales need caution.

\clearpage
\subsection{Physics tools in use}\label{sec:tools}
The task supplies a scene type and an action range. Each row below is a local solver we implemented. All four models requested the same five trials across three simulated tasks. Each trial called \inlinecode{795E26}{build}, \inlinecode{795E26}{identify} and \inlinecode{795E26}{verify} in order. The host ran the numerical solver. The table lists the fitted value and the mean Euclidean error on two verification actions per task. Errors have different output dimensions across tasks.

\begin{center}
\begin{tabular*}{\linewidth}{@{\extracolsep{\fill}}llllr@{}}
\toprule
Action & Solver & Fitted parameter & Forecast & Error (mm)\\
\midrule
Launch a ball & \inlinecode{001080}{impact} & Impulse share 0.45 & Five positions at 0.65 s & 39.45\\
Move a cloth pin & \inlinecode{001080}{stretch} & Compliance 0.0002 & Two corners at 0.30 s & 29.92\\
Move a cloth pin & \inlinecode{001080}{sheet} & Compliance 0.012 & Two corners at 0.30 s & 5.75\\
Accelerate a tank & \inlinecode{001080}{coarse} & Drag 1.0 & Five depths at 0.30 s & 2.85\\
Accelerate a tank & \inlinecode{001080}{fine} & Drag 3.0 & Five depths at 0.30 s & 0.54\\
\bottomrule
\end{tabular*}
\end{center}

\lead{A recorded call.} A horizontal pulse accelerates a half-meter tank for 0.12 s. After checking the ten-cell solver, the model requested a fifty-cell solver. The second request in the log reads
\begin{center}
\inlinecode{795E26}{[}\inlinecode{001080}{\{"tool":"build","model":"fine"\},}
\inlinecode{001080}{\{"tool":"identify"\},}
\inlinecode{001080}{\{"tool":"verify"\}}\inlinecode{795E26}{]}
\end{center}
The host searched seven drag values on two fitting pulses. It ran the selected value on two different pulses, then kept the solver with lower validation error. Both grid resolution and drag changed. The plot shows the first validation action.

\begin{center}
\includegraphics[width=.94\linewidth]{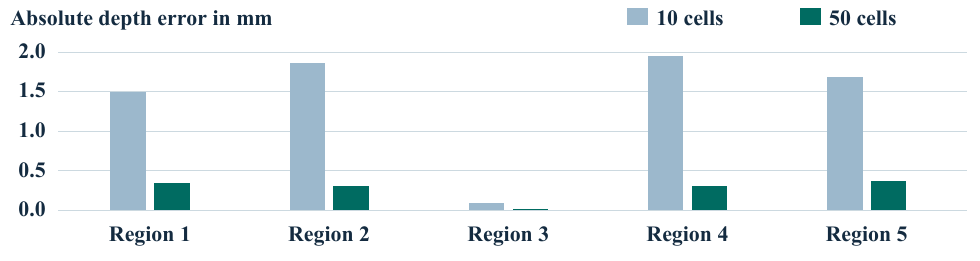}\par
\smallskip
\parbox{.94\linewidth}{Depth error after a $1.3$ m/s$^2$ pulse. Each region spans 10 cm from left to right. The reference uses 100 cells. All three resolutions share a one-dimensional shallow-water model.}
\end{center}

\lead{From tool to forecast.} The first four actions fit and verify the solvers. Eight more calibrate the choice between code and Direct. The last eight test the frozen policy. All four models used Direct for the chain and the tank. For cloth, Fable and Sol mixed the fitted sheet prediction with Direct. Astra and Opus kept Direct. A model can request a tool without adopting its output.

\lead{Scope.} Each task uses one simulated scene. Cloth references use a $10\times10$ mesh. The two candidates use $4\times4$ and $8\times8$ meshes. The larger mesh also adds diagonal and longer distance constraints. The tool does not simulate garment self-contact. The tank tool rejects overflow. These checks illustrate tool use under known scene types. They cannot establish transfer to real cloth or fluids.

\subsection{Tool revision during development}\label{sec:toolrevision}
In a separate study we let Astra update a library of short programs. We initialized the library from 24 records and added eight records twice. At each round we replayed the current programs on four folds of the available history. The model received the normalized error at each forecast horizon and proposed new combinations of allowed operators. A host compiler checked each specification before replay. For robot tasks we shared error summaries across tasks and fitted parameters on each task separately.

\lead{Selection and fallback.} Each task kept up to three distinct programs. Earlier programs won ties. The library discarded duplicates and tried the next valid entry if execution failed. For board wiping the selected program predicted force changes at 24 and 32 records, then absolute load at 40. For microwave operation the library admitted no new candidate at 32 records and reused existing programs.

\lead{Scope of self-improvement.} The feedback loop changes the programs available for the next round. The model weights, operator set and update algorithm remain fixed. These robot data had been examined previously. We use this study to illustrate tool maintenance. It does not establish an independent gain from recursive revision.

\clearpage
\section{Forecast Selection}\label{sec:selection}
\subsection{Ball states}
\lead{Inputs.} For each measured rally we select one shot followed by a table bounce. We supply 98 calibration shots from a separate opponent. Each simulated system provides 36 calibration shots and five queries. Four families vary aerodynamic and contact parameters. Two introduce speed-dependent friction or spin loss about the surface normal. We condition on a bounce occurring. The contact program fits drag, lift, spin decay, restitution and friction. It adds a residual correction only if calibration supports it.

\lead{Decision.} For each state field we compute the mean Euclidean prediction error $E$ and the mean norm $B$ of the observed change. The field score is $100 B/(B+E)$. Let $c$ denote the program's calibration error ratio $E/B$. We estimate the model's relative error scale $k$ from the root mean square of normalized errors on 17 development groups. The code weight is $k^2/(k^2+c^2)$. For a query outside calibration coverage, we raise $c$ to at least $k$. We estimate the mixture error as $ck/\sqrt{c^2+k^2}$ under an independent error approximation. If the average predicted score gain over code is below one point, the batch runs on code alone. Correlated errors can invalidate this estimate.

\subsection{Paired comparisons}
\lead{Analysis.} One measured and two simulated batches had invalid Direct replies. The original complete-response criterion failed. We retained the other 56 measured batches (328 shots) and 70 simulated batches (350 shots). We average fields and batches within each opponent or simulation family, then give the twelve strata equal weight. The intervals condition on these strata. We use the larger of a one-sided stratified $t$ probability and a centered bootstrap probability from 100,000 within-stratum draws. Six post hoc contrasts use Holm correction. We retain the wider two-sided Bonferroni intervals for nine comparisons from the original analysis. We require both an adjusted probability below 0.05 and a positive lower bound.

\begin{center}
\small
\begin{tabular*}{.94\linewidth}{@{\extracolsep{\fill}}lrrr@{}}
\toprule
Comparison with adaptive selection & Gain & Interval & Adjusted $p$\\
\midrule
Direct & 2.279 & [1.820, 2.738] & $<0.001$\\
Code & 0.219 & [0.011, 0.427] & 0.0057\\
Equal mixture & 0.969 & [0.720, 1.218] & $<0.001$\\
One weight fitted on development data & 0.219 & [0.011, 0.427] & 0.0057\\
Direct on measured shots, code on simulations & 0.336 & [0.167, 0.505] & $<0.001$\\
Equal mixture on measured shots, code on simulations & 0.015 & [$-0.011$, 0.042] & 0.0447\\
\bottomrule
\end{tabular*}
\end{center}

\lead{Interpretation.} Switching from an equal mixture on every shot to code alone in simulation explains almost all the advantage over uniform mixing. The last Astra ablation holds that call pattern fixed. Its interval includes zero.

\subsection{Model calls}
The harness mixed forecasts on 56 measured batches and used only code on 70 simulated batches. Mean code weights on recordings were 0.49 for position, 0.52 for velocity and 0.38 for spin. The totals below sum all 126 pairs without reweighting.

\lead{Tool costs.} We count client-reported input and output tokens across the session. These cover model requests for tools, generated code and tool results read by the model. Logs do not separate these costs by step. Codex recorded 1,082 command executions in 126 sessions. Claude Code requested 142 shell calls in 12 completed sessions, including 28 denied requests. Local solver time includes fitting on a calibration cache miss. Harness time also includes local selection. Neither step sends a model request.
\begin{center}
\begin{tabular*}{.86\linewidth}{@{\extracolsep{\fill}}lrrr@{}}
\toprule
Method & Batches using a model & Total tokens & Uncached tokens\\
\midrule
Astra Direct &126&2,872,589&1,302,797\\
Code alone &0&0&0\\
Our harness &56&1,382,051&689,571\\
Codex &126&26,257,506&2,194,311\\
\bottomrule
\end{tabular*}
\end{center}
Against Codex, estimated savings averaged 196,982 tokens per batch under equal panel weights. The adjusted interval was [184,865, 209,099] with Holm $p<0.001$ across the original nine contrasts on complete pairs. We treat time and uncached counts as descriptive. For fixed mixtures we sum the costs of the required calls and local predictions.

\lead{Codex comparison.} The harness scored 0.172 points below Codex. The paired interval $[-0.568,0.223]$ crossed the noninferiority margin of $-0.5$. The estimated reduction in total tokens per batch was 94.1\%.

\lead{Hard Forecast.} We compared the harness with a simple average of code and Direct on 72 systems. We resampled systems within each family 20,000 times and weighted families equally. All four exploratory 95\% intervals included zero.

\lead{Program revision.} With the mixture weights fixed, replacing the earlier contact program raised the measured score by 0.724 points on the same 56 batches. The adjusted interval was $[0.535,0.913]$. Fable 5.2 used high effort for both programs. The comparison includes developer feedback and cannot isolate autonomous improvement.

\subsection{Fixed rules and model transfer}
Astra Direct and Codex used medium effort. Codex could run Python. The first rule averages both forecasts on every shot. The other two use code alone in simulation. Scores weight recordings and simulations equally. Costs per batch exclude development.
\begin{center}
\small
\begin{tabular*}{.96\linewidth}{@{\extracolsep{\fill}}lrrrrrr@{}}
\toprule
Rule & Recorded & Simulated & Mean & Total tokens & Uncached & Seconds\\
\midrule
Equal mixture & 83.53 & 97.57 & 90.55 & 22,988 & 10,533 & 103.93\\
Direct on recordings & 82.89 & 99.48 & 91.19 & 12,338 & 6,147 & 24.24\\
Equal mix on recordings & 83.53 & 99.48 & 91.51 & 12,338 & 6,147 & 24.31\\
\bottomrule
\end{tabular*}
\end{center}
\lead{Fable pilot.} We kept the Astra policy fixed and sampled one batch per opponent and simulated setting before inference. The pilot covers 65 shots in 12 batches. Fable 5.2 used medium effort without tools for Direct and with restricted shell access for Claude Code. We retained valid replies after denied requests. We reran five calls after increasing the time limit from 600 to 1,800 seconds. Costs exclude failed attempts. Tokenizers differ across models. Results are descriptive.
\begin{center}
\small
\begin{tabular*}{.96\linewidth}{@{\extracolsep{\fill}}lrrrrrr@{}}
\toprule
Method & Recorded & Simulated & Mean & Total tokens & Uncached & Seconds\\
\midrule
Astra Direct & 81.81 & 97.23 & 89.52 & 23,199 & 11,466 & 117.47\\
Code alone & 83.96 & 99.67 & 91.81 & 0 & 0 & 0.56\\
Codex & 83.50 & 100.00 & 91.75 & 209,722 & 19,739 & 72.76\\
Astra + harness & 83.28 & 99.67 & 91.48 & 12,407 & 6,071 & 28.70\\
Fable Direct & 81.77 & 94.66 & 88.21 & 24,654 & 24,005 & 135.72\\
Fable + harness & 83.44 & 99.67 & 91.56 & 12,078 & 11,753 & 50.14\\
Claude Code & 81.69 & 97.72 & 89.71 & 280,599 & 49,076 & 585.32\\
\bottomrule
\end{tabular*}
\end{center}

\clearpage
\subsection{Transfer to new systems}\label{sec:transfer}
The ball predictor beat Direct on two of three simulated systems. A separate rocking model lost on all three wooden specimens. Both tools used code for every output. These checks test transfer of a program and its calibration. They cannot isolate a gain from selection.
\begin{center}
\small
\begin{tabular*}{.86\linewidth}{@{\extracolsep{\fill}}lrrrr@{}}
\toprule
System & Direct & Code & Harness & Codex\\
\midrule
Translating surface & 99.50 & 95.39 & 95.39 & 100.00\\
Wind gradient & 93.93 & 98.52 & 98.52 & 100.00\\
Both changes & 78.84 & 93.08 & 93.08 & 99.33\\
\midrule
Wood A2 & 94.92 & 88.78 & 88.78 & 94.94\\
Wood B2 & 97.14 & 95.81 & 95.81 & 96.35\\
Wood C2 & 90.57 & 87.27 & 87.27 & 91.52\\
\bottomrule
\end{tabular*}
\end{center}

\lead{Additional systems.} We generated three new simulations with five queries each. The surface translated at $(0.65,-0.35)$ m/s in the first. Horizontal wind changed with height $z$ by $(2z,-z)$ m/s in the second, with $z$ in meters. The third combined both changes. Each system supplied 36 new calibration shots. All three bypassed Direct. The gain was largest in the combined case. These small checks are descriptive.

\subsection{A failure on wood}
\begin{figure}[!ht]
\centering
\includegraphics[width=.98\linewidth]{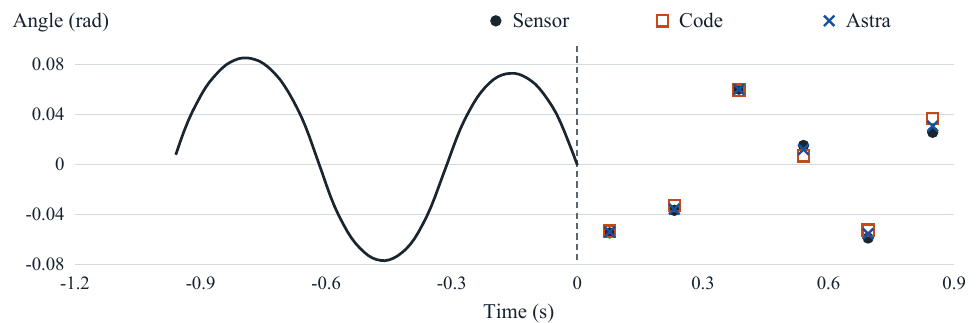}
\caption{Wood A2. The solid trace shows all 97 observations before the forecast. The dashed line marks the cutoff. The six dots to its right show the measured angles. The direct forecast and the rocking program agree closely at first. At 0.85 seconds the program predicts 0.037 radians, Astra predicts 0.031 and the measured angle is 0.026.}
\label{fig:rock}
\end{figure}

\lead{Material transfer.} A separate tool fits a rocking block's angular motion and energy loss at alternating corners. We used eight masonry trials from \citet{rocking_experiment}, shared by \citet{rocking_data} through the Built Environment Data service \citep{bed_data}. Calibration assigned all weight to code. We selected the middle specimen in each wood series from \citet{wood_data} before scoring. We supplied 97 angle samples spanning three swings and predicted six angles after the fourth crossing. There was no new action. Scores use mean absolute angle change and error over the six times. Code averaged 90.62 versus 94.21 for Direct. The harness computed both predictions on these trials. Its choice of code saved no model calls.

\lead{Reading the program.} The block alternates between two corners. The tool fits a time scale, the durations of the three observed swings and an amplitude for each side. It infers a velocity ratio for each direction of impact. The following excerpt illustrates one step. The variable \inlinecode{001080}{v} is angular speed divided by the fitted frequency scale. The code applies the loss at the next corner and computes the time to the following impact.

\begin{center}
\begin{minipage}{.84\linewidth}
\inlinecode{001080}{v *= loss\_ab} \inlinecode{AF00DB}{if} \inlinecode{001080}{side == B} \inlinecode{AF00DB}{else} \inlinecode{001080}{loss\_ba}\\
\inlinecode{001080}{ratio =} \inlinecode{795E26}{min}\inlinecode{001080}{(v / angle[side],} \inlinecode{098658}{0.999}\inlinecode{001080}{)}\\
\inlinecode{001080}{duration =} \inlinecode{098658}{2} \inlinecode{001080}{* np.}\inlinecode{795E26}{arctanh}\inlinecode{001080}{(ratio) / frequency}
\end{minipage}
\end{center}

\lead{A failed choice.} Calibration used masonry observations only. The choice to use code carried over to every wood specimen. The final forecast in Figure~\ref{fig:rock} illustrates the cost of that choice. The solver predicts the correct sign of the angle but overestimates its magnitude. These three records leave the source of the discrepancy unresolved.

\clearpage
\section{Video Prediction}\label{sec:stream}
\clipstrip{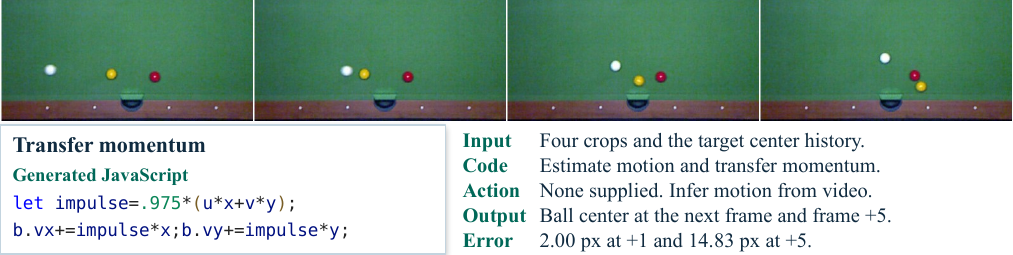}{Recording}{The video shows the recorded impact. The reported errors average over selected interactions.}

\subsection{Selected interactions}
\lead{Video.} We use real carom videos from \citet{billiard}. Overlapping recordings can repeat a shot. We group recordings by connected components of a motion overlap graph before splitting. Any group containing an earlier development recording stays in development. The collection has appeared in earlier internal experiments, so we treat these results as exploratory.

\lead{Conditional evaluation.} An external selector uses all three balls to identify likely interactions. It requires a nearly stationary target and a moving neighbor expected to pass within 30 pixels in the next three frames. It uses no future frames. We obtain 76 windows in 58 recordings from 38 motion groups. We measure Euclidean center error after five frames. We average errors over programs, then windows within a video, then videos within a group and finally groups.

\lead{Video programs.} For each of six development examples, we supply the old prediction and the measured center five frames later. Visual revision adds four ordered frames. We use medium reasoning effort and limit each JavaScript response to 8,500 characters. Each function receives the target identity, its center history, and four $256\times256$ color crops at deployment. The crop stays centered on the last measured position. The code estimates incoming motion from these pixels. It receives no other ball coordinates.

\lead{Direct prediction.} The exploratory comparison used the same six examples. Direct prediction reached 14.46 pixels. The visual program reached 14.83. Their paired interval in Table~\ref{tab:4} includes zero. Once written, the program could process a new window locally.

\subsection{Continuous video}
On 70 recordings we used the same six programs to flag motion over one ball diameter in five frames. Only 195 of 11,297 observable windows were positive. Visual revision detected about one in four events (Table~\ref{tab:5}). Its F1 advantage over text was 0.027 with a 97.5\% interval of $[-0.018,0.071]$.

\begin{table}[!ht]
\caption{Continuous replay. FP/1k counts false alarms per 1,000 negatives. We pool counts for each program before averaging its scores.}\label{tab:5}
\centering\small
\setlength{\tabcolsep}{3pt}
\begin{tabular}{@{}lrrrr@{}}
\toprule
Predictor & Precision & Recall & F1 & FP/1k\\
\midrule
Visual revision & .732 & .256 & .379 & 1.68\\
Text revision & .732 & .232 & .353 & 1.50\\
Local solver & .773 & .262 & .391 & 1.35\\
Full solver & .722 & .267 & .390 & 1.80\\
\bottomrule
\end{tabular}
\end{table}

On three manually selected \href{https://github.com/phnam05/billiard-ball-tracking/tree/43f12d5ec4de36cfe8f9f16abf46b12ae0325538}{broadcast impacts} all six programs predicted no movement. The mean error was 17.35 pixels, about one ball diameter.

\lead{Reuse on selected clips.} We ran a separate comparison without the old program in the direct prompt. A single direct answer without code missed the center by more than one ball diameter (17 pixels) in 26 windows. Averaging coordinates from three programs gave 20 misses. At two diameters the counts were seven and eight. Generating all three programs used 61,986 tokens. Ten direct batches used 205,168. These counts exclude the shared video selector.

\clearpage
\section{Contact Replay}\label{sec:3d}
\clipstrip{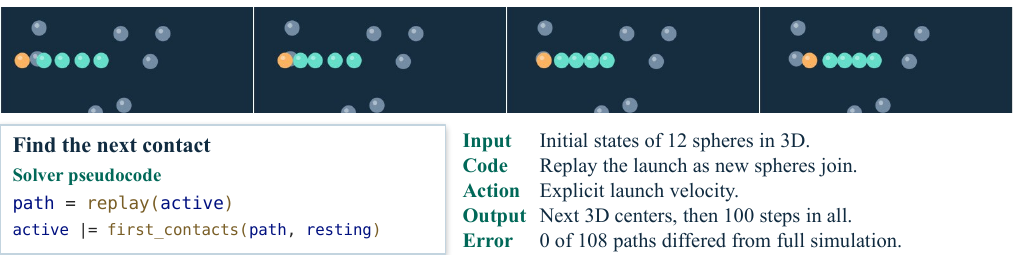}{Simulation}{The solver advances spheres in 5 ms steps. We compare all 100 steps with the full solver.}

\subsection{Expansion in three dimensions}
We ran the released Code as Worlds executor \citep{worlds} on 18 scenes per layout and six actions per scene. The reference advances twelve spheres with frictionless contact in zero gravity. Each scene uses one launch and five velocity changes. The scene resets between actions. A single expansion can miss contacts later in a chain. Repeating expansion until the active set stops growing preserved all 324 trajectories within tolerance.
\begin{table}[!ht]
\caption{Failures per 108 actions in the first two columns. We sum final body counts and lower bounds over 18 scenes per layout. Excess scenes exceed the bound after at least one action. Time divides total recursive execution time by full execution time.}\label{tab:6}
\centering\small
\setlength{\tabcolsep}{3pt}
\begin{tabular}{@{}lrrrrr@{}}
\toprule
Layout & One replay & Recursive & Used / bound & Excess scenes & Time ratio\\
\midrule
Chain &56&0&99 / 99&0&0.706\\
Grazing &5&0&57 / 53&14&0.354\\
Touching pair &57&0&137 / 101&18&0.987\\
\bottomrule
\end{tabular}
\end{table}

\subsection{Changes in object count}\label{sec:moreballs}
We fitted six functions on two-ball impacts. On 864 requests with more than eight balls, the local solver used 8.08 of 13 bodies on average. Local and full execution of the same code agreed on all sampled positions and contact histories. On ten or sixteen balls with known masses, the contact order agreed with a separate engine on 96.91\% of requests. Halving its step changed four of 288 contact histories.

\subsection{Repeated launches}\label{sec:reuse_queries}
On 48 five-ball layouts we changed the launch speed four times. Mean error in the effect of changing speed was 0.132 mm for code and 1.597 mm for Direct. Direct exceeded 5 mm of endpoint error six times and the program never did. The six errors clustered in three batches. The paired batch test gave $p=0.25$.

\subsection{Simulation cost}\label{sec:build}
\lead{Fixed selections.} For each scene, both controls receive the final count after 25 requests in advance. Both include all mandatory initial bodies. Nearest fills the remaining slots by distance to the closest mandatory body. Preview first rolls out just the mandatory bodies for all 25 actions, including wall rebounds. It ranks the remaining bodies by their smallest distance to any preview trajectory. Both then freeze their sets and execute every action with the same solver. Preview has access to future actions and extra computation. We match the budget for simulated bodies only.

On 28 recorded shots we compared the same calibration, radius and solver. Local construction from three frames took 22.65 ms per shot. The full solver with initially sleeping bodies took 22.83 ms. Both had 45.86 pixels of error. From saved detections, shortening the model prompt reduced tokens by 3.16\%. The error difference was $-1.48$ pixels with a 95\% interval of $[-9.45,6.06]$. Local state savings did not ensure a cheaper construction step.
\clearpage
\section{Actions and Robot Motion}\label{sec:push}
\clipstrip{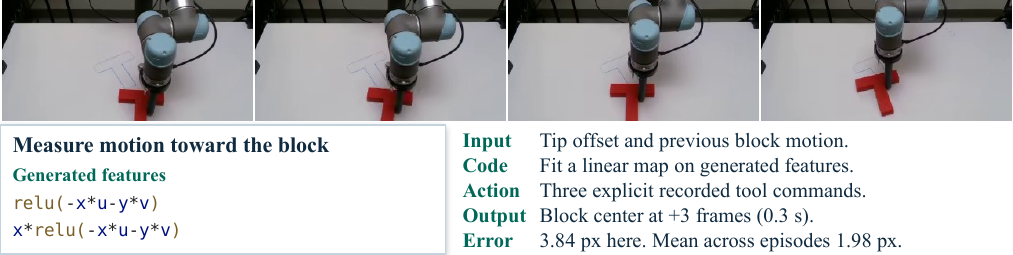}{Recording}{The orange marker shows the forecast. Green marks the measured endpoint.}

\subsection{Recorded commands}
We fitted a linear readout on 16 program features from the first 68 real PushT episodes \citep{push}. One feature measures motion toward the block. On the next 68 episodes, the program predicted the block center after three commands across 7,750 windows. We replaced the next three commands with the previous three during both fitting and evaluation to test the value of action inputs.
With the recorded commands, error fell from 2.12 to 1.98 pixels relative to the history control. The mean reduction was 0.144 pixels, with a 95\% interval of $[0.114,0.175]$ from 20,000 paired episode resamples. Error fell in 58 of 68 episodes. The zero control scored 2.13. Refitting the tree ensemble gave 1.49 with recorded commands, 1.93 with history and 1.98 with zeros. These comparisons measure the value of logged actions. They cannot establish performance on unexecuted commands.

\subsection{Learned predictors}
\begin{table}[!ht]
\centering\small
\caption{Real PushT. Mean center error in pixels after 0.3 seconds. We average windows within each episode, then average episodes. Moving covers 981 windows with displacement above ten pixels in 67 episodes. Differences compare each method with the generated program on all 7,750 windows. Negative values favor the comparator.}\label{tab:world}
\begin{tabular}{lrrrr}
\toprule
Method & All & Moving & Difference & 95\% interval\\
\midrule
Generated program &1.976&5.203&0.000&$[0.000, 0.000]$\\
No motion &3.794&13.974&$1.818$&$[1.604, 2.035]$\\
Constant velocity &2.293&5.758&$0.318$&$[0.272, 0.364]$\\
Tree ensemble &1.491&4.848&$-0.485$&$[-0.521, -0.448]$\\
Gaussian ensemble &1.346&4.100&$-0.630$&$[-0.683, -0.579]$\\
State MLP &1.915&5.345&$-0.061$&$[-0.089, -0.032]$\\
Latent GRU &1.843&5.150&$-0.133$&$[-0.162, -0.104]$\\
\midrule
State MLP, ordered commands &1.938&5.419&$-0.038$&$[-0.066, -0.009]$\\
Latent GRU, ordered commands &1.824&5.047&$-0.152$&$[-0.182, -0.122]$\\
\bottomrule
\end{tabular}
\end{table}

\subsection{Transfer to real pushes}\label{sec:arena}
A separate exploratory comparison reused these episodes. A calibrated T-shaped simulator reached 1.621 pixels. Combining generated features with raw inputs reduced ensemble error from 1.346 to 1.261 pixels. Matched polynomial features reached 1.205. A ridge readout using both current and predicted LeWorldModel embeddings reached 2.621 pixels. We evaluated the frozen PushT checkpoint with a fitted readout \citep{lewm}. Camera and action conversion affect this comparison.
\clearpage
\section{Force Forecasts}
Both examples forecast force from earlier measurements. In the robot experiment an extra sensor reading helps. In the foam experiment a fitted rule can fail on a new material.

\subsection{Robot presses}\label{sec:press}
\clipstrip{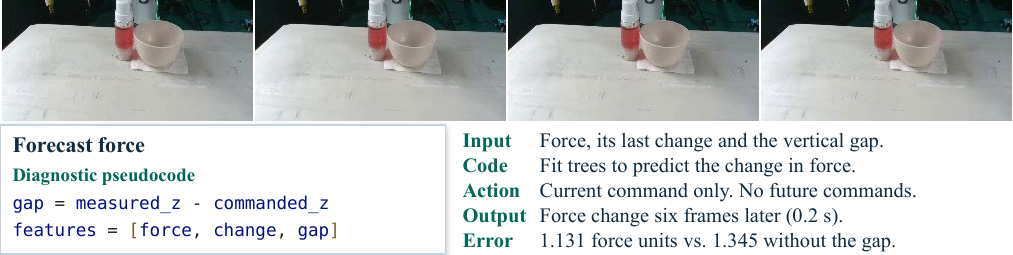}{Recording}{At frame 208 the diagnostic reads the current height gap. The error covers three tasks.}

On CRIA \citep{cria}, adding video features increased error by 2.77\% relative to force history alone. A follow-up using the measured gap between commanded and actual height reduced error by 15.9\%. These follow-up tests leave the cause of the visual errors open.

\subsection{Foam compression}\label{sec:foam}
\clipstrip{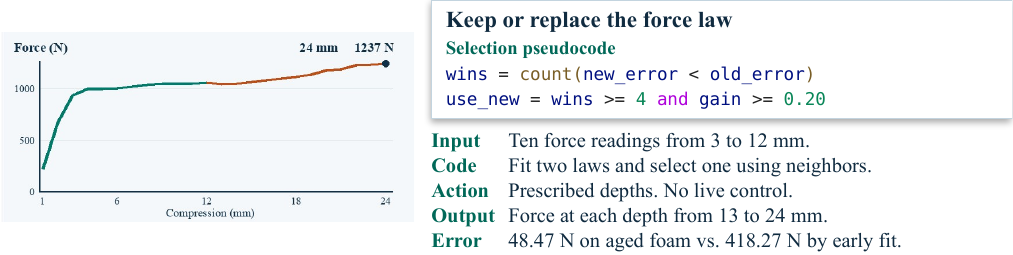}{Measured curve}{Green marks the observed readings. Orange marks the measurements used to score the forecast.}

The program fitted ten force readings from 3 to 12 mm and forecast the next twelve \citep{puf,biofoam}. On an external collection \citep{archibiofoam}, a rule based on five neighbors switched functions in three of 60 decisions. Its error exceeded kernel regression by 0.79 N. The adjusted interval was $[-2.70,3.07]$ N. Only one of four planned material families had usable data.
\clearpage
\section{Choosing a Measurement}\label{sec:probe}
These examples use one additional observation. The program selects a simulated impact or looks up a measurement from a recorded series. The final two videos plot errors across surfaces.

\subsection{Bar impacts}\label{sec:inverse}
\clipstrip{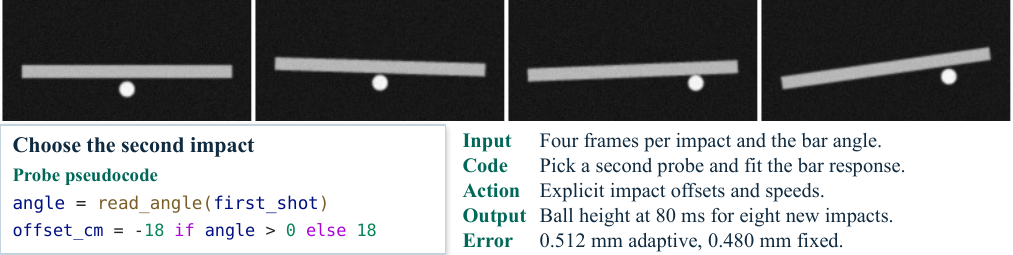}{Simulation}{The code selects the second impact and uses both clips to predict later shots.}

The adaptive probe lost to the fixed location selected on development data in the illustrated comparison. The parameter tool keeps the prior under weak excitation. It caches the object, program version, measurements and fit settings.

\subsection{Droplet spreading}\label{sec:drops}
\clipstrip{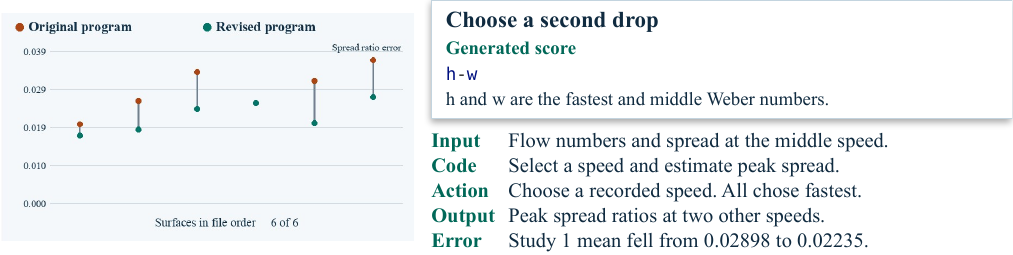}{Error comparison}{Each line compares two programs on one surface. Both use the fastest drop as the second reading.}

The program chose the fastest drop and predicted spread at two other speeds. On six held-out surfaces from \href{https://data.mendeley.com/datasets/wsh8rxwd38/1}{Mo\v{z}e et al.}, revision reduced mean error from 0.0290 to 0.0224. On twelve surfaces from \href{https://data.mendeley.com/datasets/z3kdfnkjx2/1}{Panjan et al.}, the revised rule scored 0.1666. A two-point power law reached 0.0601.

\subsection{Surface sliding}\label{sec:slide}
\clipstrip{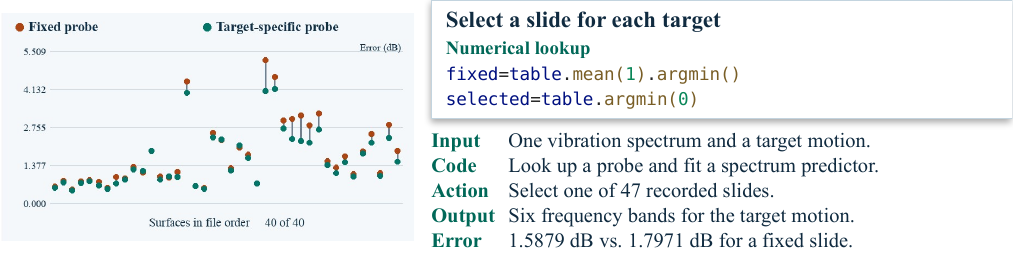}{Error comparison}{Each line compares fixed and target-specific probes on one surface from a held-out category.}

The program selected one of 47 recorded slides to predict six frequency bands in the \href{https://doi.org/10.6084/m9.figshare.29438288.v6}{Cluster Haptic Texture Dataset}. Across 40 surfaces in held-out categories, a fixed probe scored 1.797 dB, a target-specific lookup 1.588 dB and the generated rule 1.572 dB. The generated rule did not consistently beat lookup across splits.

\clearpage
\section{Surgical Robot Motion}\label{sec:retraction}
At jaw closure, predict the 3D position of a da Vinci Research Kit instrument 0.5 and 1 second ahead. The operator controls the next move. In trial 107, the instrument moved just 0.58 mm from its starting position in the second before closure, then 5.20 mm in the next second. Extrapolating the approach misses this change in speed.

\begin{center}
\includegraphics[width=\linewidth,trim=0 165 0 207,clip]{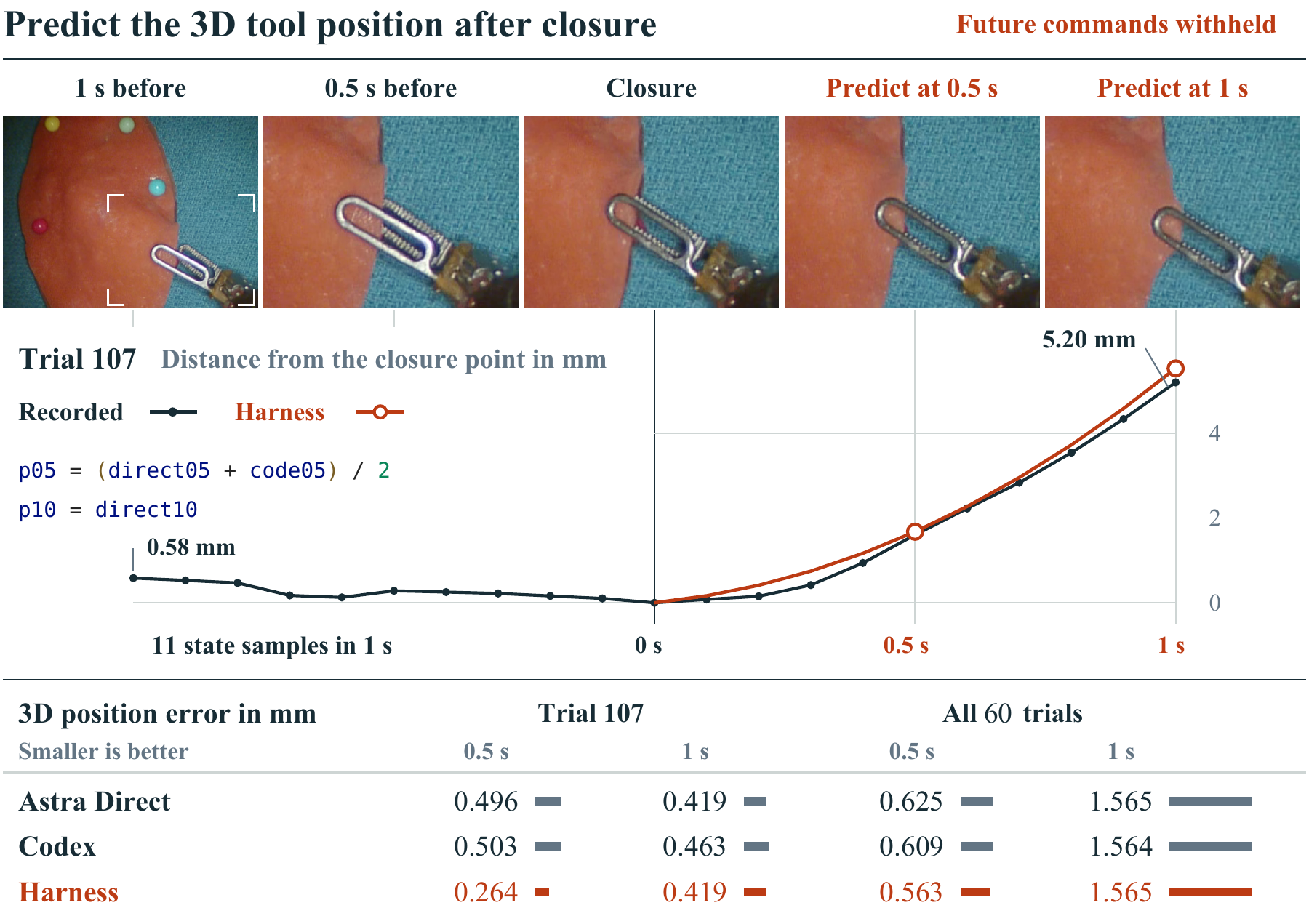}
\end{center}
\noindent\textbf{Trial 107.}
In Figure~\ref{fig:surgery}, white corners mark the crop. The last two frames show the recorded future. The plot here shows distance from the closure point. Figure~\ref{fig:surgery} reports full 3D error, including direction. We kept the trial selected for its near-median interpolation gain. Its half-second improvement exceeds the average.

\paragraph{Evidence.}
Each forecast uses 11 robot states at 10 Hz with relative position, jaw opening and joint effort. A jaw threshold sets time zero and does not confirm a grasp. We withhold future commands. The images illustrate the task only. Left camera frames 109, 124, 139, 154 and 169 follow the log by index. Camera latency may shift the visible motion.

\paragraph{Calibration.}
We split 48 trials into eight batches of six. Each batch receives predictions from the other 42 trials. For each horizon we compare the median with four ridge regressions. We vary the feature set and the penalty. We then compare the selected program, Direct and their equal average. At 0.5 s the average wins by just 0.002 mm over Direct. At 1 s Direct wins by 0.017 mm over the average. We freeze both choices and refit the local model on all 48 trials.

\paragraph{Trial 107.}
The short forecast uses positions at $-1.0$, $-0.2$ and $-0.1$ s plus the last three jaw positions and efforts. We center the 15 features at their calibration medians, scale by their standard deviations and clip to $[-3,3]$. The chosen ridge penalty is 60. At 0.5 s Direct predicts $(-1.934,-0.347,0.329)$ mm and ridge predicts $(-1.307,-0.256,0.276)$ mm. Their mean is $(-1.621,-0.301,0.302)$ mm. The recorded position is $(-1.479,-0.321,0.524)$ mm. We compute errors before rounding.

\paragraph{Trajectory.}
All three methods use GPT-6.3 Astra at medium effort and the same 48 calibration trials. Codex could run Python but logged no commands. One Direct request returns both horizons for six trials. The harness retains Direct at 1 s. A parabola through the origin and both forecasts fills the eight intermediate positions without another model call.

\paragraph{Results.}
On 60 bench trials, the half-second mean error fell by 0.062 mm relative to Direct and 0.046 mm relative to Codex. Neither difference was significant after correction (Holm $p=0.172$ and $0.645$ across four comparisons, paired sign flips over ten batches). At 1 s all methods averaged about 1.56 mm. With the two harness forecasts fixed, the parabola reduced intermediate error from 0.756 to 0.627 mm relative to straight segments.

\paragraph{Data.}
Chen, Yang, Liang and Yip, \href{https://huggingface.co/datasets/nvidia/PhysicalAI-Robotics-Open-H-Embodiment/blob/main/Surgical/ucsd/surgical_learning_retraction_dataset3/README.md}{UC San Diego Phantom Surgical Robotics Dataset}, Open-H Embodiment (2026), \href{https://creativecommons.org/licenses/by/4.0/}{CC BY 4.0}. We cropped frames, slowed playback and translated positions to the closure point.

\clearpage
\section{Contact Replay Controls}\label{sec:replaytables}
We tested 25 actions per layout. We compared 3,064,000 ball states over 160 steps per shot. Expansion matched the reference positions and contact pairs. The largest velocity difference was below $1.3\times10^{-15}$ m/s. Cohort I covers 28 layouts and cohort II covers 31. Every shot starts from the same layout. The reference is a full simulation with the same contact law. All positions and velocities come from simulation after initialization.

\begin{table}[h]
\caption{Trajectory failures in cohorts I and II at the same final budget. The last two columns count affected scenes and final target errors above one pixel.}\label{tab:1}
\centering\normalsize
\setlength{\tabcolsep}{9pt}
\begin{tabular}{@{}lrrrr@{}}
\toprule
Selection & I & II & Scenes & Targets\\
\midrule
Nearest &105&156&31&149\\
Preview &0&11&3&8\\
Expansion &0&0&0&0\\
\bottomrule
\end{tabular}
\end{table}
\begin{table}[h]
\caption{Distinct simulated balls after 25 requests. Times in ms cover all 25 requests per scene. The full solver starts eligible bodies asleep. Below, each column counts requests that disagree with the full solver over 160 steps.}\label{tab:2}
\centering\normalsize
\setlength{\tabcolsep}{9pt}
\begin{tabular}{@{}lrrrrr@{}}
\toprule
Set & Shots & Used / full & Saved & Local & Full\\
\midrule
First &700&120 / 375&68.0\%&18.33&22.07\\
Second &775&213 / 391&45.5\%&23.68&23.18\\
\bottomrule
\end{tabular}
\par\smallskip
\begin{tabular}{@{}lrrr@{}}
\toprule
Active bodies & Position & Velocity & Contact pairs\\
\midrule
Fixed after first shot &333&333&333\\
Expansion &0&0&0\\
\bottomrule
\end{tabular}
\end{table}
\lead{Budget.} We give the two fixed selectors the final number of bodies used by expansion. The nearest selector uses distance. Preview also sees all 25 actions. Expansion starts with one action and adds bodies as contacts occur. We count a failed shot once even if several bodies diverge.

\lead{State.} The lower panel fixes the active set after the first shot. Expansion keeps the geometry of inactive bodies and can add them on later shots. We compare positions, velocities and contact pairs at every step. The full reference puts eligible bodies to sleep. Times exclude detection and program generation.

\begin{figure}[h]
\centering
\includegraphics[width=.88\linewidth]{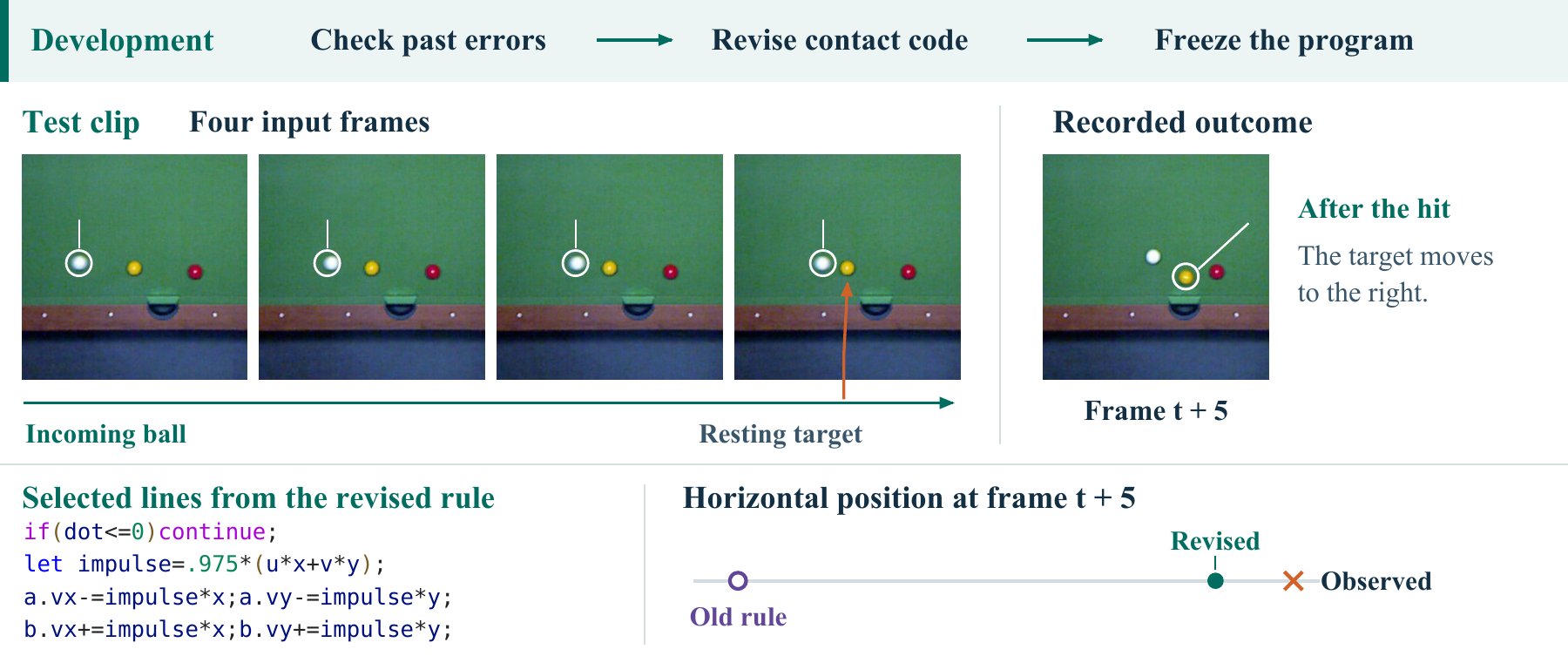}
\caption{Revising a billiard predictor. The model used errors on six development clips to revise the contact rule. On this held-out clip the white ball approaches a stationary yellow target. The frozen program reads four frames and the target track. The selected lines skip separating pairs and transfer velocity along the contact normal. The lower right shows the horizontal component of the two predictions and the recorded center. Frame $t+5$ is used only for scoring.}
\label{fig:method}
\end{figure}
\clearpage
\section{Ball Forecasts}\label{sec:ballstudies}
\subsection{Table tennis}
We predict ball position, velocity and spin just after a table bounce from the state after a racket strike. We use recordings from six opponents in Ace \citep{ace_data} and six simulated settings. All methods receive the same calibration shots.

\begin{table}[!h]
\centering
\caption{Ball forecasts with Astra. We weight recordings and simulations equally and estimate costs from replay.}
\label{tab:choice}
\small
\begin{tabular*}{\textwidth}{@{\extracolsep{\fill}}lrrrrrr@{}}
\toprule
& \multicolumn{3}{c}{Forecast score $\uparrow$} & \multicolumn{3}{c}{Cost per batch $\downarrow$}\\
\cmidrule(lr){2-4}\cmidrule(l){5-7}
Method & Recorded & Simulated & Mean & Total tokens & Uncached & Seconds\\
\midrule
Astra Direct & 82.89 & 95.59 & 89.24 & 22,988 & 10,533 & 103.27\\
Code only & 83.13 & 99.48 & 91.30 & 0 & 0 & 0.66\\
Codex & 83.40 & 99.99 & 91.69 & 209,320 & 17,833 & 76.08\\
\textbf{Our harness} & 83.57 & 99.48 & 91.52 & 12,338 & 6,147 & 24.31\\
\bottomrule
\end{tabular*}
\end{table}

\lead{Forecast selection.} The harness combined Astra and code on recordings and used code alone in simulation (Table~\ref{tab:choice}). This raised the score by 2.28 points over Direct. Giving both forecasts equal weight on recordings produced almost the same result.

\lead{Cost.} Skipping model calls in simulation helped the harness use an estimated 65.5\% fewer uncached tokens than Codex. The harness scored 0.17 points lower. We could not establish that the harness matched Codex in accuracy (Appendix~\ref{sec:selection}).

\lead{Transfer.} The ball program beat Direct in two of three simulations with wind or a moving surface. A rocking program fitted to masonry lost to Direct on all three wooden blocks (Appendix~\ref{sec:transfer}).

\subsection{Billiard video}
A stationary ball can start moving after a neighbor strikes it. The original predictor saw only the target track and often missed this change. We gave Astra the program, its errors and example trajectories. For visual revision, we also supplied the corresponding frames.

We froze the revised programs and tested them on clips selected from past tracks for likely contact. Each program received four frames and the target track. We measured the error in the predicted ball center five frames later (Appendix~\ref{sec:stream}).

\begin{table}[!h]
\caption{Ball center error after five frames, in pixels. Differences are relative to visual revision.}\label{tab:4}
\centering\small
\setlength{\tabcolsep}{3pt}
\begin{tabular}{@{}lrr@{}}
\toprule
Input or method & Error $\downarrow$ & Difference\\
\midrule
Visual revision &14.83 & reference\\
Target history only &34.96 &20.13\\
Text revision &20.14 &5.30\\
Repeat last frame &34.94 &20.11\\
\midrule
Direct prediction &14.46 &$-0.37$\\
\bottomrule
\end{tabular}
\end{table}

\lead{Visual evidence.} Showing Astra the motion during revision reduced error from 20.14 to 14.83 pixels (Table~\ref{tab:4}). Both programs saw the same frames at test time. Repeating the last frame erased the gain. Direct prediction had slightly lower error, with no clear difference across clips. The revised program ran on every clip without another model call (Appendix~\ref{sec:coverage}).

\lead{Limits.} Without a cue for likely contact, the programs detected only 25.6\% of large movements. On real robot pushes, generated features improved a learned predictor, but a polynomial expansion gave lower error (Appendices~\ref{sec:push} and~\ref{sec:arena}).

\lead{Video comparisons.} We resampled motion groups 20,000 times. Relative to visual revision, the 98.75\% intervals for error differences in pixels were $[11.98,28.92]$ for target history, $[1.00,11.14]$ for text revision and $[11.95,28.91]$ for repeating the last frame. The exploratory 95\% interval for Direct was $[-2.69,2.09]$.

\lead{Additional video controls.} On the windows in Table~\ref{tab:4}, the local solver with six examples had 21.73 pixels of error. Its difference from visual revision was 6.89 pixels (98.75\% interval $[2.16,13.05]$). The full solver with 33 examples reached 14.73 pixels, a difference of $-0.10$. The four planned contrasts include this local control and the three input controls in the table.

\end{document}